\documentclass{article}
\usepackage{ijcai27}

\usepackage{times}
\usepackage{soul}
\usepackage{url}
\usepackage[hidelinks]{hyperref}
\usepackage[utf8]{inputenc}
\usepackage[small]{caption}
\usepackage{graphicx}
\usepackage{amsmath}
\usepackage{amsthm}
\usepackage{amssymb}
\usepackage{booktabs}
\usepackage{algorithm}
\usepackage{algorithmic}
\usepackage[switch]{lineno}
\usepackage{subcaption}
\usepackage{multirow}
\usepackage{comment}

\newtheorem{definition}{Definition}

\title{Rethinking Evaluation in Preference-Conditioned Multi-Objective Reinforcement Learning}

\author{}
\author{
Asad Jeewa$^{1,4}$
\and
Deshendran Moodley$^{1,3,4}$\and
Jonathan Shock$^{1,2,4}$\\
\affiliations
$^1$University of Cape Town, Cape Town, South Africa\\
$^2$INRS, Quebec City, Canada \\
$^3$Centre for Artificial Intelligence Research, Cape Town, South Africa\\
$^4$National Institute for Theoretical and Computational Sciences, South Africa \\
\emails
\{asad.jeewa, deshen.moodley, jonathan.shock\}@uct.ac.za
}
\begin{document}

\maketitle

\begin{abstract}
Current evaluation practices in preference-conditioned multi-objective reinforcement learning (MORL) overlook the defining aspect of these methods, whether learned solutions are realised under appropriate preferences, as most methods are evaluated solely on solution quality and diversity. To address this, we present an evaluation framework that combines standard MORL metrics with existing controllability measures, extended with the utility gap, local sensitivity, scalarised regret and preference-response visualisations. We evaluate Envelope Q-Learning, GPI-LS and D$^3$PO on Deep Sea Treasure, Minecart and Fruit-Tree, using reference preference-to-solution mappings to distinguish algorithmic limitations from environment-induced behaviour. On Deep Sea Treasure, Envelope fails to collect treasure at treasure-dominant preferences despite near-optimal hypervolume and expected utility. On Minecart, D$^3$PO achieves expected utility comparable to the other methods yet exhibits substantially weaker preference responsiveness than GPI-LS. On Fruit-Tree, standard metrics identify GPI-LS as best but barely separate D$^3$PO and Envelope, whereas responsiveness measures show Envelope following preferences much more closely. Across all three environments, more utility is lost through incorrect preference conditioning than through solution-set limitations relative to the references. These findings motivate evaluating preference-conditioned MORL methods on both solution quality and realised behaviour, interpreted relative to the environment's trade-offs.
\end{abstract}

\section{Introduction}\label{sect_intro}

In many real-world decision-making problems, ``success'' is defined across multiple, often competing objectives such as performance, safety and efficiency, meaning that no single policy can be optimal under all possible trade-offs between these objectives. Multi-objective reinforcement learning (MORL) models such problems by preserving separate reward signals for each objective and learning policies that balance trade-offs between them~\cite{hayes_practical_2022}.

Preferences over objectives may vary across users, contexts, or over time~\cite{hayes_practical_2022,vamplew_scalar_2022}. Rather than learning a separate policy for each trade-off, contemporary MORL approaches condition policies or value functions on preference vectors that encode the relative importance of each objective, allowing agents to adapt to changing preferences without retraining~\cite{abels_dynamic_2019,yang_generalized_2019}.
However, these methods are usually evaluated on the quality and diversity of the solution set~\cite{hayes_practical_2022}, which does not show whether the policy acts appropriately for each preference.

To address these limitations, we present a systematic evaluation framework that complements standard MORL metrics with measures of preference responsiveness. We build upon existing general and objective-wise controllability measures by incorporating the utility gap, local sensitivity, and scalarised regret, alongside preference-response visualisations that reveal how learned behaviour varies across the preference space. We apply it to three preference-conditioned algorithms: Envelope Q-Learning and GPI-LS, two widely used baselines, and D$^3$PO, a recent state-of-the-art method, across Deep Sea Treasure (DST), Minecart and Fruit-Tree Navigation (FTN), which differ in objective dimensionality, dynamics and preference-to-solution structure. \footnote{We release the evaluation code at \url{https://github.com/AsadJeewa/morl-eval}.}

Comparing these methods fairly is not straightforward, since evaluation protocols differ across prior work, so we standardise evaluation preferences, discount factors, and metric implementations across algorithms. Preference responsiveness must also be interpreted in context, since the behaviour a preference calls for depends on what the environment requires: limited or abrupt changes in behaviour may be optimal rather than a sign of poor learning. We therefore interpret these measures relative to reference preference-to-solution mappings, exact for DST and FTN and heuristic for Minecart, whose exact Pareto front is unknown. 

Our analysis reveals that strong performance on standard MORL metrics can conceal substantial differences in preference responsiveness. Across the three environments, we observe under-responsive policies, spurious behavioural changes, and preference regions that are misaligned with the reference mappings.

On DST, all three methods reach over $99.5\%$ of the optimal hypervolume and expected utility, yet Envelope fails to collect treasure at treasure-dominant preferences in every seed. On Minecart, D$^3$PO achieves expected utility comparable to the other methods yet has substantially weaker preference responsiveness than GPI-LS. On FTN, a random leaf per preference already reaches approximately $100\%$ of the optimal hypervolume and expected utility. D$^3$PO and Envelope perform similarly on standard metrics, yet Envelope follows preferences much more closely, with higher objective-wise controllability and lower regret.

\section{Background}\label{sect_background}

MORL extends the MDP to a multi-objective MDP (MOMDP), where rewards are represented as a vector rather than a scalar~\cite{vamplew_scalar_2022}: $R:\mathcal{S}\times\mathcal{A}\times\mathcal{S}\rightarrow\mathbb{R}^d$. Each component of $R$ specifies the immediate reward for one of the $d\geq2$ objectives. Instead of a single optimal solution, MORL seeks a set of non-dominated solutions, known as the Pareto front~\cite{hayes_practical_2022}.

A common approach to finding these solutions is to scalarise the reward vector using a preference vector $w\in\mathbb{R}^d_{\geq0}$, where $\sum_{i=1}^{d}w_i=1$ and each $w_i$ represents the relative importance of objective $i$. Linear scalarisation combines the objectives through a weighted sum~\cite{hayes_practical_2022}, reducing the MOMDP to a single-objective problem for a given preference. The utility of a return vector $J$ under preference $w$ is then $w^\top J$. While single-policy approaches optimise for a fixed preference, traditional multi-policy approaches learn separate policies for different preferences, which becomes increasingly impractical as the number of possible trade-offs grows. Preference-conditioned MORL addresses this limitation by learning a mapping from preferences to policies or value functions~\cite{abels_dynamic_2019,yang_generalized_2019}.

Optimising across preferences yields a set of solutions, which is commonly assessed using hypervolume (HV), the objective-space volume dominated by the approximated Pareto front relative to a reference point; sparsity (SP), which captures the spacing between solutions; and cardinality (CD), the number of distinct non-dominated solutions obtained~\cite{hayes_practical_2022,roijers_survey_2013}. Expected utility (EU) explicitly incorporates preferences by averaging, over a fixed set of preference weights, the highest scalarised utility achievable by any solution in the set~\cite{zintgraf_quality_2015}. For preference-conditioned methods, this set is formed by the returns obtained across the evaluation preferences. We report all four metrics and provide Pareto front visualisations in the supplementary material to show the distribution of the obtained trade-off solutions.

\section{Related Work}\label{sect_related}

Following early work on dynamic preference conditioning~\cite{abels_dynamic_2019}, preference-conditioned MORL methods have explored different approaches to representing multiple trade-offs, including conditioned value functions~\cite{yang_generalized_2019}, generalised policy improvement~\cite{alegre_sample-efficient_2023}, preference--value alignment~\cite{basaklar_pd-morl_2023}, concave reward augmentation~\cite{lu_multi-objective_2022}, and decomposed optimisation~\cite{ambadkar_preference_2026}. Alternatively, Pareto Conditioned Networks condition policies on desired return vectors rather than preference weights~\cite{reymond_pareto_2022}.

\subsection{Preference Controllability}

Recent work has sought to address preference controllability directly. PD-MORL~\cite{basaklar_pd-morl_2023} used the cosine similarity between preferences and value vectors to guide training, but did not measure how well the resulting behaviour followed the preference. Yang et al.~\shortcite{yang_preference_2025} measured this directly, comparing the conditioning preference with the realised return, and argued that adding such a term to the loss can conflict with objective optimisation. They proposed PreCo to address this, and report that it outperforms PD-MORL on MO-Reacher, though not in cosine similarity on FTN.\footnote{PreCo did not train satisfactorily in our environments despite extensive tuning, and was therefore excluded (Supplementary Section~D.5).}

Molins et al.~\shortcite{molins_controllability_2026} instead measured controllability for each objective separately, using Spearman correlation between the objective's preference weight and its realised return (objective-wise controllability). They compared one preference-conditioned algorithm (MOPPO) with agents that ignore the preference, and showed that standard MORL metrics can fail to tell the two apart.

Existing work evaluates controllability through the correspondence between preferences and returns, as direction (cosine similarity) or as per-objective Spearman correlation. Neither indicates how close the realised return comes to the best utility attainable for that preference. We argue this matters because the best outcome depends on what the environment requires, so a return can match the preference direction and still be worse than another achievable solution. Responsiveness is therefore incomplete without utility, and we pair these measures with the utility gained from conditioning, applying them to established preference-conditioned methods against reference preference-to-solution mappings.

\subsection{Evaluation Protocol}

The choice of evaluation protocol can substantially influence the conclusions drawn from RL experiments, particularly with respect to the number of seeds, the statistics reported~\cite{henderson_deep_2018,agarwal_deep_2021}, and the discount factor used~\cite{patterson_empirical_2024}. In MORL, further evaluation choices arise from the nature of the problem: the hypervolume reference point~\cite{ishibuchi_how_2018}, the preferences used for evaluation (sampled at random in each episode~\cite{yang_generalized_2019} or swept on a fixed grid~\cite{basaklar_pd-morl_2023}), and whether metrics are computed from the current policy~\cite{alegre_sample-efficient_2023,yang_generalized_2019} or from an accumulated archive~\cite{ambadkar_preference_2026} all affect the reported values, with conventions differing across implementations~\cite{felten_toolkit_2023}. Reproducing preference-conditioned baselines is further complicated by inconsistent reporting: hyperparameters and tuning procedures are often not documented in full~\cite{ambadkar_preference_2026,basaklar_pd-morl_2023,ropke_divide_2025}, and in our experience, some consequential parameters are hard-coded (Supplementary Section~D). We detail how these inconsistencies were addressed across methods in \autoref{sect_exp_consist}.

\section{Methodology}\label{sect_methods}

\subsection{Algorithms}

We selected three representative preference-conditioned MORL algorithms that take distinct approaches to learning across the preference space: Envelope Q-Learning (value-function conditioning), GPI-LS (GPI-based policy selection) and D$^3$PO (decomposed optimisation).

\textbf{Envelope Q-Learning}~\cite{yang_generalized_2019} is a seminal MORL method that learns a single preference-conditioned value network. Its envelope update bootstraps from the return vector that maximises utility across actions and preferences, allowing learning for one preference to benefit others.

\textbf{GPI-LS}~\cite{alegre_sample-efficient_2023} follows a multi-policy approach, learning policies for a selected set of preferences. Generalised Policy Improvement selects the action with the highest scalarised value across the learned policies for a given preference. Linear Support determines which preferences to learn next based on the potential for improvement.

\textbf{D$^3$PO}~\cite{ambadkar_preference_2026} is a recent PPO-based~\cite{schulman_proximal_2017} method that optimises each objective separately before applying preference weights, and uses a regulariser to prevent different preferences from collapsing to the same behaviour. These design choices make it particularly relevant to our comparison of preference responsiveness.

\subsection{Environments}

We evaluate the algorithms on three widely used MORL benchmarks with discrete actions. They were chosen to complement each other, differing in objective dimensionality, dynamics and preference-to-solution structure (Supplementary Table~S5).

\textbf{Deep Sea Treasure}~\cite{vamplew_empirical_2011} is a deterministic two-objective grid-world, trading off treasure value against the time required to reach it. A responsive agent should move to deeper, more valuable treasures as the treasure weight $w_0$ increases, at the cost of more time, with a jump at each of $9$ switching points.

\textbf{Minecart}~\cite{abels_dynamic_2019} has three objectives, a continuous state space and stochastic transitions. The agent trades off collecting two ores against fuel consumption, with sparse ore rewards and dense fuel penalties. A responsive agent should collect mostly ore~1 when $w_0$ is large, mostly ore~2 when $w_1$ is large, and save fuel when $w_2$ is large (the cheapest trip collects no ore).

\textbf{Fruit-Tree Navigation}~\cite{yang_generalized_2019} is a deterministic binary-tree environment in which an agent navigates to a leaf to collect a fruit, with six objectives representing different nutrients. Its default depth of six yields $64$ leaves, each optimal under at least one preference. A responsive agent should therefore reach the leaf whose nutrient mix best matches the preference, so its response is piecewise constant over the preference space.

Exact reference fronts are available for DST and FTN. For Minecart, the environment provides a heuristic reference of 20 solutions, built from scripted trips that collect ore and return to base. It is not guaranteed optimal, so learned policies can exceed it, but it gives a goal-directed benchmark where no exact front exists.

\subsection{Evaluation Framework}

We propose evaluating preference-conditioned MORL algorithms from two complementary perspectives: the quality of the obtained solution set, assessed using standard MORL metrics (HV, SP, CD and EU), and the responsiveness of realised behaviour to the conditioning preference, interpreted relative to what the environment requires.

\subsubsection{Preference Responsiveness}

\begin{definition}[Preference responsiveness]
The degree to which a preference-conditioned policy's realised returns reflect its conditioning preference, in accordance with the environment's underlying trade-offs.
\end{definition}

We build upon two existing controllability measures, cosine similarity (CS)~\cite{yang_preference_2025} and objective-wise controllability (OCO)~\cite{molins_controllability_2026}, by incorporating the utility gap, local sensitivity, preference-response visualisations, and per-preference scalarised regret.

Let $\mathcal{W}$ denote the set of evaluation preferences and $J(w)$ the realised return vector under preference $w$, with $J_d(w)$ denoting the return on objective $d$. CS and LS are computed on normalised returns $\hat{J}(w)$, since objectives differ in sign and scale (see \autoref{sect_intepret_metrics}).

\textbf{Cosine similarity (CS)}~\cite{yang_preference_2025} measures the alignment between the conditioning preference vector $w$ and the normalised return vector $\hat{J}(w)$:
\begin{equation}
\mathrm{CS}=\frac{1}{|\mathcal{W}|}
\sum_{w\in\mathcal{W}}
\frac{w^\top \hat{J}(w)}
{\|w\|_2 \, \|\hat{J}(w)\|_2}
\label{eq:cs}
\end{equation}
CS measures directional alignment rather than the quality of the obtained solution.

\textbf{Objective-wise controllability (OCO)}~\cite{molins_controllability_2026} measures whether changes in the preference assigned to an objective are reflected in its realised return. We compute
\begin{equation}
\mathrm{OCO} = \frac{1}{|\mathcal{D}|}\sum_{d\in\mathcal{D}}\rho_S\bigl((w_d)_{w\in\mathcal{W}},(J_d(w))_{w\in\mathcal{W}}\bigr),
\label{eq:oco}
\end{equation}
where $\rho_S$ is the Spearman rank correlation and $\mathcal{D}$ is the set of objectives whose weights and returns both have non-zero variance. Per-objective correlations, which show differences in responsiveness across objectives, are given in Supplementary Table~S2.

\textbf{Utility gap ($\Delta_{\mathrm{EU}}$)} measures the utility lost because the conditioned policy does not deliver the best solution available for a preference. Let $\mathcal{F}=\mathrm{ND}(\{J(w)\}_{w\in\mathcal{W}})$ denote the non-dominated returns obtained across evaluation preferences. Standard EU credits each preference with the best solution in $\mathcal{F}$, whether or not the conditioned policy produces it, so we define
\begin{equation}
\Delta_{\mathrm{EU}}=\frac{1}{|\mathcal{W}|}\sum_{w\in\mathcal{W}}\Bigl(\max_{J\in\mathcal{F}} w^\top J-w^\top J(w)\Bigr).
\label{eq:eu}
\end{equation}
Thus, $\Delta_{\mathrm{EU}}=\mathrm{EU}-\mathrm{EU}_{\mathrm{cond}}$, where $\mathrm{EU}_{\mathrm{cond}}$ is the expected utility the conditioned policy actually obtains. Since $\Delta_{\mathrm{EU}}$ requires only the policy's evaluated returns, it applies even when the exact Pareto front is unknown. A small gap does not by itself indicate good preference responsiveness if $\mathcal{F}$ lacks diversity, so it should be read alongside solution-set metrics.

\textbf{Local sensitivity (LS)} measures how much the normalised return changes in response to small changes in preference:
\begin{equation}
\mathrm{LS}=\frac{1}{|\mathcal{W}|}
\sum_{w\in\mathcal{W}}
\frac{\lVert \hat{J}(w)-\hat{J}(w')\rVert_2}
{\lVert w-w'\rVert_2}
\label{eq:ls}
\end{equation}
where $w'$ is the nearest neighbour of $w$ in $\mathcal{W}$, with $w'\neq w$. Unlike CS and OCO, LS captures the magnitude of changes between neighbouring preferences. LS depends on the environment and the spacing of evaluation preferences, so we compare it only within an environment.

\subsubsection{Reference-based Evaluation}

We compare learned responses against a reference preference-to-solution mapping, $J^{\mathrm{ref}}(w)=\arg\max_{J\in\mathcal{F}_{\mathrm{ref}}} w^\top J$, which assigns each preference $w$ the solution on the reference front $\mathcal{F}_{\mathrm{ref}}$ with the highest utility. Standard metrics computed on the reference provide a benchmark for solution quality and diversity, while responsiveness metrics characterise the behaviour expected under the reference mapping.

\textbf{Scalarised regret} measures the utility lost relative to the reference solution under each preference, $R(w)=w^\top J^{\mathrm{ref}}(w)-w^\top J(w)$. Its mean over evaluation preferences, $\overline{R}=\mathrm{EU}_{\mathrm{ref}}-\mathrm{EU}_{\mathrm{cond}}$, decomposes as $(\mathrm{EU}_{\mathrm{ref}}-\mathrm{EU})+\Delta_{\mathrm{EU}}$. The first term is utility lost because the learned solution set falls short of the reference, and the second because the policy does not deliver the best solution in that set. Only the first term needs a reference front: the second is the utility gap (\autoref{eq:eu}) and can be computed without one. For Minecart, regret can be negative since learned policies can exceed the heuristic reference.

\textbf{Preference-response analysis} examines realised behaviour across preferences to identify missing behavioural regimes and misaligned transitions between solutions. We use preference-response curves for DST, simplex plots for Minecart and, for FTN, whose preference space is six-dimensional, the CDF of scalarised regret. For DST and FTN, we also report agreement with the reference solution. Minecart partitions, leaf assignments, performance grouped by dominant objective and further visualisations are provided in the supplementary material.

\subsubsection{Interpreting the Metrics}
\label{sect_intepret_metrics}

Objectives differ in sign and scale (e.g.\ negative time and fuel penalties), so on raw returns an objective with a large range would dominate CS and LS. We therefore apply objective-wise min--max normalisation to the returns used by these two metrics, with fixed bounds across methods and seeds, clipping values to $[0,1]$. The bounds are the ideal and nadir of the exact front for DST and FTN, and the minimum and maximum of the pooled reference and evaluated returns for Minecart. We avoid extreme possible returns associated with degenerate behaviours, as these may compress meaningful differences. OCO uses the original returns, since Spearman correlation depends on their ordering rather than their magnitudes.

Each responsiveness metric is read against what the environment allows. CS and OCO can fall below $1$ even for an optimal policy, and preference-independent policies can achieve high CS (Supplementary Table~S1), so both are interpreted relative to the reference and to meaningful baselines. LS describes how sharply behaviour changes with the preference rather than a quantity to maximise or minimise: for step-like responses, as in DST, neighbouring preferences within flat regions contribute nothing, whereas those across switching points contribute substantially. LS measures how much behaviour changes between neighbouring preferences, but not where or in which direction, so it is read alongside preference-response visualisations.

Table~\ref{table_res} reports raw values, but a single fixed solution already achieves much of the reference HV and CS, so high raw scores do not show that a method responds to preferences. We therefore also scale HV, EU and CS between the best fixed reference solution (0) and the reference (1), and other metrics analogously (Supplementary Section~A.1). These anchors are not universal bounds, so scaled values can fall outside $[0,1]$, particularly on Minecart, where learned policies can exceed the reference.

\subsection{Experimental Protocol}

For each environment, we generated $1{,}000$ preference weights using the MORL-Baselines \texttt{equally\_spaced\_weights} routine, fixed across methods and seeds. All metrics were computed on the final learned policy without checkpoint selection, to avoid favouring any particular metric. Each preference was evaluated over $100$ independent episodes, with returns averaged before metric computation. Results are reported as the mean and standard deviation across five independent training seeds. Conclusions rest on differences that exceed this spread or hold across seeds.

\subsection{Experimental Consistency}
\label{sect_exp_consist}

Existing MORL implementations differ in their evaluation protocols, so we reconciled them to ensure that performance differences reflect the methods and not the protocol. We did not aim to compare sample efficiency. We therefore began from reported configurations and tuned hyperparameters and training budgets until each method's standard MORL performance plateaued (Supplementary Section B). This took 500k steps for every method on DST, but on Minecart and FTN D$^3$PO needed 10M and 5M steps against 1M and 300k for Envelope, and 2M and 300k for GPI-LS, since the methods learn at different rates. Our conclusions therefore concern the final policy.

We also standardised HV reference points, metric implementations and discount factors ($\gamma=0.99$ for DST and FTN, $0.98$ for Minecart), since discounting affects both the Pareto front and the optimal preference-to-solution mapping. We modified D$^3$PO to evaluate its current policy rather than its accumulated Pareto archive, since an agent can only enact its current policy. We use MO-Gymnasium, MORL-Baselines~\cite{felten_toolkit_2023} and the released D$^3$PO implementation~\cite{ambadkar_preference_2026}, with adjustments and hyperparameter details in Supplementary Section~D.

\section{Results}\label{sect_results}

\begin{table*}[t]
    \centering
    \begin{tabular}{llrrrr}
        \toprule
        \textbf{Env} & \textbf{Metric} & \textbf{Reference} 
        & \textbf{D$^3$PO} & \textbf{GPI-LS} & \textbf{Envelope} \\
        \midrule

        \multirow{8}{8em}{\textbf{Deep Sea Treasure $(\gamma=0.99)$}}
        & HV ($10^2\uparrow$) & \textit{8.549} 
        & 8.523 $\pm$ 0.046 & \textbf{8.548 $\pm$ 0.000} & 8.528 $\pm$ 0.021 \\
        & EU ($\uparrow$) & \textit{5.484} 
        & 5.482 $\pm$ 0.005 & \textbf{5.484 $\pm$ 0.000} & 5.483 $\pm$ 0.002 \\
        & SP ($\downarrow$) & \textit{12.619} 
        & 15.730 $\pm$ 5.488 & \textbf{12.619 $\pm$ 0.000} & 15.599 $\pm$ 3.007 \\
        & CD ($\uparrow$) & \textit{10.000} 
        & 9.200 $\pm$ 1.304 & \textbf{10.000 $\pm$ 0.000} & 9.000 $\pm$ 1.000 \\
        \cmidrule(l){2-6}
        & $\Delta_{\mathrm{EU}}$ ($\downarrow$) & \textit{0.000} 
        & 0.146 $\pm$ 0.034 & \textbf{0.001 $\pm$ 0.001} & 2.058 $\pm$ 1.482 \\
        & CS ($\uparrow$) & \textit{0.987} 
        & 0.960 $\pm$ 0.005 & \textbf{0.987 $\pm$ 0.000} & 0.888 $\pm$ 0.069 \\
        & OCO ($\uparrow$) & \textit{0.979} 
        & 0.946 $\pm$ 0.010 & \textbf{0.979 $\pm$ 0.001} & 0.734 $\pm$ 0.164 \\
        & LS & \textit{1.275} 
        & 0.633 $\pm$ 0.321 & 1.781 $\pm$ 3.201 & 1.163 $\pm$ 0.452 \\

        \midrule

        \multirow{8}{8em}{\textbf{Minecart $(\gamma=0.98)$}}
        & HV ($10^2\uparrow$) & \textit{6.682}$^\dagger$ 
        & 6.784 $\pm$ 0.135 & 6.436 $\pm$ 0.745 & \textbf{6.938 $\pm$ 0.095} \\
        & EU ($\uparrow$) & \textit{0.246}$^\dagger$ 
        & 0.251 $\pm$ 0.008 & 0.228 $\pm$ 0.057 & \textbf{0.269 $\pm$ 0.005} \\
        & SP ($10^{-3}\downarrow$) & \textit{20.493}$^\dagger$ 
        & 17.740 $\pm$ 17.333 & \textbf{1.712 $\pm$ 0.565} & 6.606 $\pm$ 4.175 \\
        & CD ($\uparrow$) & \textit{20.0}$^\dagger$
        & 20.0 $\pm$ 3.9 & 28.0 $\pm$ 7.2 & \textbf{29.0 $\pm$ 8.7} \\
        \cmidrule(l){2-6}
        & $\Delta_{\mathrm{EU}}$ ($\downarrow$) & \textit{0.000}$^\dagger$ 
        & 0.227 $\pm$ 0.106 & \textbf{0.040 $\pm$ 0.037} & 0.200 $\pm$ 0.110 \\
        & CS ($\uparrow$) & \textit{0.949}$^\dagger$ 
        & 0.770 $\pm$ 0.072 & \textbf{0.913 $\pm$ 0.048} & 0.849 $\pm$ 0.083 \\
        & OCO ($\uparrow$) & \textit{0.838}$^\dagger$ 
        & 0.530 $\pm$ 0.095 & \textbf{0.744 $\pm$ 0.120} & 0.594 $\pm$ 0.165 \\
        & LS & \textit{1.174}$^\dagger$ 
        & 3.101 $\pm$ 0.436 & 1.289 $\pm$ 0.120 & 2.875 $\pm$ 0.813 \\

        \midrule

        \multirow{8}{8em}{\textbf{Fruit-Tree Navigation\\$(\gamma=0.99)$}}
        & HV ($10^3\uparrow$) & \textit{9.302} 
        & 8.573 $\pm$ 0.348 & \textbf{9.271 $\pm$ 0.038} & 8.757 $\pm$ 0.336 \\
        & EU ($\uparrow$) & \textit{5.407} 
        & 5.351 $\pm$ 0.027 & \textbf{5.405 $\pm$ 0.004} & 5.372 $\pm$ 0.028 \\
        & SP ($\downarrow$) & \textit{0.269} 
        & 0.421 $\pm$ 0.116 & \textbf{0.273 $\pm$ 0.004} & 0.372 $\pm$ 0.103 \\
        & CD ($\uparrow$) & \textit{64.000} 
        & 50.000 $\pm$ 4.472 & \textbf{63.400 $\pm$ 0.548} & 53.400 $\pm$ 6.580 \\
        \cmidrule(l){2-6}
        & $\Delta_{\mathrm{EU}}$ ($\downarrow$) & \textit{0.000} 
        & 0.328 $\pm$ 0.031 & \textbf{0.043 $\pm$ 0.019} & 0.060 $\pm$ 0.021 \\
        & CS ($\uparrow$) & \textit{0.934} 
        & 0.871 $\pm$ 0.001 & \textbf{0.927 $\pm$ 0.003} & 0.918 $\pm$ 0.007 \\
        & OCO ($\uparrow$) & \textit{0.776} 
        & 0.627 $\pm$ 0.010 & \textbf{0.763 $\pm$ 0.003} & 0.753 $\pm$ 0.009 \\
        & LS & \textit{1.892} 
        & 2.351 $\pm$ 0.158 & 1.934 $\pm$ 0.048 & 1.920 $\pm$ 0.074 \\
        \bottomrule
    \end{tabular}
    \caption{Performance comparison across environments, with unscaled metric values (anchor-scaled values are in Supplementary Table~S1). Mean $\pm$ std over five seeds. Minecart CD merges returns closer than $0.02$ in normalised return space (Supplementary Section~A.1). CS and LS use normalised returns. Reference: exact Pareto front ($^\dagger$ heuristic). Bold indicates the best mean among methods; LS is not ranked.}
    \label{table_res}
\end{table*}

\autoref{table_res} shows that strong performance on standard metrics can conceal large differences in preference responsiveness, since such metrics also reward solutions that ignore the preference. Even a single fixed solution (the best one for the metric applied to every preference) reaches $77\%$, $74\%$ and $24\%$ of the reference HV on DST, Minecart and FTN, and $89\%$, $87\%$ and $71\%$ of the reference CS (Supplementary Table~S1). Scores relative to the reference must therefore be read against such baselines. Per-objective OCO values are provided in Supplementary Table~S2.

\subsection{Deep Sea Treasure}
\begin{figure*}[t]
    \centering

    \begin{subfigure}[c]{0.32\textwidth}
        \centering
        \includegraphics[width=\linewidth]{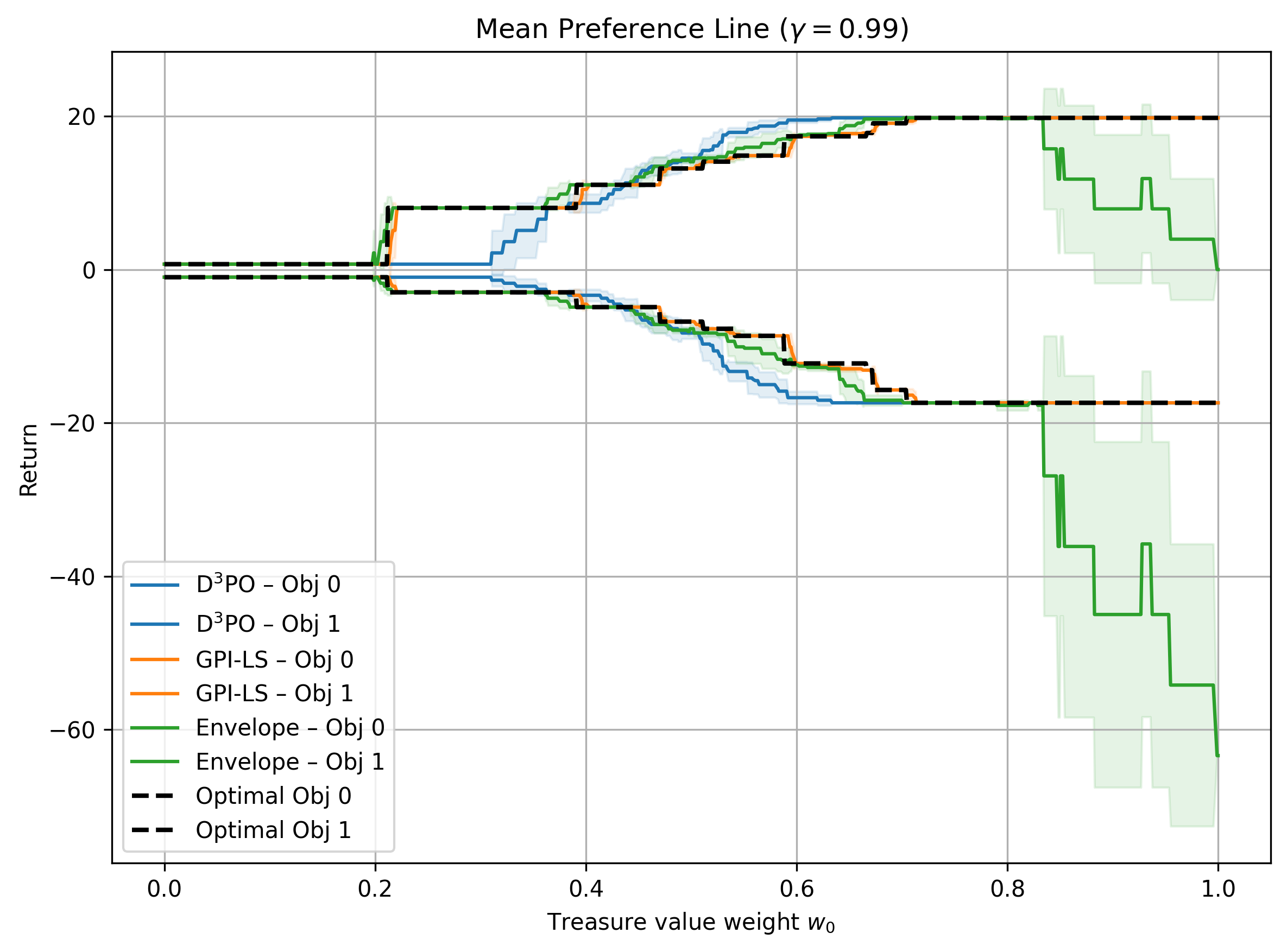}
        \caption{Line}
        \label{fig:dst_pref_line_tog}
    \end{subfigure}
    \hfill
    \begin{subfigure}[c]{0.32\textwidth}
        \centering
        \includegraphics[width=\linewidth]{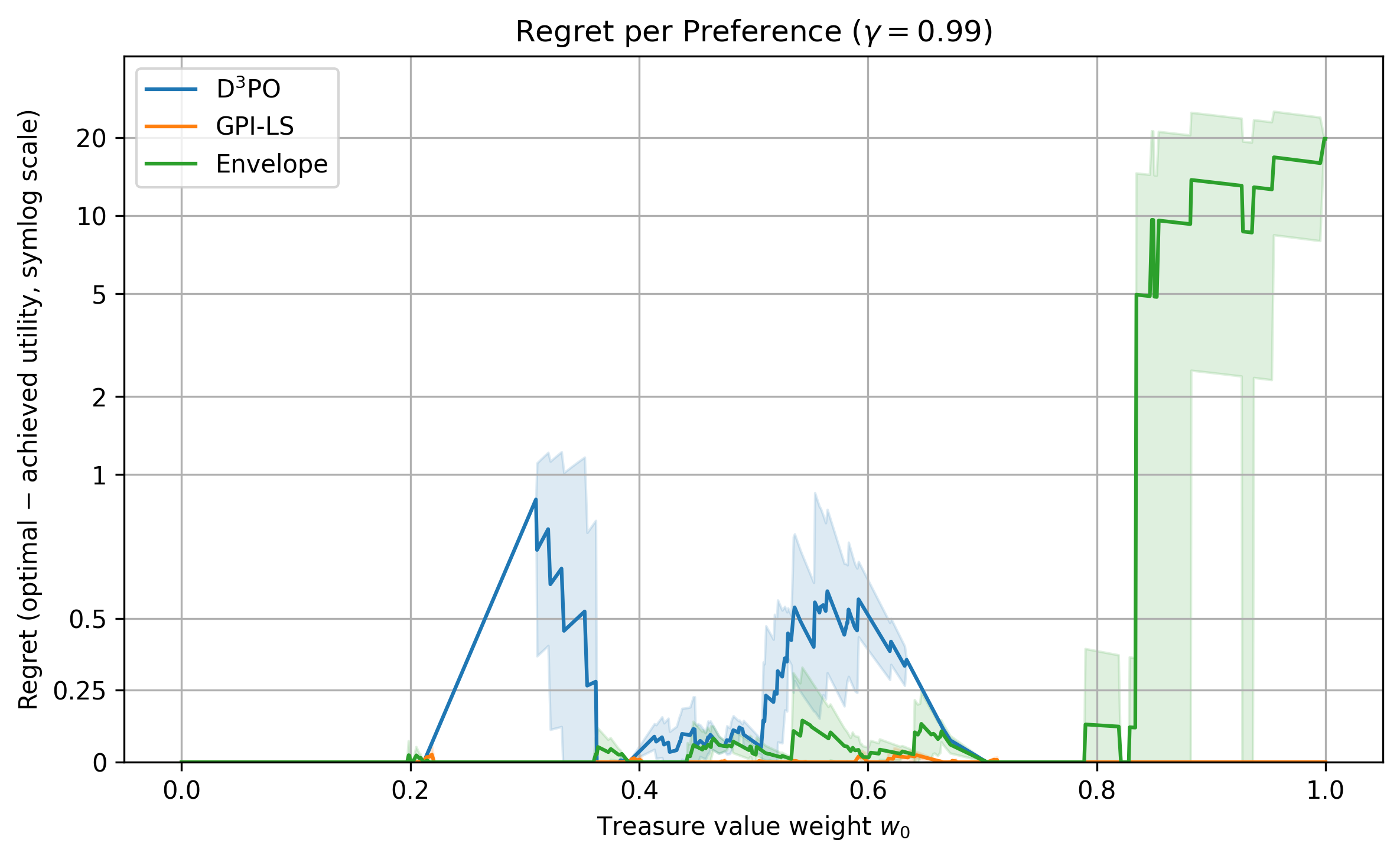}
        \caption{Regret}
        \label{fig:dst_pref_reg_tog}
    \end{subfigure}
    \hfill
    \begin{subfigure}[c]{0.32\textwidth}
        \centering
        \includegraphics[width=\linewidth]{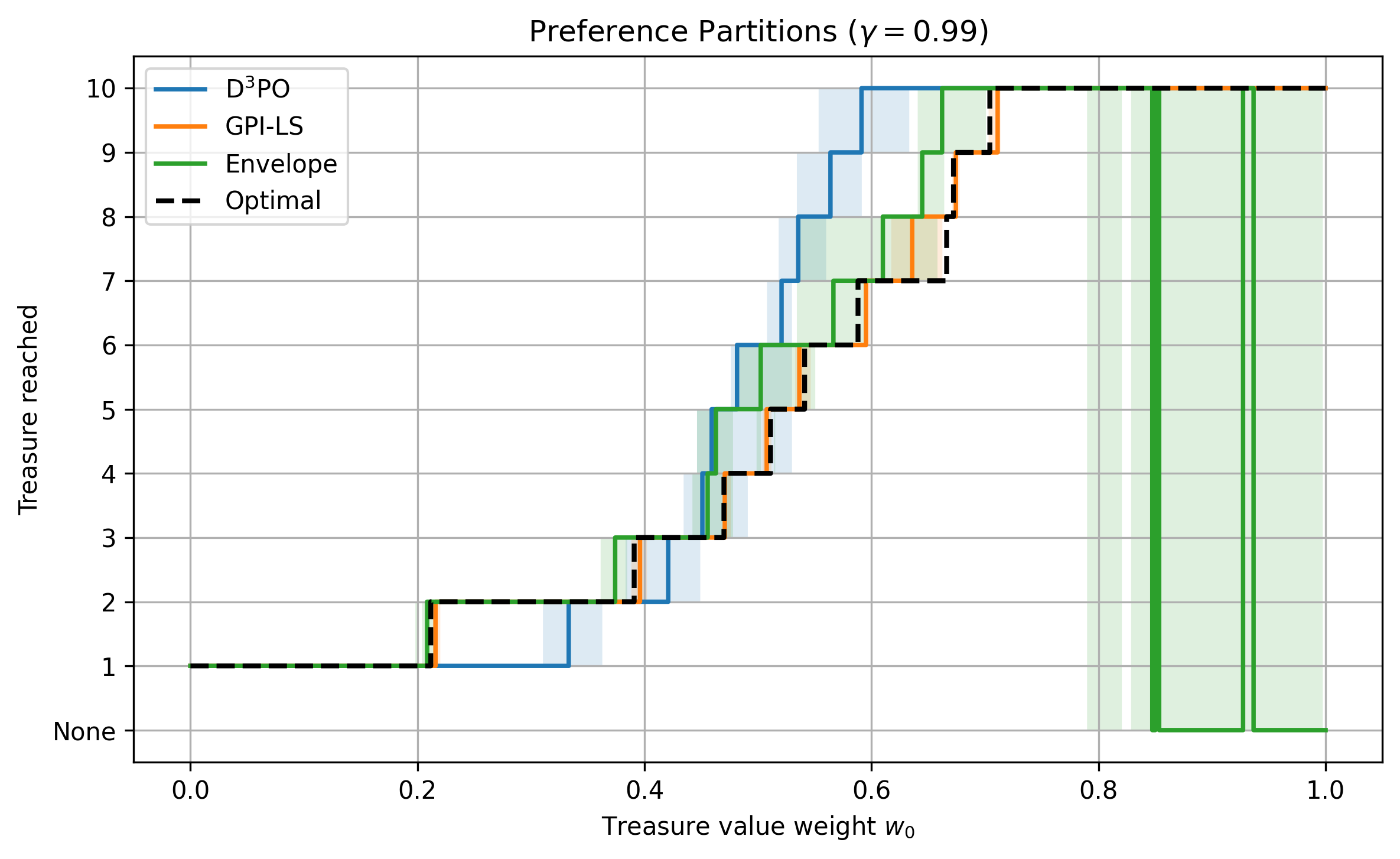}
        \caption{Partition}
        \label{fig:dst_pref_part_tog}
    \end{subfigure}
    \caption{Preference responsiveness of MORL algorithms on DST. The regret axis is symmetric logarithmic (linear up to $1$) to keep Envelope's large regret at treasure-dominant preferences from hiding the other methods. In the partition panel, lines show the median treasure reached across five seeds and shaded bands the range across seeds; ``None'' denotes no treasure collected.}
    \label{fig:dst_pref_tog}
\end{figure*}

Despite all three methods reaching $99.7\%$ or more of the optimal HV and $99.9\%$ or more of the optimal EU, \autoref{fig:dst_pref_line_tog} shows behaviour that these metrics do not capture. 

For treasure-dominant preferences ($w_0 \gtrsim 0.98$), GPI-LS and D$^3$PO collect Treasure~10 in every seed, whereas Envelope collects no treasure over part of the treasure-dominant region in every seed, the worst possible outcome for the objective these preferences prioritise. Depending on the seed, the failure starts between $w_0 \approx 0.79$ and $w_0 \approx 0.999$. HV and EU miss this because Treasure~10 is reached at other preferences. It is visible in scalarised regret (\autoref{fig:dst_pref_reg_tog}), which is near zero for Envelope except at treasure-dominant preferences, giving it the largest mean utility gap on DST, and in per-objective OCO: treasure stops rising with $w_0$, lowering its OCO to $0.484 \pm 0.334$, while time still varies as expected (OCO $0.984 \pm 0.006$; Supplementary Table~S2). The failure is not explained by undertraining, since Envelope's HV had converged by $200$k steps and the failure persisted at $500$k. Envelope is also the most seed-dependent in agreement with the optimal treasure ($55$--$88\%$ of preferences). We discuss possible reasons in Supplementary Section~A.5.

D$^3$PO selects increasingly distant treasures as $w_0$ grows, but its mapping (\autoref{fig:dst_pref_part_tog}) shows a concertina effect: it leaves Treasure~1 late and reaches Treasure~10 early, squeezing intermediate treasures into a narrow band and skipping some in two of five seeds. It matches the optimal treasure for only $59\%$ of preferences (mean regret $0.149$), concentrated at intermediate preferences (\autoref{fig:dst_pref_reg_tog}). GPI-LS matches the optimal treasures most closely ($93\%$ of preferences, mean regret $0.001$) and is also the most responsive method. Supplementary Figures~S4 and S5 show where each method matches the optimal treasure and which treasure it reaches at each preference.

On DST, the return changes only at a few switching points, so LS is dominated by the few pairs of neighbouring preferences that straddle a switch. GPI-LS, which follows the optimal staircase most closely, has an LS ranging from $0.108$ to $7.500$ across seeds ($0.662$ to $1.731$ for Envelope), since a single such pair can account for its largest value.

\subsection{Minecart}

\begin{figure}[t]
    \centering
    \includegraphics[width=0.95\linewidth]{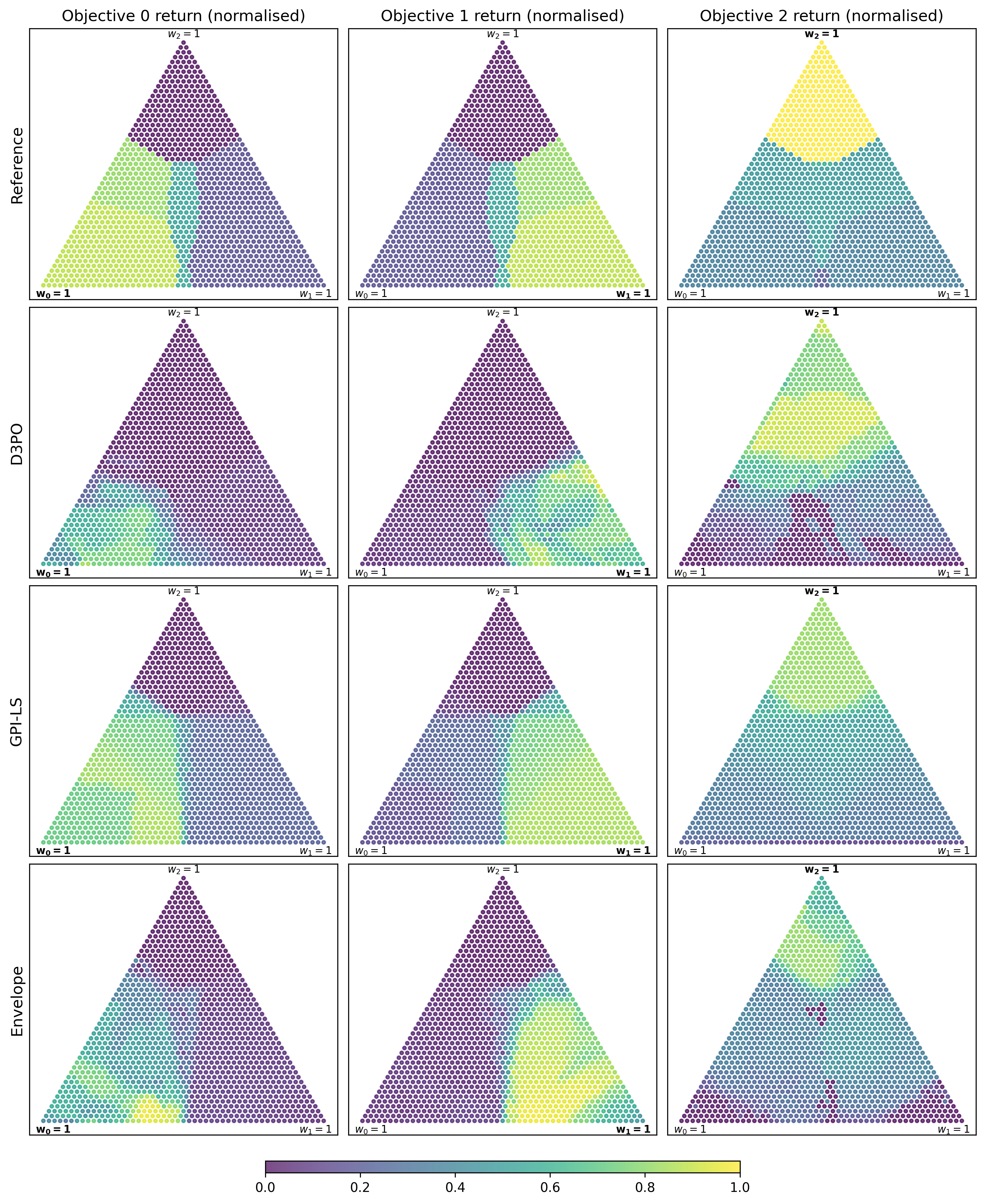}
    \caption{Preference--return relationships across the preference simplex on Minecart for the heuristic reference and the three MORL algorithms. Preference weights $w_0$, $w_1$ and $w_2$ correspond to ore 1, ore 2 and fuel consumption, respectively. Colours indicate normalised objective returns.}
    \label{fig:mine_pref_simplex_all}
\end{figure}

D$^3$PO has hypervolume and expected utility comparable to the other methods on Minecart, yet the weakest responsiveness as shown by the largest utility gap and the lowest CS and OCO. On average, and in three of five seeds, the utility D$^3$PO's conditioned policy delivers is below that of the best fixed solution (Supplementary Table~S1). Per-objective OCO shows where D$^3$PO fails: it is lowest on the ore objectives, especially ore~1, while fuel is comparable to the other methods (Supplementary Table~S2).

The simplexes in \autoref{fig:mine_pref_simplex_all} show that the methods learn very different preference-to-solution mappings, which standard metrics do not capture. The reference mapping has clear regimes: nothing is collected at large fuel weights, ore~1 on the left, ore~2 on the right, and a narrow band between them that collects both. D$^3$PO differs from it most. It stops collecting ore at lower fuel weights (for nearly all preferences with $w_2 \geq 0.4$, against $w_2 \gtrsim 0.5$ for the reference), and its ore regimes are small and unclear, with ore~1 the weakest, in line with its per-objective OCO. GPI-LS largely matches the reference's regimes, including the one where nothing is collected, but switches abruptly between ore~1 and ore~2 without a band where both are collected. Envelope keeps the split between ore~1 on the left and ore~2 on the right, but collects less ore~1 and saves less fuel at large fuel weights than GPI-LS.

Unlike on DST, LS on Minecart is more consistent across seeds and separates GPI-LS from the other two methods: D$^3$PO's and Envelope's LS are both more than twice the reference's on average (in every seed for D$^3$PO), while GPI-LS's is close to it (\autoref{table_res}). Supplementary Figures~S3, S8 and S9 show the fronts, partitions and regret.

\subsection{Fruit-Tree Navigation}

\begin{figure}[t]
    \centering
    \includegraphics[width=0.7\linewidth]{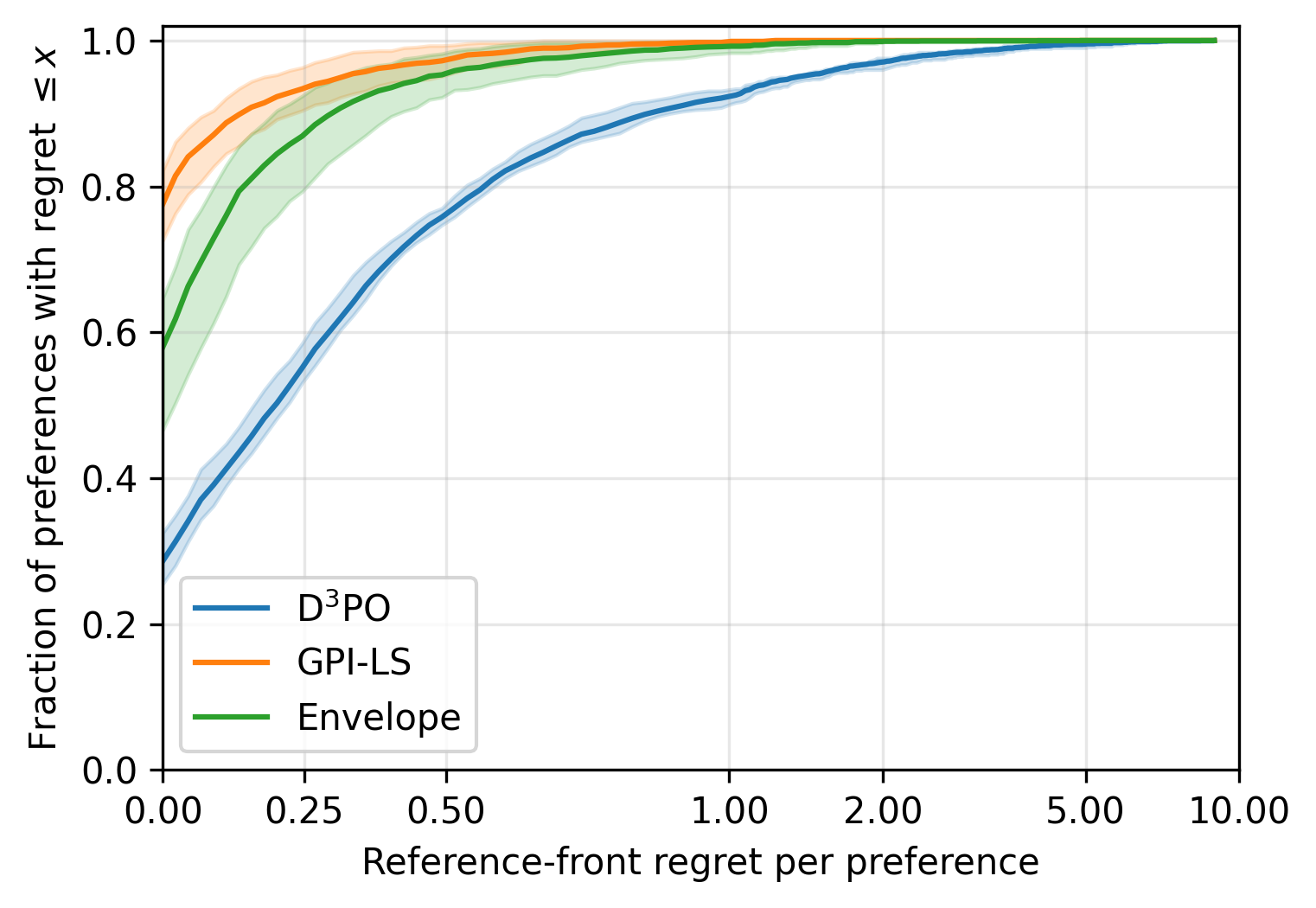}
    \caption{Cumulative distribution of scalarised regret against the exact Pareto front on FTN (1000 evaluation preferences, 5 seeds). The regret axis is symmetric logarithmic (linear up to $1$) to show the full tail. The shaded bands indicate the range across seeds. Curves further towards the upper left indicate better performance.}
    \label{fig:ftn_pref_reg_tog}
\end{figure}

On FTN, both standard and responsiveness metrics identify GPI-LS as best overall (\autoref{table_res}). GPI-LS stays within approximately $2\%$ of the reference on most metrics, while D$^3$PO and Envelope fall behind on the solution-set metrics, with similar values. They differ in responsiveness: Envelope's OCO reaches $97\%$ of the reference value against $81\%$ for D$^3$PO, and its LS is $2\%$ above the reference against $24\%$, suggesting a more erratic preference-to-solution mapping for D$^3$PO.

On FTN, HV is a weak guide to responsiveness. Since every leaf is non-dominated, HV rewards covering leaves even when they are assigned to the wrong preferences. Selecting a leaf uniformly at random for each of the $1{,}000$ evaluation preferences yields approximately $100\%$ of the optimal HV, and the optimal EU, despite ignoring preferences entirely (Supplementary Section~A.3). Even though all three methods reach at least $92\%$ of the optimal HV, D$^3$PO matches the optimal leaf for only $28.6\%$ of preferences and Envelope for $58.0\%$ (Supplementary Table~S3). The regret CDF (\autoref{fig:ftn_pref_reg_tog}) shows how severe the errors of D$^3$PO are, with regret reaching approximately $9$ for some preferences. Supplementary Figure~S1b shows that D$^3$PO's errors are scattered across many leaves, while Envelope recovers most of the optimal leaves.

A possible reason for GPI-LS's stronger performance is its explicit set of policies, which can represent the environment's piecewise-constant mapping more directly than the shared networks of D$^3$PO and Envelope. This is consistent with its near-diagonal partition (Supplementary Figure~S1b).

Yang et al. [2025] report that on FTN, linear-scalarisation methods, including GPI-LS, trail PreCo in hypervolume and cosine similarity, but their hypervolumes are not comparable to ours: PreCo's reported $15.61 \times 10^3$ exceeds the exact optimum even without discounting ($12.58 \times 10^3$). Against the exact Pareto front, GPI-LS attains over $99.5\%$ of the reference HV and the best responsiveness ($\Delta_{\mathrm{EU}} = 0.043$, CS $= 0.927$), so linear scalarisation is not inherently limited on this benchmark.

\textbf{Across environments.} Strong standard metrics did not guarantee responsiveness, and the responsiveness measures exposed different failure modes: Envelope misses regimes of the reference mappings and D$^3$PO's mappings are distorted, while GPI-LS follows the reference mappings most closely. Poor responsiveness is also the larger source of lost utility: each method's mean utility gap exceeds the difference between its EU and the reference EU, so more utility is lost because the policy does not deliver the best solution in its own set than because the set is worse than the reference. Since $\Delta_{\mathrm{EU}}$ needs only the policy's returns, this loss can be detected even when the exact Pareto front is unknown.

\subsection{Recommendations}
\label{sect_recs}

Our results call for a change in how preference-conditioned MORL is evaluated. We recommend the following practices.

\textbf{Evaluate solution quality and realised behaviour.} Hayes et al.~\shortcite{hayes_practical_2022} caution that HV does not reflect user utility. We further show that EU can hide differences in responsiveness, so solution-set metrics should be paired with responsiveness measures (CS, per-objective OCO and the utility gap), which need only the preference--return pairs already collected in standard evaluation.

\textbf{Visualise behaviour across preferences.} Aggregate metrics cannot show where or how preferences are incorrectly followed. Complement them with plots of the response across the preference space, chosen by its dimensionality, as we do for DST, Minecart and FTN. LS summarises how sharply behaviour changes and is best read alongside these plots.

\textbf{Interpret metrics against the environment.} Compare against a reference mapping and meaningful anchors such as the best fixed solution, since high raw scores can be achieved without responding to preferences (Supplementary Table~S1). Regret against the reference then accounts for both sources of lost utility: a solution set that is worse than the reference, and conditioning that fails to deliver the best solution in that set. Where an exact front is unknown, a front pooled across methods and seeds can serve as a best-known reference, although it remains dependent on the solutions found.

\textbf{Standardise evaluation protocols.} Evaluate all methods under a common protocol, including evaluation preferences, discount factors and metric implementations, since these change the reported values and the optimal mapping. Evaluate the current policy rather than accumulated solutions.

\section{Conclusion and Future Work}
\label{sect_concl}

Our evaluation shows that strong solution-set quality does not necessarily translate into appropriate preference responsiveness, and that responsiveness measures separate methods that standard metrics cannot. We therefore advocate evaluating both solution quality and realised preference-conditioned behaviour, with metrics interpreted relative to the environment's trade-offs.

We evaluate three algorithms on three discrete-action environments. Future work should consider additional algorithms, including those that explicitly optimise controllability, as well as continuous-control environments and non-linear scalarisation. A natural next step is to learn preferences from user feedback or a higher-level controller, whose effectiveness depends on the responsiveness of the underlying policy.

\section*{Acknowledgements}
This work is based on the research supported in part by the National Research Foundation (NRF) of South Africa under the Thuthuka Programme (Grant Number: TTK250323305838). The opinions, findings, and conclusions or recommendations expressed are those of the author(s), and the NRF accepts no liability whatsoever in this regard. Computations were performed using facilities provided by the University of Cape Town's ICTS High Performance Computing team: \url{https://ucthpc.uct.ac.za/} -- \url{https://doi.org/10.5281/zenodo.10021612}.

\bibliographystyle{named}
\bibliography{ijcai27}

\clearpage
\setcounter{figure}{0}\setcounter{table}{0}\setcounter{equation}{0}
\renewcommand{\thefigure}{S\arabic{figure}}\renewcommand{\thetable}{S\arabic{table}}\renewcommand{\theequation}{S\arabic{equation}}
\appendix
    
\section{Additional Results}\label{app_res}

This section provides additional results on anchor-scaled performance, per-objective OCO, Pareto front coverage, preference responsiveness and the Envelope target preference. Training performance, environment details and reproduction details are provided in \autoref{app:training}, \autoref{app:env_details} and \autoref{app:reproduction}, respectively.

\subsection{Anchor-Scaled Performance}

To contextualise performance beyond the main results table, we scale HV, EU and CS relative to two anchors:
\begin{equation}
M_{\mathrm{scaled}} =
\frac{M-M_{\mathrm{fixed}}}
{M_{\mathrm{ref}}-M_{\mathrm{fixed}}},
\end{equation}
where $M_{\mathrm{fixed}}$ is the value of the best fixed solution i.e.\ the single reference solution which, used for every preference regardless of the preference, scores highest on the metric, and $M_{\mathrm{ref}}$ is the corresponding reference value. The fixed solution is selected separately for each metric. For HV and EU, the upper anchor is computed from the reference front; for CS, it is computed from the reference preference-to-solution mapping. The conditioned expected utility $\mathrm{EU}_{\mathrm{cond}}$ uses the same anchors as EU, and the utility gap is scaled as $\Delta_{\mathrm{EU}}/(\mathrm{EU}_{\mathrm{ref}}-\mathrm{EU}_{\mathrm{fixed}})$, so zero denotes no utility loss. Cardinality is scaled as $(\mathrm{CD}-1)/(\mathrm{CD}_{\mathrm{ref}}-1)$, since a single solution has $\mathrm{CD}=1$. OCO is divided by its reference value; this is reference scaling, not scaling against a fixed policy, for which the correlation is undefined. SP and LS are not scaled because neither has a suitable fixed-solution anchor.

On Minecart, CD merges non-dominated returns closer than $0.02$ in the min--max normalised return space of \autoref{app:reproduction}, since the stochastic environment yields many near-identical returns. Without merging, the mean CD is $82.2 \pm 34.2$, $389.2 \pm 71.7$ and $152.2 \pm 85.6$ for D$^3$PO, GPI-LS and Envelope.

\autoref{table_anchor_scaled} shows that the benefit of learning multiple solutions differs substantially from the benefit of conditioning behaviour on the preference. On DST, Envelope obtains $99.9\%$ of the EU improvement over a fixed solution, but delivers only $11.3\%$ of that improvement through its conditioned policy. 

On Minecart, D$^3$PO and Envelope exceed the heuristic reference EU, yet their conditioned EU is below the best fixed-solution anchor in three of five seeds, and D$^3$PO's CS is also below its anchor on average. On FTN, Envelope and D$^3$PO have similar anchor-scaled EU ($0.979$ and $0.966$), but differ in conditioned EU ($0.942$ and $0.767$).
\begin{table*}[t]
    \centering
    \begin{tabular}{llrrrrr}
        \toprule
        & & \multicolumn{2}{c}{\textbf{Unscaled Anchors}}
          & \multicolumn{3}{c}{\textbf{Scaled Performance}} \\
        \cmidrule(lr){3-4}
        \cmidrule(lr){5-7}
        \textbf{Env} & \textbf{Metric}
        & \textbf{Fixed} & \textbf{Reference}
        & \textbf{D$^3$PO} & \textbf{GPI-LS}
        & \textbf{Envelope} \\
        \midrule

        \multirow{7}{8em}{\textbf{Deep Sea Treasure $(\gamma=0.99)$}}
        & HV ($\uparrow$) & 656.872 & 854.850
        & 0.987 $\pm$ 0.023 & \textbf{1.000 $\pm$ 0.000} & 0.989 $\pm$ 0.010 \\
        & EU ($\uparrow$) & 3.162 & 5.484
        & 0.999 $\pm$ 0.002 & \textbf{1.000 $\pm$ 0.000} & 0.999 $\pm$ 0.001 \\
        & CD ($\uparrow$) & 1 & 10
        & 0.911 $\pm$ 0.145 & \textbf{1.000 $\pm$ 0.000} & 0.889 $\pm$ 0.111 \\
        \cmidrule(l){2-7}
        & EU$_{\mathrm{cond}}$ ($\uparrow$) & 3.162 & 5.484
        & 0.936 $\pm$ 0.015 & \textbf{0.999 $\pm$ 0.000} & 0.113 $\pm$ 0.639 \\
        & $\Delta_{\mathrm{EU}}$ ($\downarrow$) & 0 & 0
        & 0.063 $\pm$ 0.015 & \textbf{0.001 $\pm$ 0.000} & 0.886 $\pm$ 0.638 \\
        & CS ($\uparrow$) & 0.882 & 0.987
        & 0.743 $\pm$ 0.047 & \textbf{0.999 $\pm$ 0.002} & 0.059 $\pm$ 0.651 \\
        & OCO ($\uparrow$) & -- & 0.979
        & 0.966 $\pm$ 0.010 & \textbf{1.000 $\pm$ 0.001} & 0.750 $\pm$ 0.168 \\

        \midrule

        \multirow{7}{8em}{\textbf{Minecart $(\gamma=0.98)$}}
        & HV ($\uparrow$) & 494.458 & 668.183
        & 1.059 $\pm$ 0.078 & 0.858 $\pm$ 0.429 & \textbf{1.147 $\pm$ 0.055} \\
        & EU ($\uparrow$) & 0.104 & 0.246
        & 1.031 $\pm$ 0.058 & 0.868 $\pm$ 0.400 & \textbf{1.159 $\pm$ 0.033} \\
        & CD ($\uparrow$) & 1 & 20
        & 1.000 $\pm$ 0.204 & 1.421 $\pm$ 0.378 & \textbf{1.474 $\pm$ 0.459} \\
        \cmidrule(l){2-7}
        & EU$_{\mathrm{cond}}$ ($\uparrow$) & 0.104 & 0.246
        & $-$0.558 $\pm$ 0.770 & \textbf{0.590 $\pm$ 0.556} & $-$0.242 $\pm$ 0.795 \\
        & $\Delta_{\mathrm{EU}}$ ($\downarrow$) & 0 & 0
        & 1.588 $\pm$ 0.745 & \textbf{0.279 $\pm$ 0.258} & 1.400 $\pm$ 0.772 \\
        & CS ($\uparrow$) & 0.826 & 0.949
        & $-$0.455 $\pm$ 0.584 & \textbf{0.708 $\pm$ 0.388} & 0.192 $\pm$ 0.676 \\
        & OCO ($\uparrow$) & -- & 0.838
        & 0.632 $\pm$ 0.113 & \textbf{0.887 $\pm$ 0.144} & 0.709 $\pm$ 0.197 \\

        \midrule

        \multirow{7}{8em}{\textbf{Fruit-Tree Navigation\\$(\gamma=0.99)$}}
        & HV ($\uparrow$) & 2243.260 & 9302.378
        & 0.897 $\pm$ 0.049 & \textbf{0.996 $\pm$ 0.005} & 0.923 $\pm$ 0.048 \\
        & EU ($\uparrow$) & 3.758 & 5.407
        & 0.966 $\pm$ 0.016 & \textbf{0.999 $\pm$ 0.002} & 0.979 $\pm$ 0.017 \\
        & CD ($\uparrow$) & 1 & 64
        & 0.778 $\pm$ 0.071 & \textbf{0.990 $\pm$ 0.009} & 0.832 $\pm$ 0.104 \\
        \cmidrule(l){2-7}
        & EU$_{\mathrm{cond}}$ ($\uparrow$) & 3.758 & 5.407
        & 0.767 $\pm$ 0.004 & \textbf{0.973 $\pm$ 0.010} & 0.942 $\pm$ 0.024 \\
        & $\Delta_{\mathrm{EU}}$ ($\downarrow$) & 0 & 0
        & 0.199 $\pm$ 0.019 & \textbf{0.026 $\pm$ 0.012} & 0.036 $\pm$ 0.013 \\
        & CS ($\uparrow$) & 0.663 & 0.934
        & 0.765 $\pm$ 0.003 & \textbf{0.972 $\pm$ 0.010} & 0.939 $\pm$ 0.025 \\
        & OCO ($\uparrow$) & -- & 0.776
        & 0.808 $\pm$ 0.013 & \textbf{0.983 $\pm$ 0.004} & 0.970 $\pm$ 0.011 \\
        \bottomrule
    \end{tabular}
    \caption{Anchor-scaled performance comparison (mean $\pm$ standard deviation across five seeds), alongside the unscaled anchor values. HV, EU, EU$_{\mathrm{cond}}$ and CS are scaled relative to the best fixed reference solution for the respective metric (0) and the reference (1). The utility gap is divided by the EU anchor range, CD is scaled relative to one solution and the reference cardinality (on Minecart, after merging returns closer than $0.02$ in normalised return space), and OCO is divided by the reference value. OCO is undefined for a fixed solution. The anchors are not universal bounds: scaled values can lie outside $[0,1]$, particularly for Minecart, whose reference front is heuristic. Bold indicates the best mean among methods. SP and LS are omitted.}
    \label{table_anchor_scaled}
\end{table*}

\subsection{Per-Objective OCO}

\begin{table*}[t]
    \centering
    \caption{Per-objective OCO (mean $\pm$ standard deviation across five seeds). OCO in the main table is the mean over objectives. For two objectives and a monotone staircase response, the two values coincide (the optimum, GPI-LS and D$^3$PO on DST). $^\dagger$Reference value on Minecart's heuristic front, which is not an exact optimum.}
    \label{tab:oco_per_objective}
    \small
    \begin{tabular}{l|l|c|c|c|c}
        \hline
        \textbf{Env} & \textbf{Objective} & \textbf{Reference} & \textbf{D$^3$PO} & \textbf{GPI-LS} & \textbf{Envelope} \\
        \hline
        \multirow{2}{*}{DST}
         & Treasure & \textit{0.979} & $0.946 \pm 0.010$ & $0.979 \pm 0.001$ & $0.484 \pm 0.334$ \\
         & Time     & \textit{0.979} & $0.946 \pm 0.010$ & $0.979 \pm 0.001$ & $0.984 \pm 0.006$ \\
        \hline
        \multirow{3}{*}{Minecart}
         & Ore 1 & \textit{0.823}$^\dagger$ & $0.303 \pm 0.250$ & $0.689 \pm 0.256$ & $0.419 \pm 0.362$ \\
         & Ore 2 & \textit{0.820}$^\dagger$ & $0.540 \pm 0.170$ & $0.791 \pm 0.008$ & $0.735 \pm 0.081$ \\
         & Fuel  & \textit{0.872}$^\dagger$ & $0.747 \pm 0.107$ & $0.752 \pm 0.352$ & $0.629 \pm 0.174$ \\
        \hline
        \multirow{6}{*}{FTN}
         & Obj.\ 1 & \textit{0.818} & $0.630 \pm 0.027$ & $0.797 \pm 0.015$ & $0.794 \pm 0.024$ \\
         & Obj.\ 2 & \textit{0.797} & $0.634 \pm 0.039$ & $0.780 \pm 0.013$ & $0.777 \pm 0.008$ \\
         & Obj.\ 3 & \textit{0.773} & $0.602 \pm 0.029$ & $0.767 \pm 0.023$ & $0.765 \pm 0.013$ \\
         & Obj.\ 4 & \textit{0.758} & $0.658 \pm 0.048$ & $0.750 \pm 0.007$ & $0.727 \pm 0.021$ \\
         & Obj.\ 5 & \textit{0.763} & $0.640 \pm 0.051$ & $0.749 \pm 0.009$ & $0.730 \pm 0.013$ \\
         & Obj.\ 6 & \textit{0.745} & $0.597 \pm 0.048$ & $0.733 \pm 0.013$ & $0.722 \pm 0.020$ \\
        \hline
    \end{tabular}
\end{table*}

\autoref{tab:oco_per_objective} breaks the aggregate OCO down by objective. On DST, treasure and time give the same value for the reference, GPI-LS and D$^3$PO. With two objectives the preference weights are $w_0$ and $w_1=1-w_0$, so as one rises the other falls. Along the optimal front, more treasure also always costs more time, so the two correlations coincide. Envelope's values differ because treasure falls to zero at the highest treasure weights while time keeps worsening, so the two returns no longer trade off along the staircase. Its time OCO ($0.984$) slightly exceeds the reference ($0.979$), but this does not indicate better behaviour: the optimal staircase has tied returns and uneven preference intervals, and an evenly spaced $10$-step staircase would score approximately $0.995$.

On Minecart, D$^3$PO's lower OCO comes from the ore objectives, especially ore~1 ($0.303$ against $0.823$ for the reference), while its fuel OCO ($0.747$) is comparable to GPI-LS ($0.752$) and Envelope ($0.629$). Envelope is below the reference on ore~1 ($0.419$) and, less so, on ore~2 ($0.735$), and has the lowest fuel OCO, which is consistent with its saving less fuel at large fuel weights. Envelope's ore~1 OCO and GPI-LS's fuel OCO vary strongly across seeds ($0.419 \pm 0.362$ and $0.752 \pm 0.352$). Since the Minecart reference is heuristic, values close to or above it are not evidence of optimal behaviour.

On FTN, the ordering GPI-LS $>$ Envelope $>$ D$^3$PO holds on all six objectives, with Envelope close to GPI-LS. GPI-LS stays within approximately $0.02$ of the reference on each objective. Unlike the objective-specific failures on DST and Minecart, the lower OCO of Envelope and D$^3$PO is spread across objectives. Even the optimal policy has an aggregate OCO of only $0.776$, for two reasons. First, the optimal leaf depends on all six weights together, so raising one objective's weight does not always raise that objective's return: another weight can favour a leaf that is worse on it. Second, the optimal response is piecewise constant, so many preferences share the same leaf and therefore the same return. These ties cap the rank correlation below $1$.

A further reason to report per-objective values is that the aggregate OCO is computed only over objectives whose weights and returns both vary, since the correlation is otherwise undefined. A policy whose return on an objective stays constant where changes are expected could therefore look better than it is. All objectives are included in every case shown.

\subsection{Preference Responsiveness on FTN}

\begin{figure*}[t]
    \centering
    \begin{subfigure}[b]{0.62\textwidth}
        \centering
        \includegraphics[width=\linewidth]{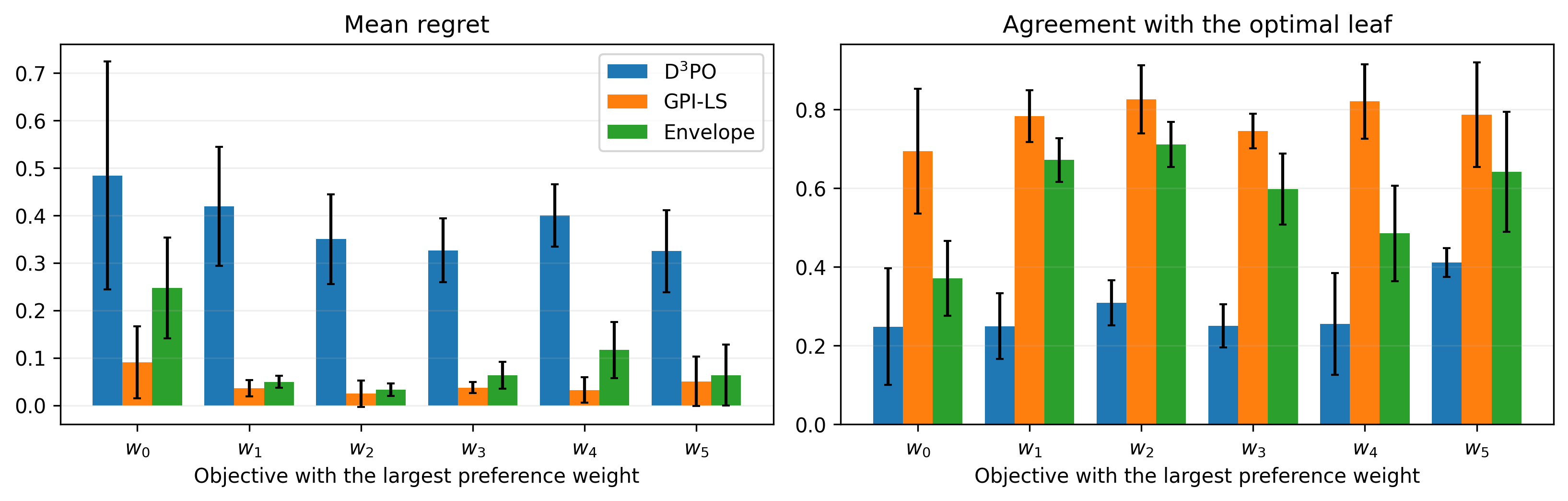}
        \caption{Dominant objective}
        \label{fig:ftn_pref_dom_tog}
    \end{subfigure}

    \medskip
    \begin{subfigure}[b]{0.98\textwidth}
        \centering
        \includegraphics[width=\linewidth]{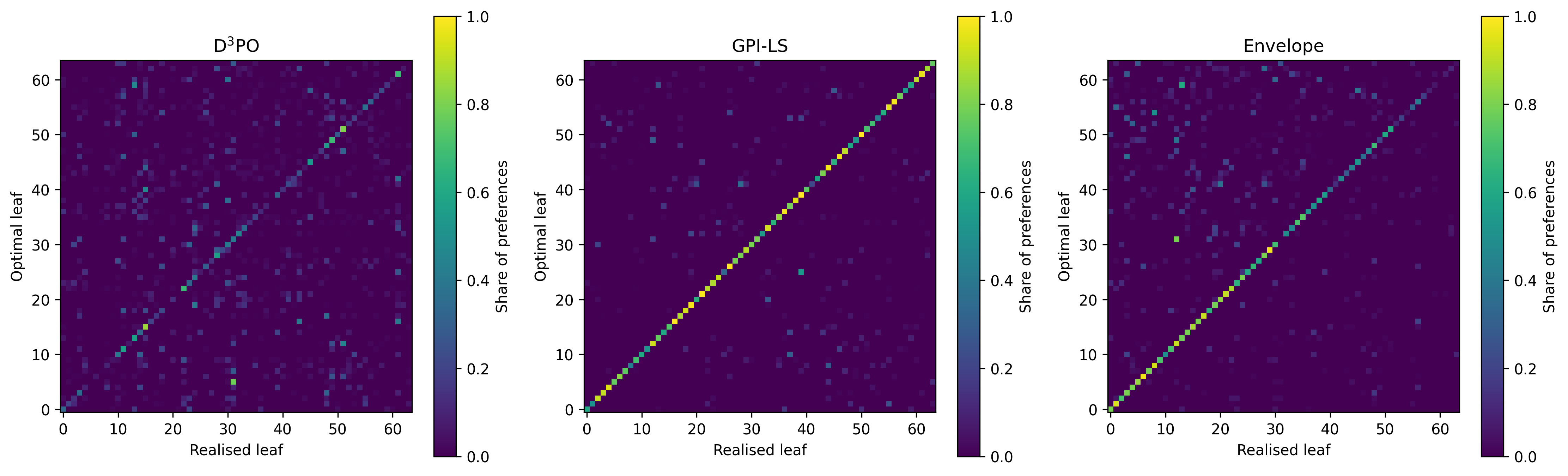}
        \caption{Preference partition}
        \label{fig:ftn_pref_part_tog}
    \end{subfigure}
    \caption{Additional preference responsiveness analysis of
    MORL algorithms on FTN (1000 evaluation preferences, 5 seeds). (a) Regret and agreement with the optimal leaf, grouped by the objective with the largest preference weight. (b) Optimal leaf versus the leaf reached by the policy, expressed as a proportion of preferences per optimal leaf. Mass on the diagonal indicates correct preference-to-leaf mapping.}
    \label{fig:ftn_pref_tog}
\end{figure*}

\autoref{fig:ftn_pref_tog} extends the regret analysis in the main paper. GPI-LS, Envelope and D$^3$PO choose the optimal leaf for $77.6\%$, $58.0\%$ and $28.6\%$ of preferences (\autoref{table_regret}). The partition plot (\autoref{fig:ftn_pref_part_tog}) shows which leaves are chosen instead of the optimal one: Envelope recovers most of the optimal leaves, whereas D$^3$PO's errors are spread across many leaves. The breakdown by dominant objective (\autoref{fig:ftn_pref_dom_tog}) shows that GPI-LS's advantage holds for every objective.

Training-time evaluation on FTN uses 200 preferences, which cover only 55 of the 64 leaves even for the reference mapping (HV 7,631, $82\%$ of the full-front HV of 9,302), so training-curve HV is lower than the final values. With 1,000 preferences the reference covers all 64 leaves, which is why the final evaluation uses them. HV on FTN reflects leaf coverage, not whether leaves are assigned to the right preferences: a policy that selects a leaf at random for each preference reaches $98\%$ of the full-front HV with $200$ preferences and $100\%$ with $1{,}000$ (mean over 300 random draws; using 1,000 draws does not change these values). The same holds for EU, which depends only on the set of returns reached, and $1{,}000$ random draws cover essentially all $64$ leaves.

\begin{table*}[t]
\centering
    \begin{tabular}{l|c|c|c}
        \hline
        \textbf{Metric} & \textbf{D$^3$PO} & \textbf{GPI-LS} & \textbf{Envelope} \\
        \hline
        Mean regret ($\downarrow$) & 0.384 $\pm$ 0.007 & \textbf{0.045 $\pm$ 0.017} & 0.095 $\pm$ 0.040 \\
        Agreement (\%, $\uparrow$) & 28.6 $\pm$ 2.7 & \textbf{77.6 $\pm$ 3.6} & 58.0 $\pm$ 8.4 \\
        \hline
    \end{tabular}
\caption{Preference-level performance on FTN (1000 evaluation preferences; mean $\pm$ standard deviation across five seeds). Regret is the utility of the best leaf minus the utility of the realised return under the same preference, averaged over preferences. Agreement is the share of preferences for which the leaf nearest to the policy's (normalised) return is the optimal leaf.}
\label{table_regret}
\end{table*}

\subsection{Pareto Front Visualisation}
\begin{figure}[t]
    \centering
    \includegraphics[width=\linewidth]{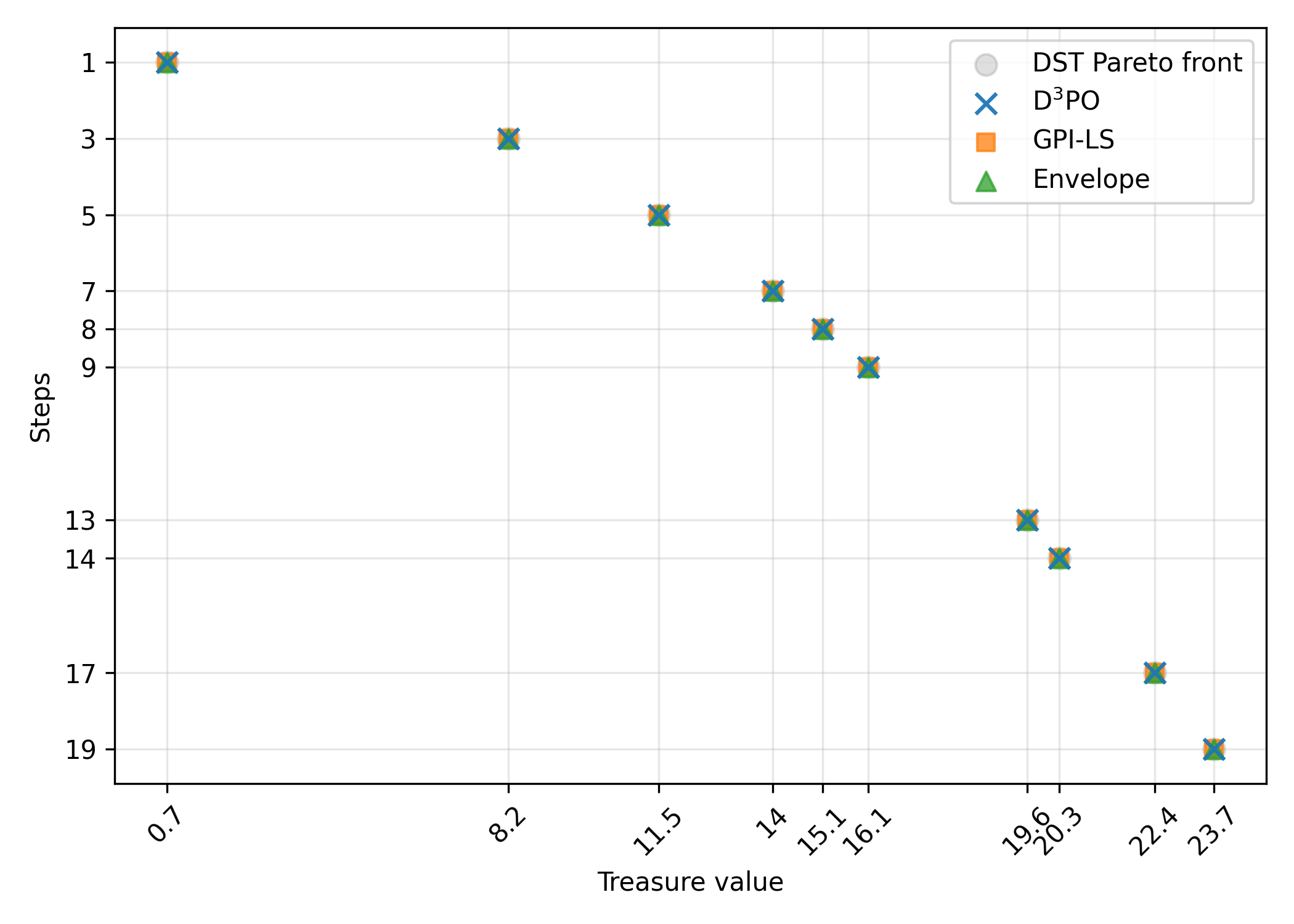}
    \caption{DST Pareto Front Comparison}
    \label{fig:dst_front}
\end{figure}

\begin{figure}[t]
    \centering
    \includegraphics[width=\linewidth]{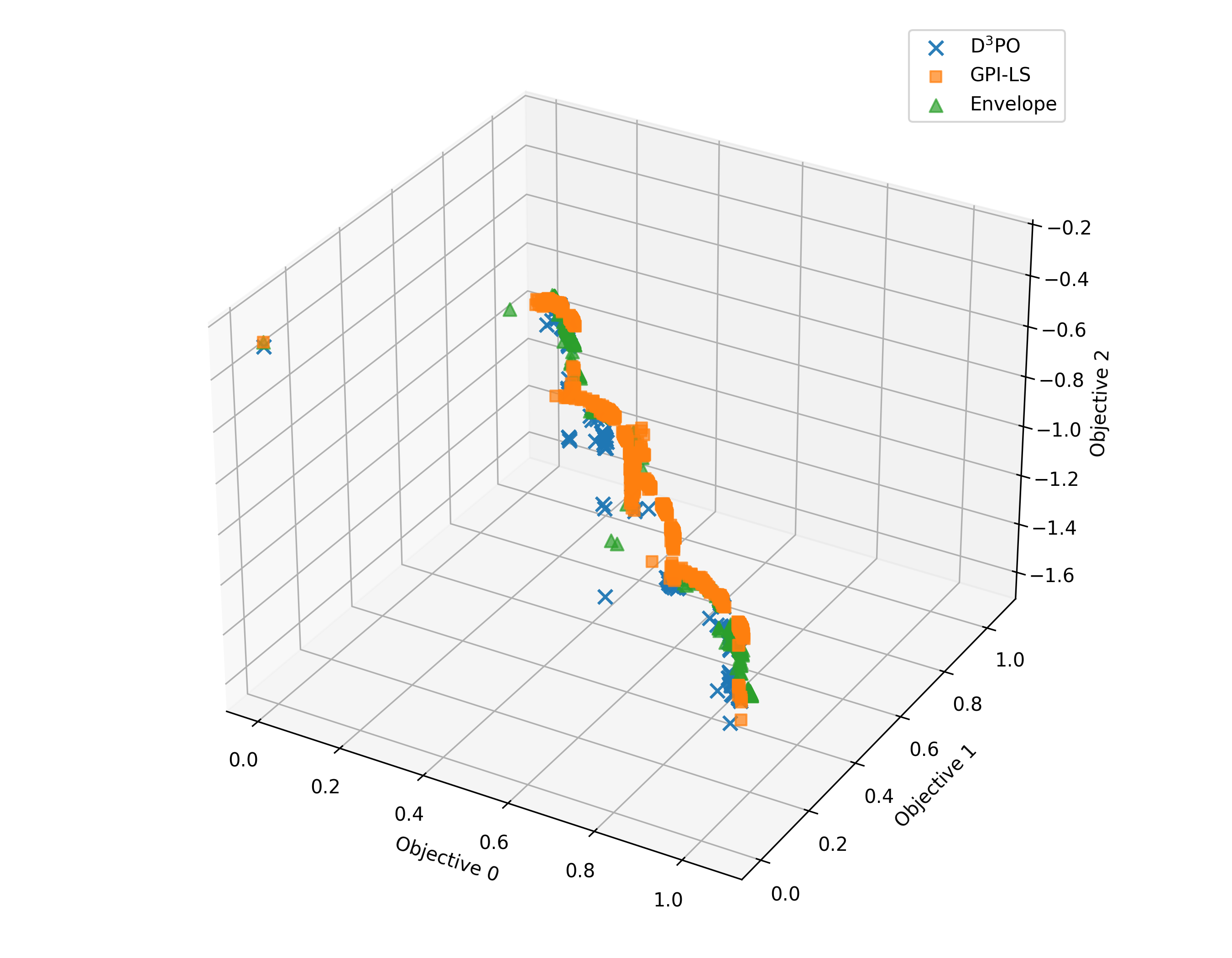}
    \caption{Minecart Pareto Front Comparison}
    \label{fig:mine_all_front}
\end{figure}

\autoref{fig:dst_front} and \autoref{fig:mine_all_front} show the non-dominated returns found by each algorithm on DST and Minecart, respectively. These plots complement the preference-response analysis in the main paper by showing the coverage of the outcome space without indicating which preference produced each return.

\subsection{Optimal Preference Partition on Deep Sea Treasure}
\label{app:dst_partition}

\begin{figure}[t]
    \centering
    \includegraphics[width=\linewidth]{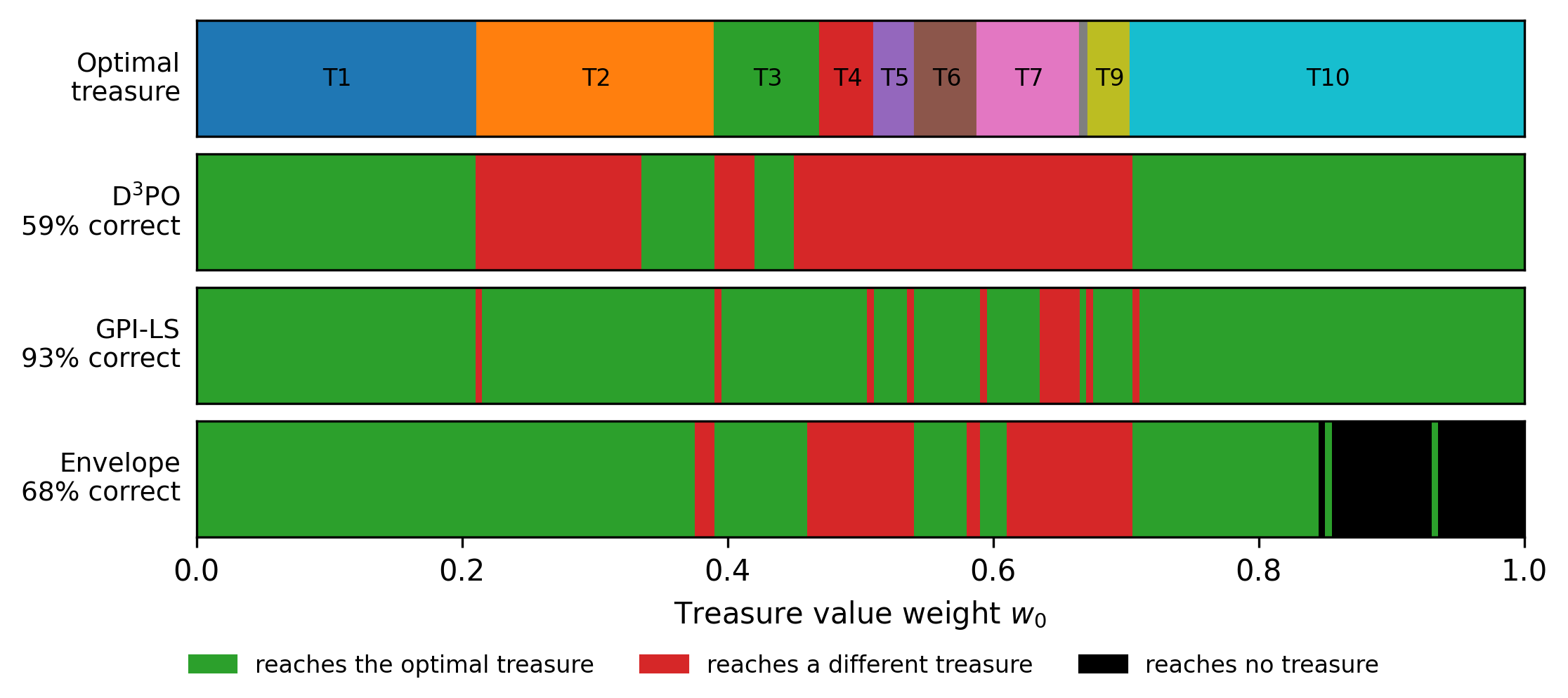}
    \caption{Match between the treasure reached by each algorithm and the optimal treasure across the preference range on DST.}
    \label{fig:dst_part_match}
\end{figure}

\begin{figure}[t]
    \centering
    \includegraphics[width=\linewidth]{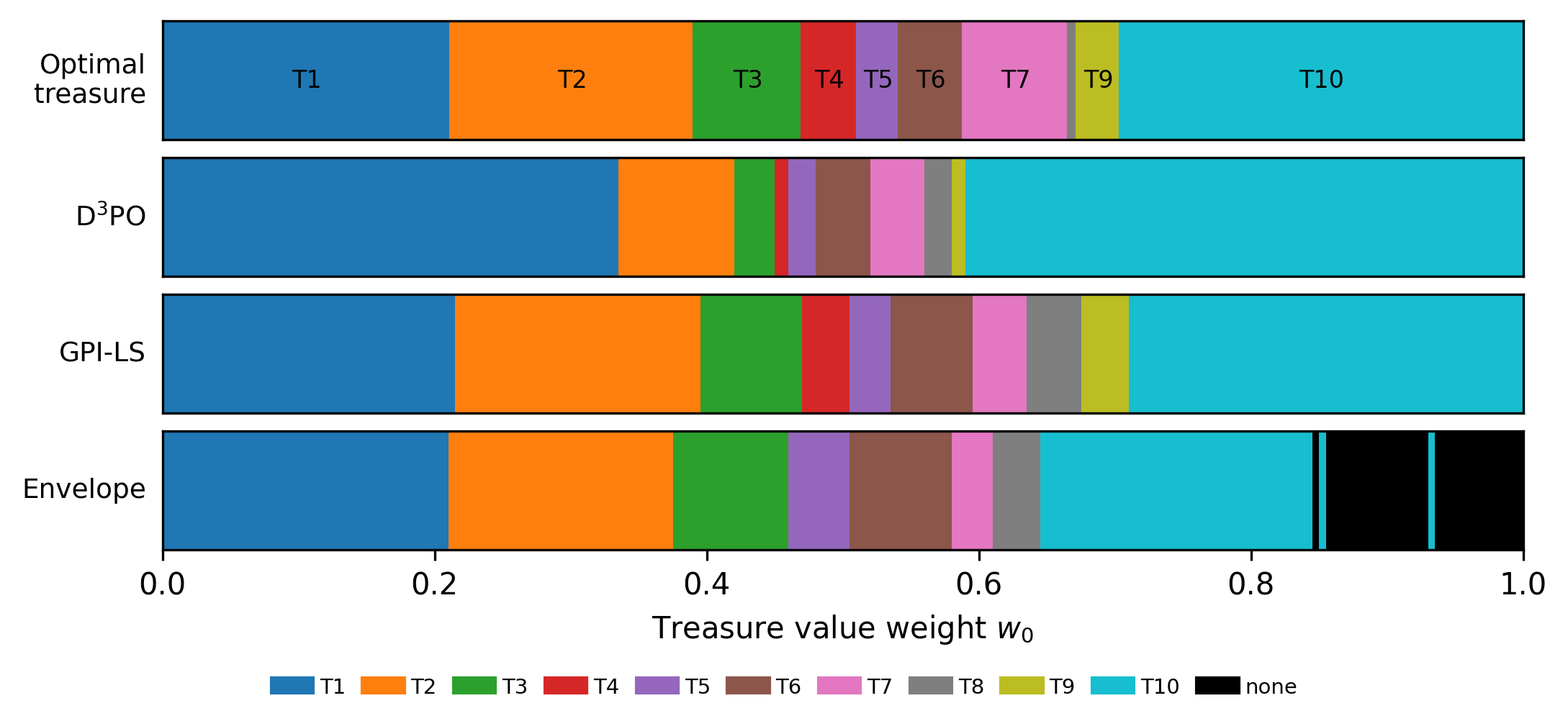}
    \caption{Preference strips on DST: the treasure reached by each algorithm at each preference, compared with the optimal partition.}
    \label{fig:dst_part_strip}
\end{figure}

\begin{figure*}[t]
    \centering
    \includegraphics[width=\linewidth]{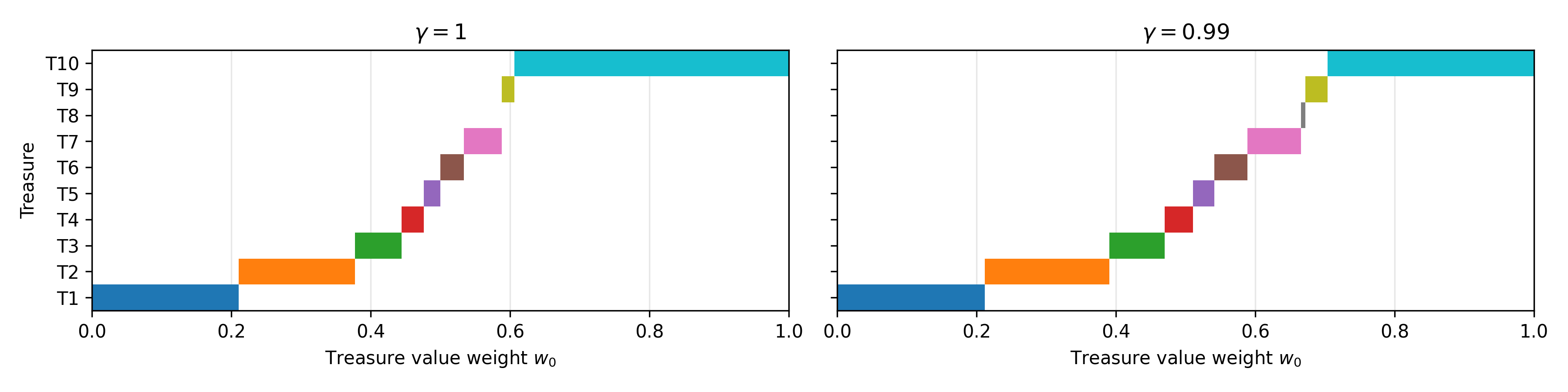}
    \caption{DST Supported Preference Intervals under Linear Scalarisation}
    \label{fig:dst_intervals}
\end{figure*}

\autoref{fig:dst_part_match} and \autoref{fig:dst_part_strip} compare the preference partition reached by each algorithm with the optimal partition on DST; \autoref{fig:dst_intervals} shows the optimal partition itself.

The partition panel in the main paper (Figure~1c) uses the median across seeds because treasure indices are ordinal. The median is always a treasure that some seed reaches, whereas a mean would produce treasures no seed visits.

\autoref{fig:dst_intervals} shows, for each preference weight $w_0 \in [0,1]$ (with $w_1 = 1 - w_0$), which treasure maximises the linear utility $w_0 r_0 + w_1 r_1$, where $r_0$ is the treasure value and $r_1$ is the negative number of steps. Low $w_0$ favours reaching a treasure quickly, and high $w_0$ favours the most valuable treasure. The left panel uses undiscounted returns ($\gamma=1$) and the right panel the discount factor of our experiments ($\gamma=0.99$).

The two panels differ in two ways. First, Treasure~8 is optimal only under discounting. At $\gamma=1$ it is Pareto-optimal but lies exactly on the line between Treasures~7 and 9, so it only ties with them at $w_0=1/1.7\approx0.588$ and is never strictly preferred. Discounting makes the returns nonlinear in the number of steps, so the three points are no longer collinear and Treasure~8 is optimal for a narrow interval ($w_0\approx0.67$). All $10$ treasures are therefore supported in our experiments.

Second, discounting shifts the boundaries towards higher $w_0$, because distant treasures lose value. Treasure~10 is optimal from $w_0\approx 0.61$ at $\gamma=1$ but only from $w_0\approx 0.70$ at $\gamma=0.99$, so treasure-dominant preferences cover a smaller part of the weight range. The discount factor therefore changes which solutions are supported and which treasure each preference should reach, so it is an essential part of the evaluation protocol, not a detail. Metrics such as regret and agreement are only comparable across methods when all of them, and the reference, use the same $\gamma$.

\begin{figure*}[t]
    \centering
    \begin{subfigure}[b]{0.32\textwidth}
        \centering
        \includegraphics[width=\linewidth]{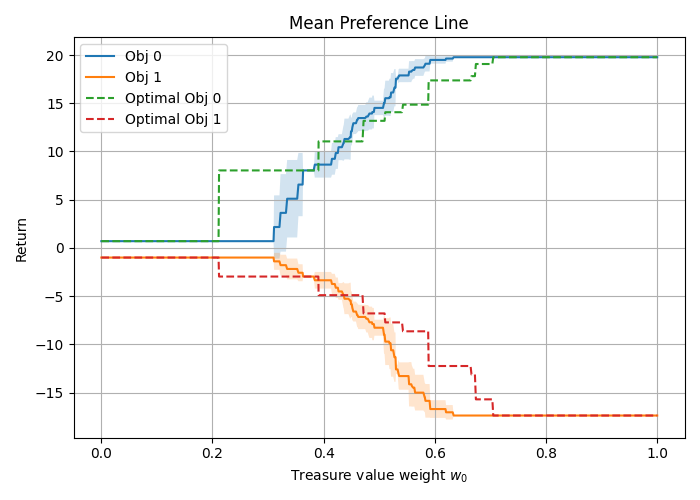}
        \caption{D$^3$PO}
        \label{fig:dst_pref_line_d3po}
    \end{subfigure}
    \hfill
    \begin{subfigure}[b]{0.32\textwidth}
        \centering
        \includegraphics[width=\linewidth]{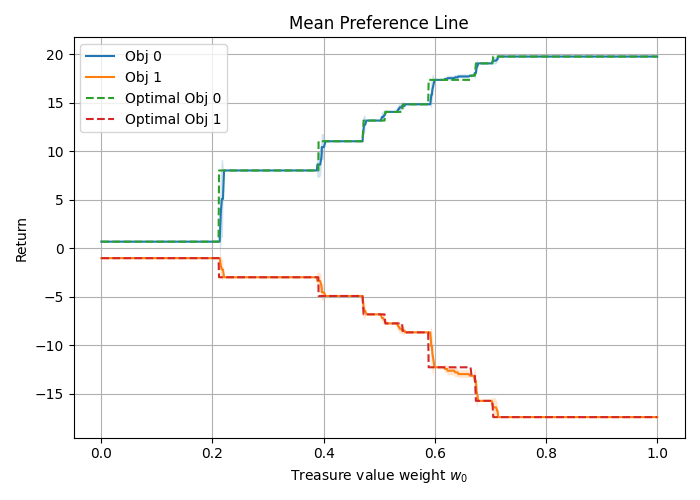}
        \caption{GPI-LS}
        \label{fig:dst_pref_line_gpi}
    \end{subfigure}
    \hfill
    \begin{subfigure}[b]{0.32\textwidth}
        \centering
        \includegraphics[width=\linewidth]{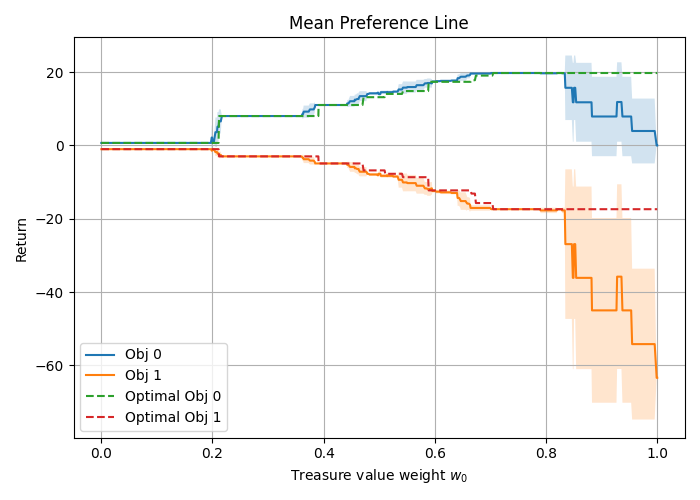}
        \caption{Envelope}
        \label{fig:dst_pref_line_env}
    \end{subfigure}
    \caption{Preference lines of MORL algorithms on DST.}
    \label{fig:dst_pref_line}
\end{figure*}

\autoref{fig:dst_pref_line} shows the preference lines of each
algorithm on DST separately (\autoref{fig:dst_pref_line_d3po},
\autoref{fig:dst_pref_line_gpi}, \autoref{fig:dst_pref_line_env});
the main paper presents their combined preference-response curves.

\textbf{Possible explanations for Envelope's failure on DST.} As discussed in the main paper, Envelope collects no treasure over part of the treasure-dominant region in every seed, starting between $w_0 \approx 0.79$ and $w_0 \approx 0.999$. The failure is not explained by undertraining, nor by how the target preference is selected: with a softmax-sampled target instead of argmax (\autoref{sect_envelope_target}), four of five seeds fail, from $w_0 \gtrsim 0.98$ in three of them and from $w_0 \approx 0.89$ in the fourth (\autoref{fig:envelope_softmax}). Neither random preference sampling nor off-policy learning is sufficient on its own to cause it: D$^3$PO samples preferences randomly and GPI-LS is off-policy, yet neither fails.

Several features may make the boundary harder for Envelope. Preferences near the extremes are sampled rarely, whereas GPI-LS trains at the extreme weights explicitly and D$^3$PO's diversity term separates behaviour across nearby preferences. Envelope also shares one network across all preferences and bootstraps from the best action and preference, so boundary errors can persist.

Even though DST is a seemingly simple environment, the boundary is difficult: its reward is sparse and terminal, and the most valuable treasure is the farthest, so a high treasure weight requires committing to a long sequence of actions. This may also explain Envelope's seed dependence, since whether and when the deep treasure is discovered depends on exploration. On other environments Envelope's difficulties appear differently, for example as a missing regime on Minecart. Confirming them would require targeted ablations of Envelope, separate from this evaluation.

\subsection{Additional Preference Responses on Minecart}

\begin{figure*}[t]
    \centering
    \begin{subfigure}[b]{0.32\textwidth}
        \centering
        \includegraphics[width=\linewidth]{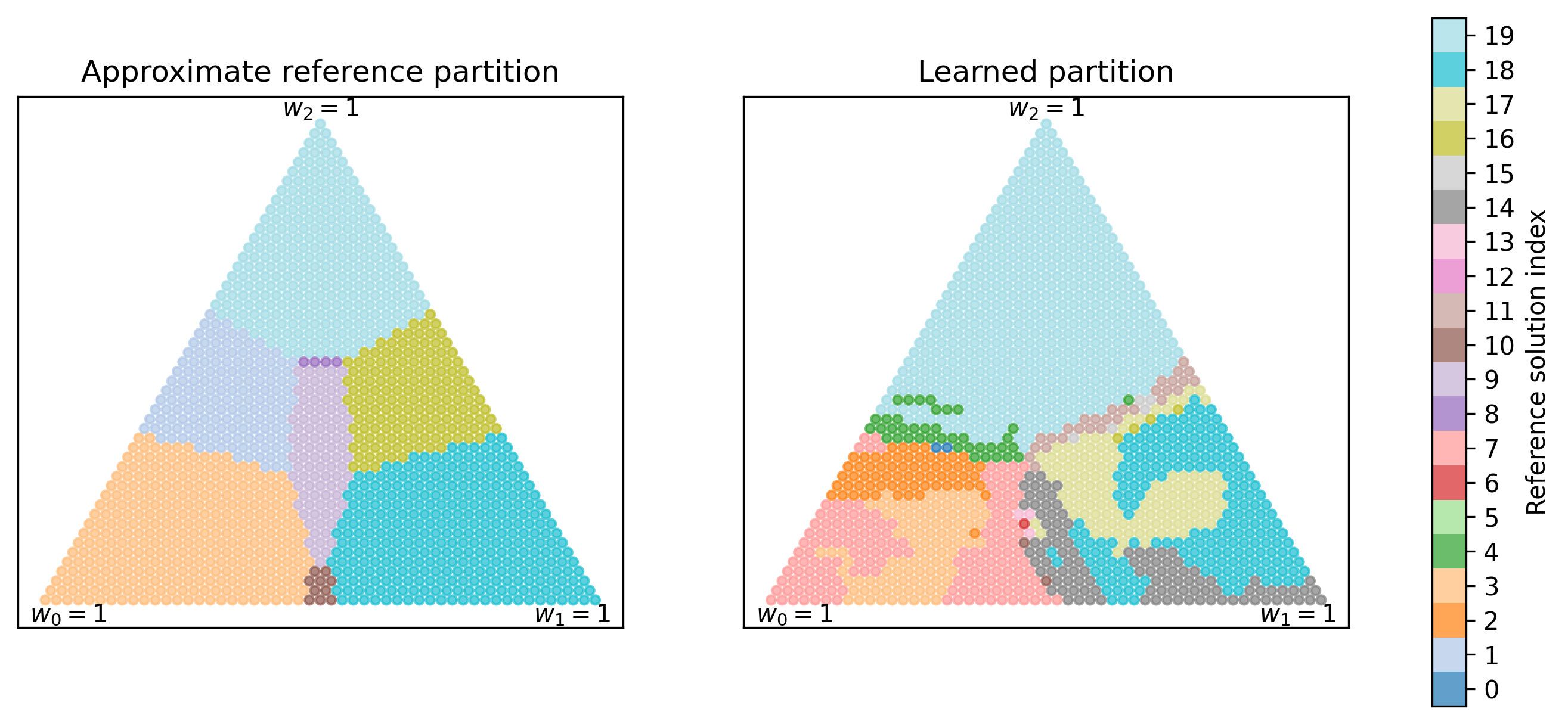}
        \caption{D$^3$PO}
        \label{fig:mine_pref_part_d3po}
    \end{subfigure}
    \hfill
    \begin{subfigure}[b]{0.32\textwidth}
        \centering
        \includegraphics[width=\linewidth]{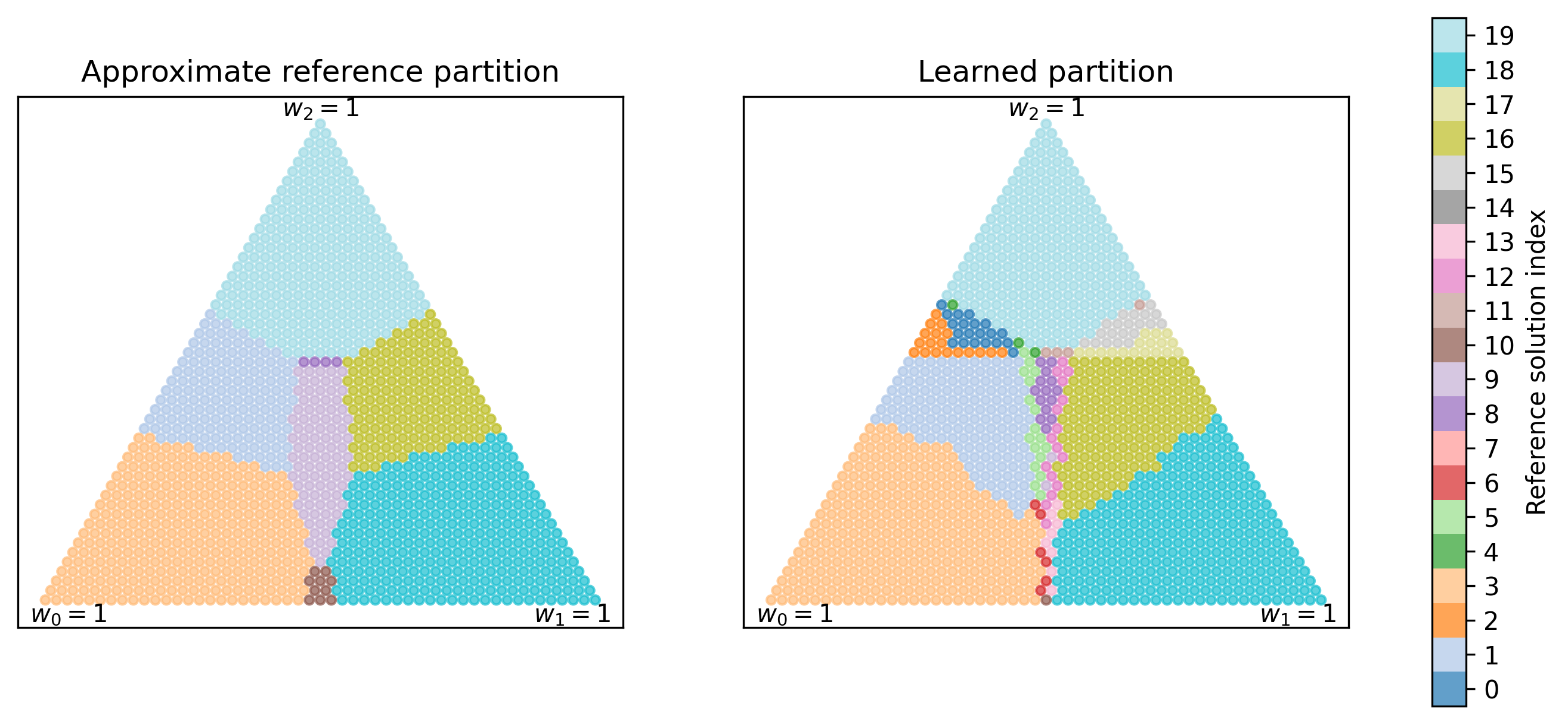}
        \caption{GPI-LS}
        \label{fig:mine_pref_part_gpi}
    \end{subfigure}
    \hfill
    \begin{subfigure}[b]{0.32\textwidth}
        \centering
        \includegraphics[width=\linewidth]{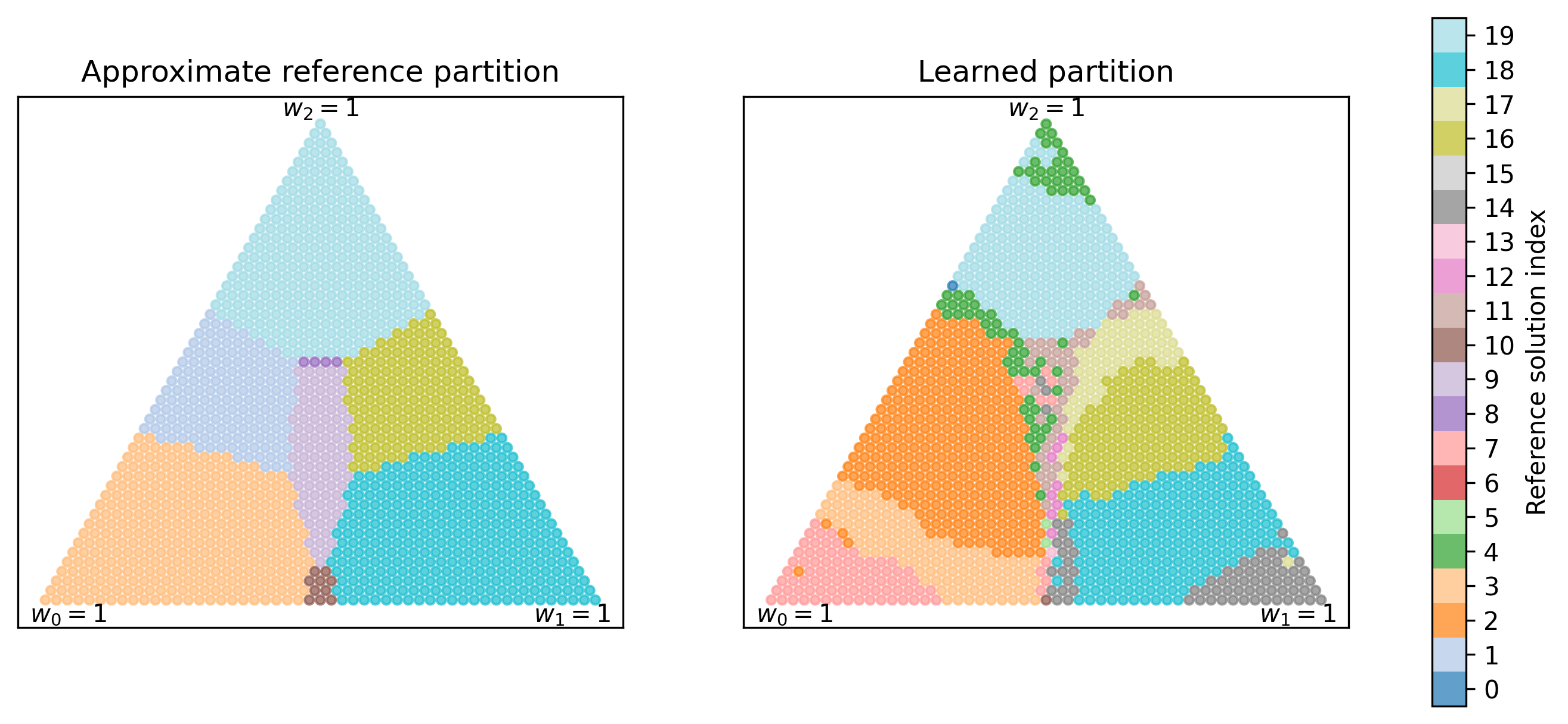}
        \caption{Envelope}
        \label{fig:mine_pref_part_env}
    \end{subfigure}
    \caption{Preference partitions of MORL algorithms on Minecart.}
    \label{fig:mine_pref_part_all}
\end{figure*}

\begin{figure*}[t]
    \centering
    \begin{subfigure}[b]{0.32\textwidth}
        \centering
        \includegraphics[width=\linewidth]{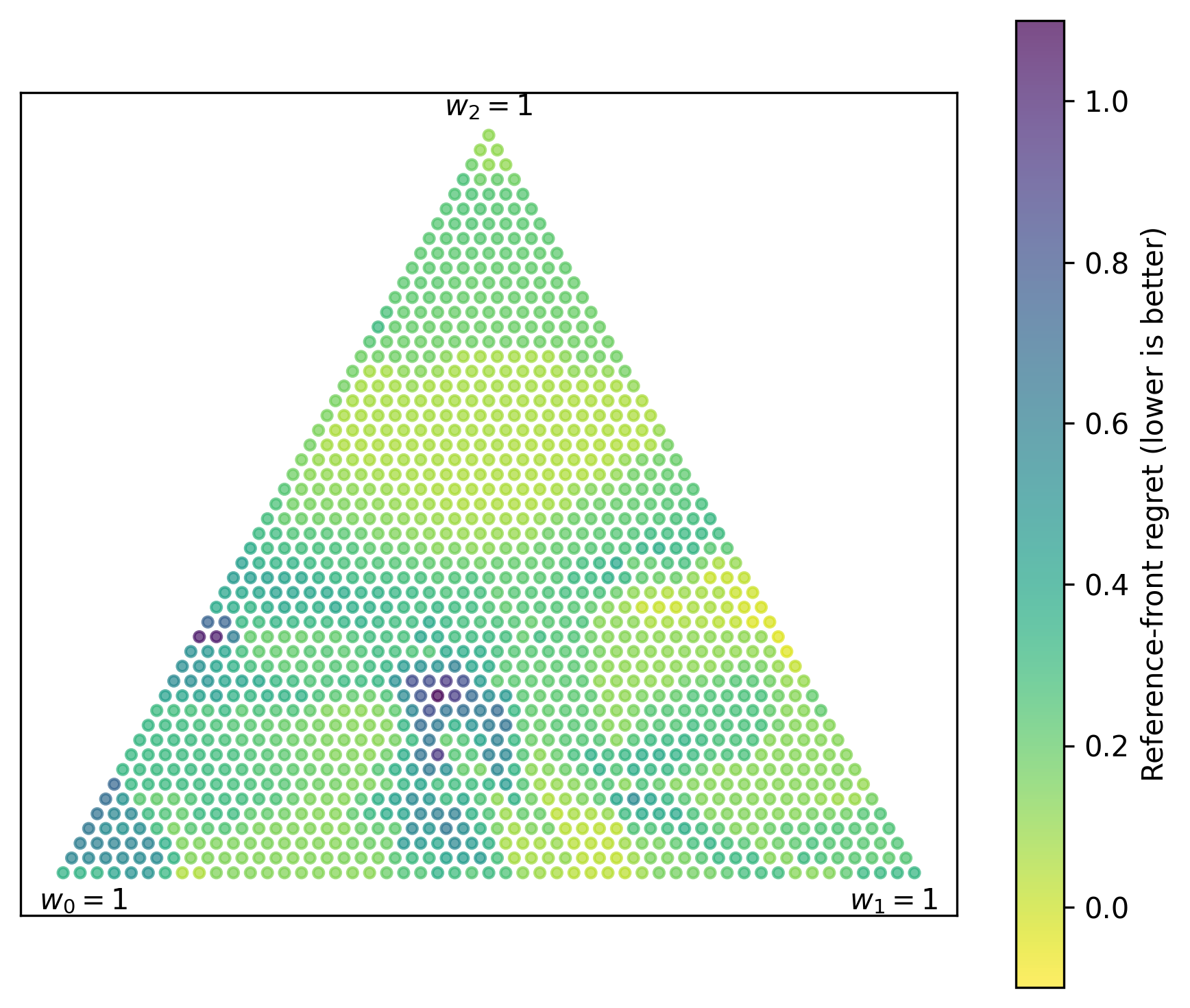}
        \caption{D$^3$PO}
        \label{fig:mine_pref_reg_d3po}
    \end{subfigure}
    \hfill
    \begin{subfigure}[b]{0.32\textwidth}
        \centering
        \includegraphics[width=\linewidth]{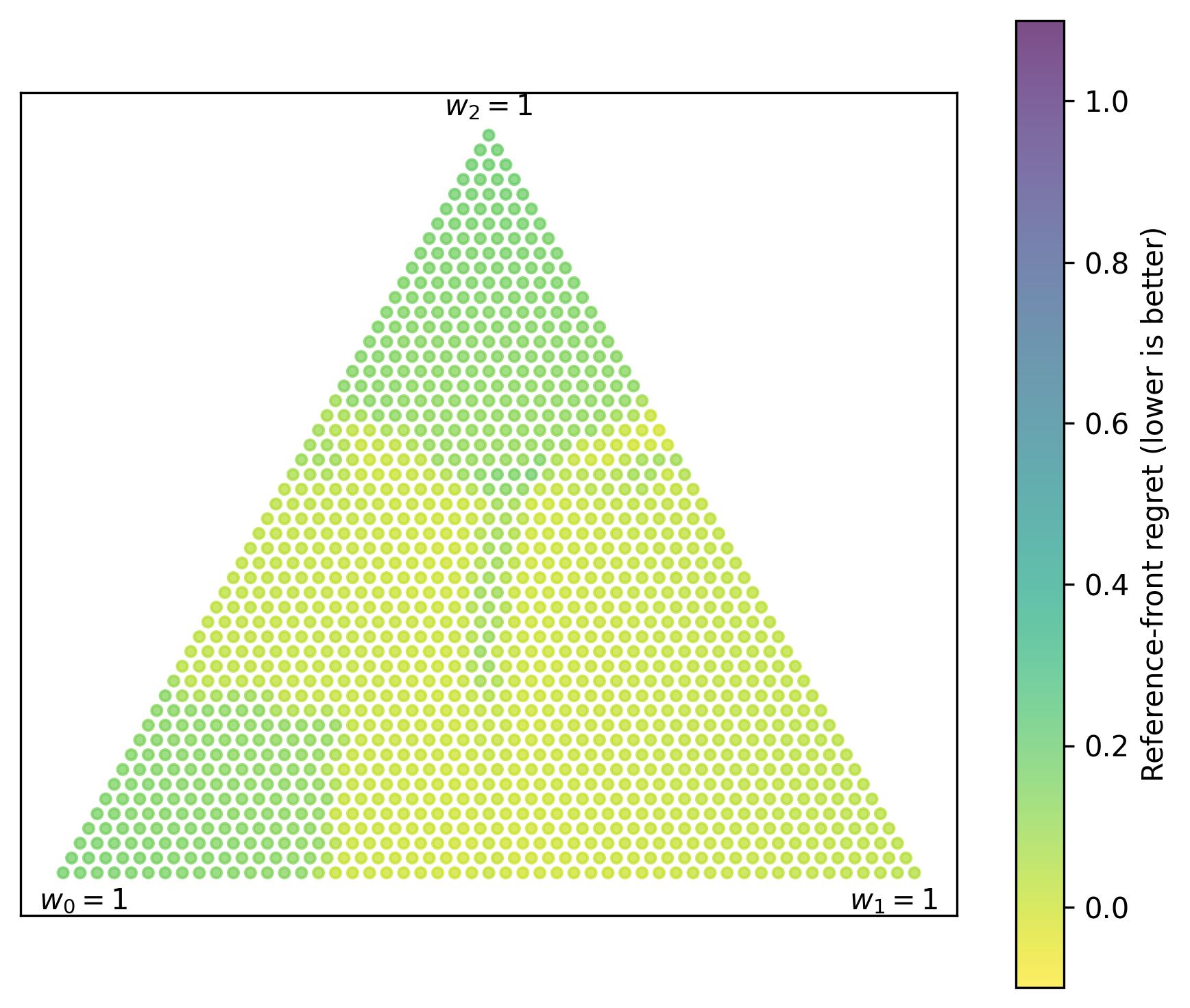}
        \caption{GPI-LS}
        \label{fig:mine_pref_reg_gpi}
    \end{subfigure}
    \hfill
    \begin{subfigure}[b]{0.32\textwidth}
        \centering
        \includegraphics[width=\linewidth]{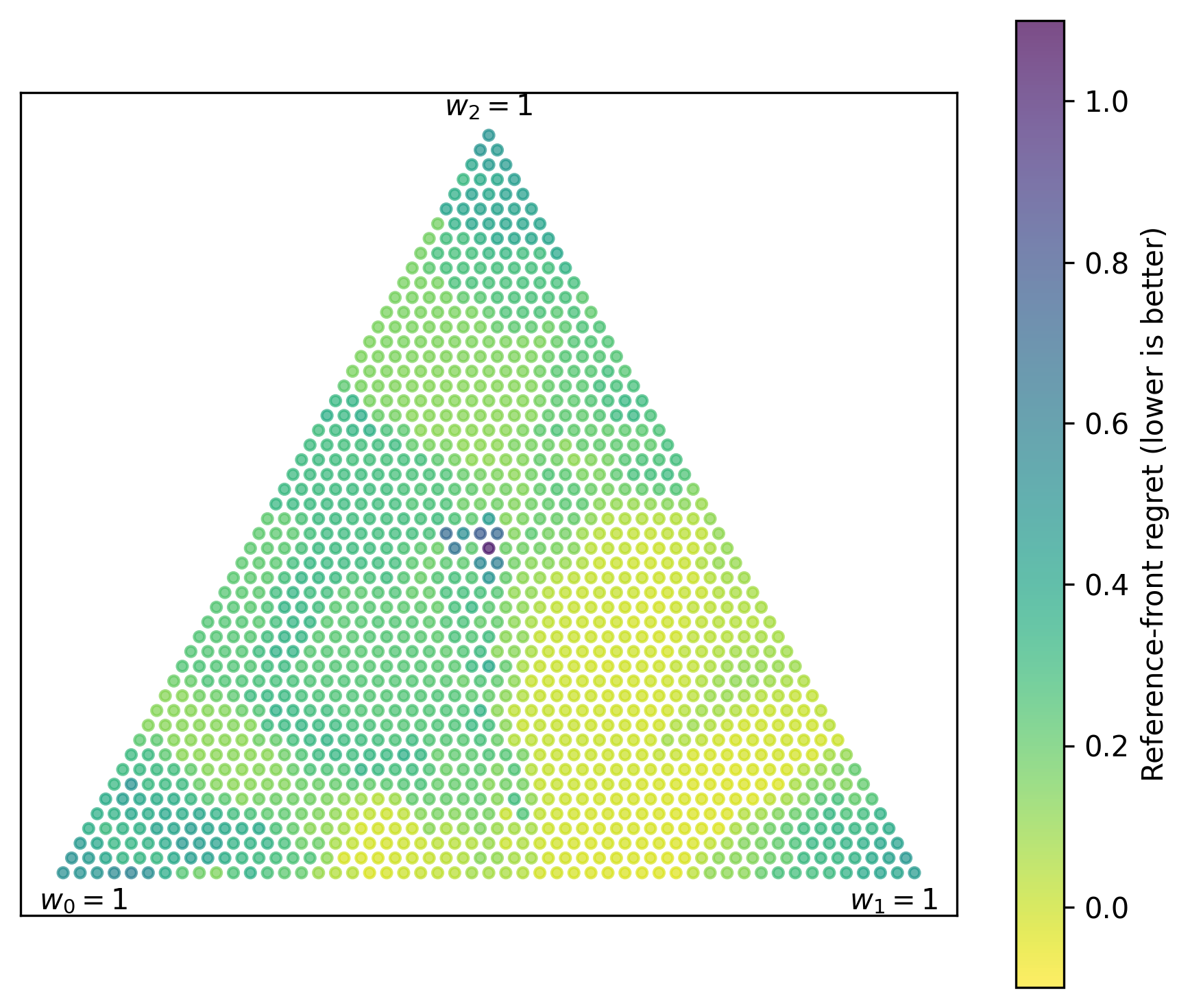}
        \caption{Envelope}
        \label{fig:mine_pref_reg_env}
    \end{subfigure}
    \caption{Preference regret of MORL algorithms on Minecart.}
    \label{fig:mine_pref_reg_all}
\end{figure*}

\begin{figure*}[t]
    \centering
    \includegraphics[width=0.48\linewidth]{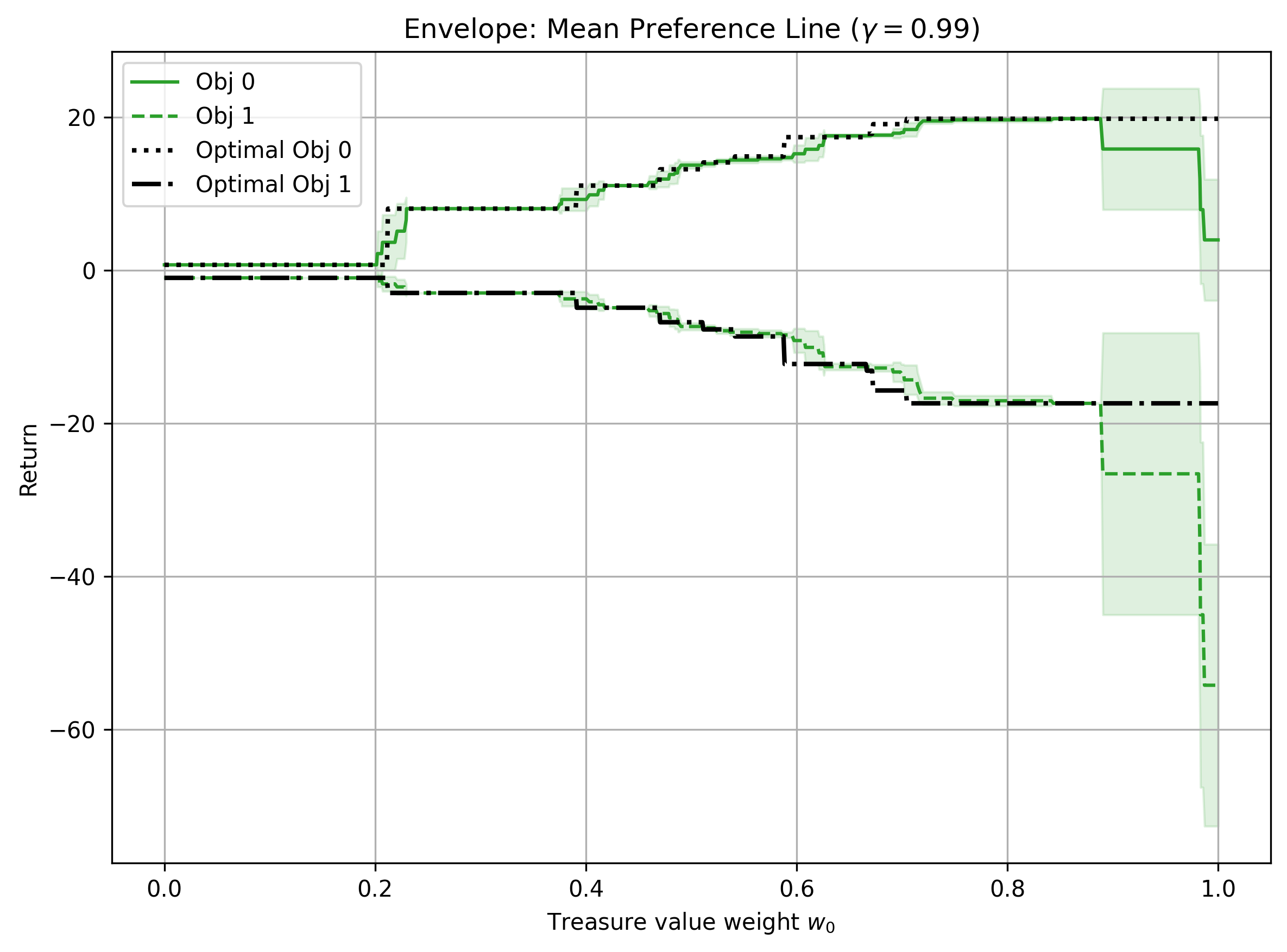}\hfill
    \includegraphics[width=0.48\linewidth]{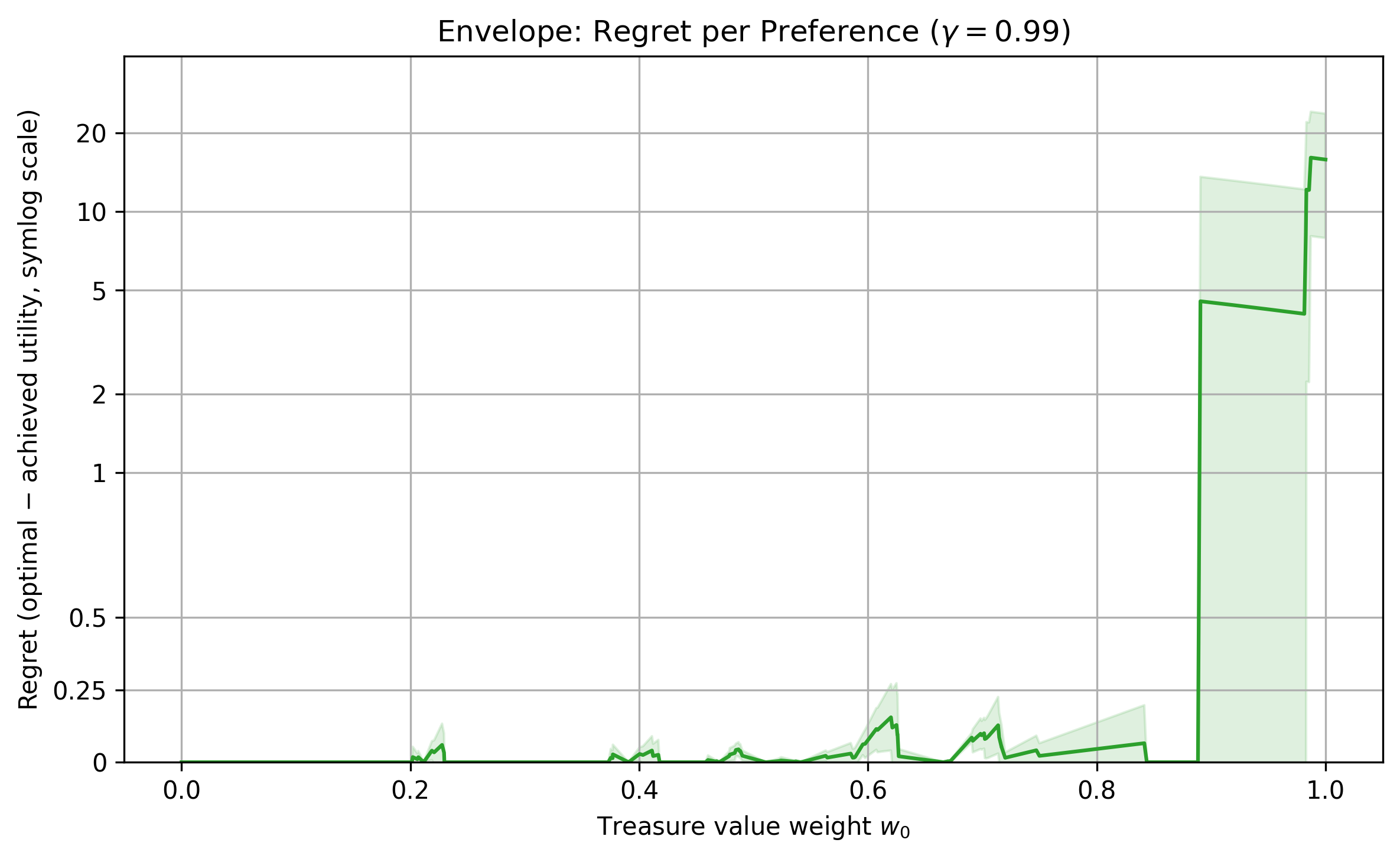}
    \caption{Envelope on DST with a softmax-sampled target (five seeds). Four of five seeds fail at treasure-dominant preferences.}
    \label{fig:envelope_softmax}
\end{figure*}

\autoref{fig:mine_pref_part_all} and \autoref{fig:mine_pref_reg_all} show the preference partitions and reference-front regret of all algorithms on Minecart. The reference partition assigns each preference to the reference solution that maximises its utility. The learned partition assigns it to the reference solution closest in return space to the policy's mean return, with each objective scaled by the range of the reference front. Regret can be negative when a learned policy exceeds the heuristic reference. GPI-LS's results depend strongly on the seed: its HV is approximately $560$ in two seeds and $700$ in the other three, which accounts for its large standard deviation in Table~1.

\subsection{Envelope Target Preference}
\label{sect_envelope_target}

In the Envelope update, the preference in the bootstrapped target is chosen from the candidate preferences using their Q-values. MORL-Baselines takes the argmax, and we do the same for all reported Envelope results. We also added an option to our fork that samples this preference from a softmax over the candidates' Q-values (temperature $0.5$). Since this choice determines which preference the update bootstraps from, we examined whether it affects where Envelope fails. We ran the softmax variant on all three environments with five seeds, using the same hyperparameters for both variants (\autoref{tab:hyper_envelope}).

\begin{figure*}[t]
    \centering
    \includegraphics[width=0.95\linewidth]{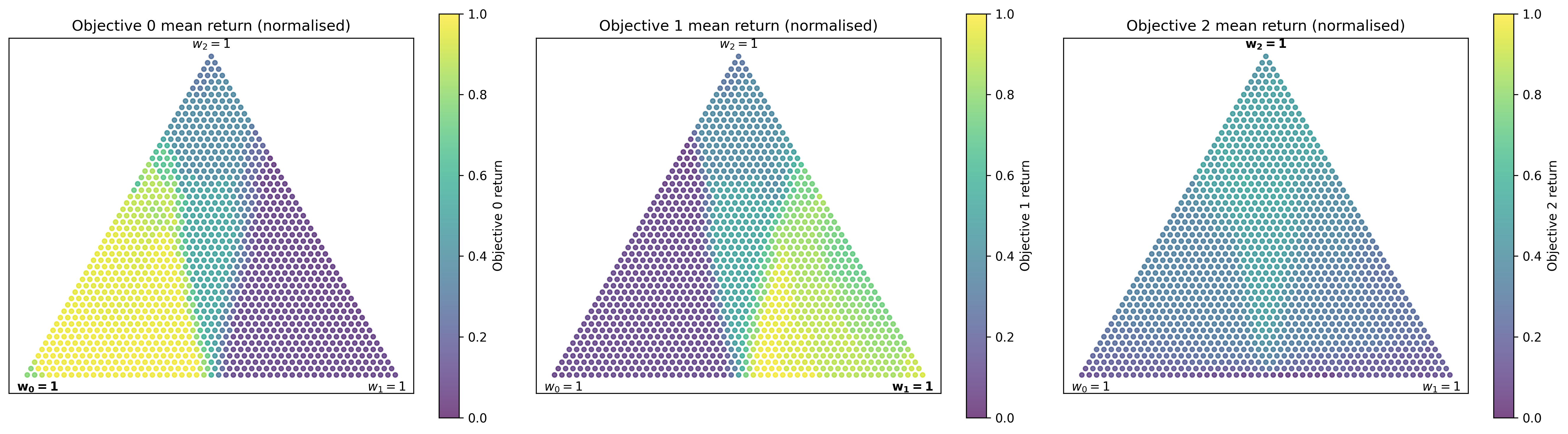}
    \caption{Preference--return relationships across the preference simplex on Minecart for Envelope with a softmax-sampled target. Colours indicate normalised objective returns.}
    \label{fig:envelope_softmax_simplex}
\end{figure*}

\autoref{table_envelope_target} compares the two. The failure on DST persists under both variants, in four of five seeds with softmax and all five with argmax. Softmax improves responsiveness on DST and Minecart (smaller utility gap, higher CS and OCO), whereas argmax is better on FTN (lower regret and utility gap, higher agreement), so neither variant is better throughout. HV is close on all three environments and the solution-set metrics are close on DST, so standard metrics do not reveal these differences. On Minecart, the softmax variant keeps collecting ore at large fuel weights, whereas the argmax variant does not (\autoref{fig:envelope_softmax_simplex}).

\begin{table*}[t]
    \centering
    \begin{tabular}{llrr}
        \toprule
        \textbf{Env} & \textbf{Metric} & \textbf{Argmax} & \textbf{Softmax} \\
        \midrule
        \multirow{8}{8em}{\textbf{Deep Sea Treasure}}
        & HV ($10^2\uparrow$) & 8.528 $\pm$ 0.021 & 8.524 $\pm$ 0.021 \\
        & EU ($\uparrow$) & 5.483 $\pm$ 0.002 & 5.482 $\pm$ 0.002 \\
        & SP ($\downarrow$) & 15.599 $\pm$ 3.007 & 16.101 $\pm$ 2.715 \\
        & CD ($\uparrow$) & 9.000 $\pm$ 1.000 & 8.800 $\pm$ 0.837 \\
        \cmidrule(l){2-4}
        & $\Delta_{\mathrm{EU}}$ ($\downarrow$) & 2.058 $\pm$ 1.482 & 0.671 $\pm$ 0.938 \\
        & CS ($\uparrow$) & 0.888 $\pm$ 0.069 & 0.958 $\pm$ 0.042 \\
        & OCO ($\uparrow$) & 0.734 $\pm$ 0.164 & 0.894 $\pm$ 0.114 \\
        & LS & 1.163 $\pm$ 0.452 & 1.961 $\pm$ 1.444 \\
        \midrule
        \multirow{8}{8em}{\textbf{Minecart}}
        & HV ($10^2\uparrow$) & 6.938 $\pm$ 0.095 & 6.949 $\pm$ 0.033 \\
        & EU ($\uparrow$) & 0.269 $\pm$ 0.005 & 0.243 $\pm$ 0.003 \\
        & SP ($10^{-3}\downarrow$) & 6.606 $\pm$ 4.175 & 1.149 $\pm$ 0.287 \\
        & CD ($\uparrow$) & 29.0 $\pm$ 8.7 & 43.0 $\pm$ 8.1 \\
        \cmidrule(l){2-4}
        & $\Delta_{\mathrm{EU}}$ ($\downarrow$) & 0.200 $\pm$ 0.110 & 0.065 $\pm$ 0.045 \\
        & CS ($\uparrow$) & 0.849 $\pm$ 0.083 & 0.925 $\pm$ 0.010 \\
        & OCO ($\uparrow$) & 0.594 $\pm$ 0.165 & 0.771 $\pm$ 0.078 \\
        & LS & 2.875 $\pm$ 0.813 & 1.884 $\pm$ 0.444 \\
        \midrule
        \multirow{10}{8em}{\textbf{Fruit-Tree Navigation}}
        & HV ($10^3\uparrow$) & 8.757 $\pm$ 0.336 & 8.631 $\pm$ 0.152 \\
        & EU ($\uparrow$) & 5.372 $\pm$ 0.028 & 5.357 $\pm$ 0.026 \\
        & SP ($\downarrow$) & 0.372 $\pm$ 0.103 & 0.418 $\pm$ 0.051 \\
        & CD ($\uparrow$) & 53.400 $\pm$ 6.580 & 49.000 $\pm$ 1.581 \\
        \cmidrule(l){2-4}
        & $\Delta_{\mathrm{EU}}$ ($\downarrow$) & 0.060 $\pm$ 0.021 & 0.221 $\pm$ 0.015 \\
        & CS ($\uparrow$) & 0.918 $\pm$ 0.007 & 0.889 $\pm$ 0.004 \\
        & OCO ($\uparrow$) & 0.753 $\pm$ 0.009 & 0.696 $\pm$ 0.009 \\
        & LS & 1.920 $\pm$ 0.074 & 2.067 $\pm$ 0.063 \\
        & Mean regret ($\downarrow$) & 0.095 $\pm$ 0.040 & 0.271 $\pm$ 0.024 \\
        & Agreement (\%, $\uparrow$) & 58.0 $\pm$ 8.4 & 29.3 $\pm$ 1.7 \\
        \bottomrule
    \end{tabular}
    \caption{Envelope with an argmax target (reported in the main paper) and a softmax-sampled target (temperature $0.5$). Mean $\pm$ std over five seeds. Metrics as in Table~\ref{table_res}; regret and agreement as in \autoref{table_regret}.}
    \label{table_envelope_target}
\end{table*}

\section{Training Performance}\label{app:training}
\begin{figure*}[t]
    \centering
    \includegraphics[width=0.5\textwidth]{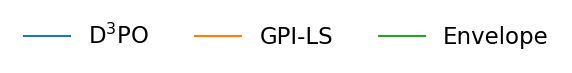}\\[2pt]
    {\small
    \makebox[0.24\textwidth]{Hypervolume}\hfill
    \makebox[0.24\textwidth]{Expected Utility}\hfill
    \makebox[0.24\textwidth]{Sparsity}\hfill
    \makebox[0.24\textwidth]{Cardinality}}

    \begin{subfigure}[t]{\textwidth}
        \centering
        \includegraphics[width=0.24\linewidth]{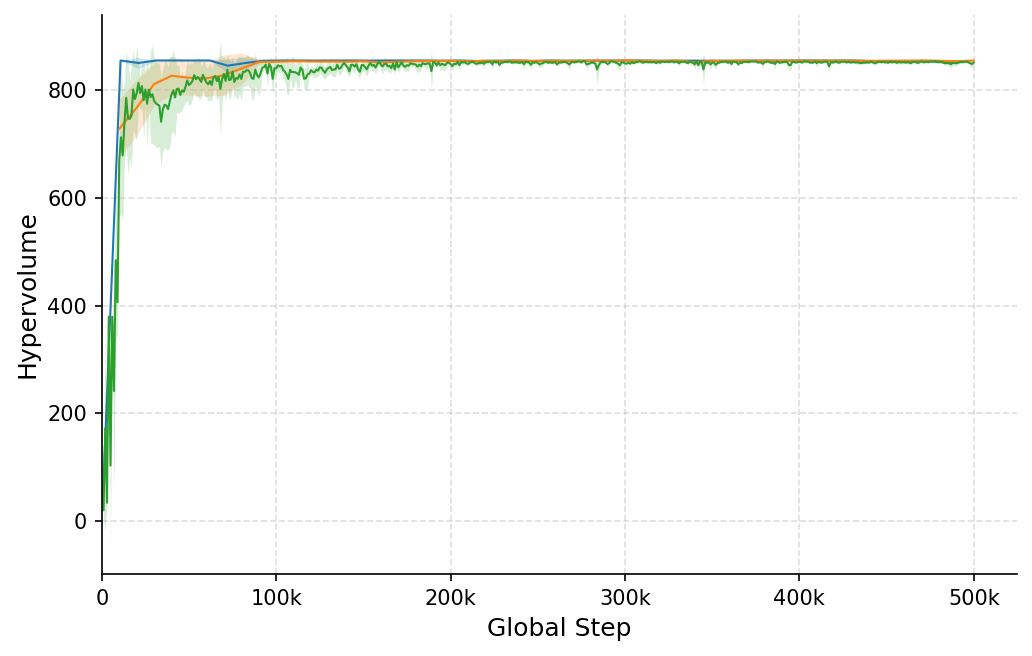}\hfill
        \includegraphics[width=0.24\linewidth]{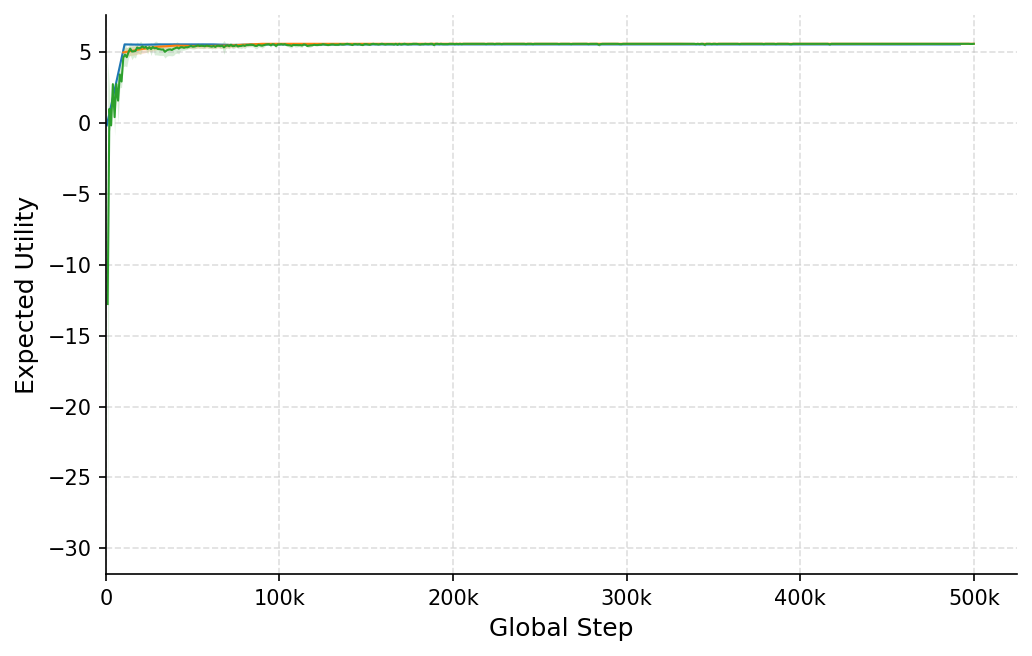}\hfill
        \includegraphics[width=0.24\linewidth]{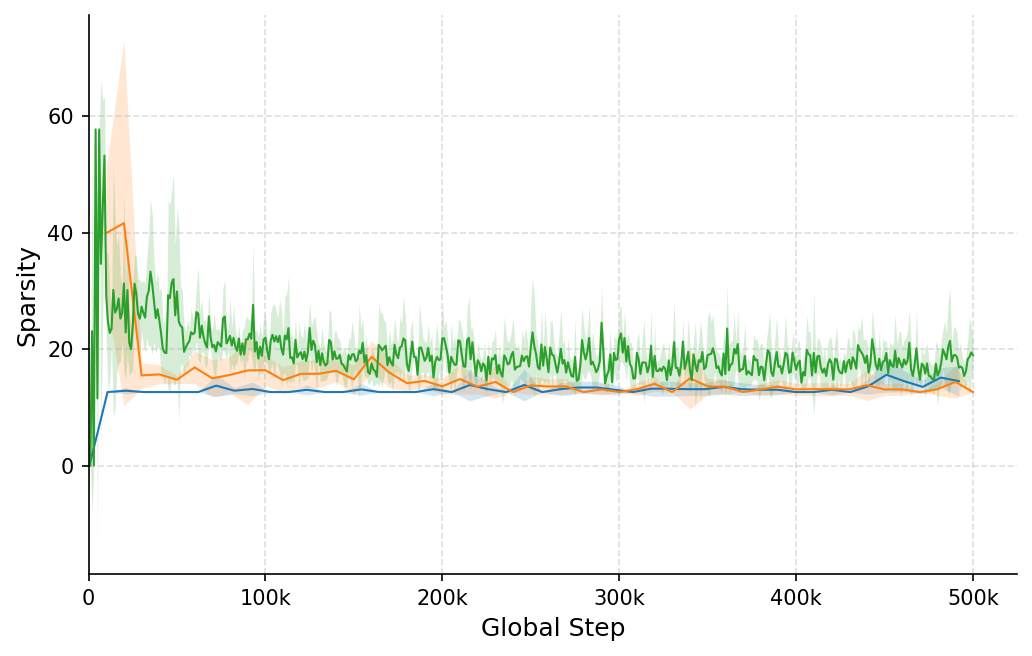}\hfill
        \includegraphics[width=0.24\linewidth]{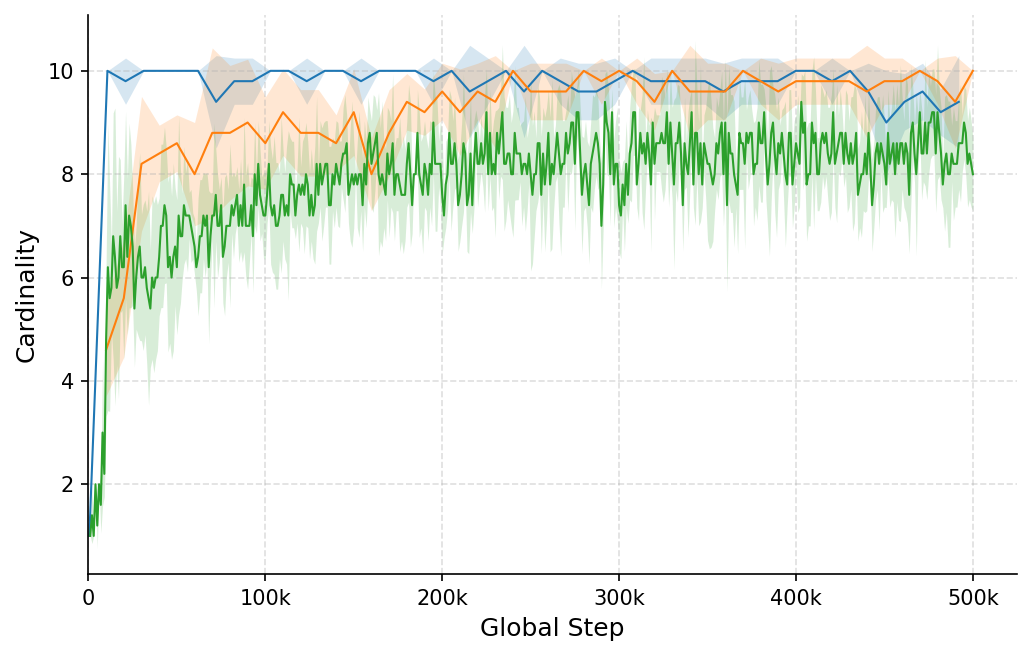}
        \caption{DST}
        \label{fig:train_dst_all}
    \end{subfigure}

    \smallskip
    \begin{subfigure}[t]{\textwidth}
        \centering
        \includegraphics[width=0.24\linewidth]{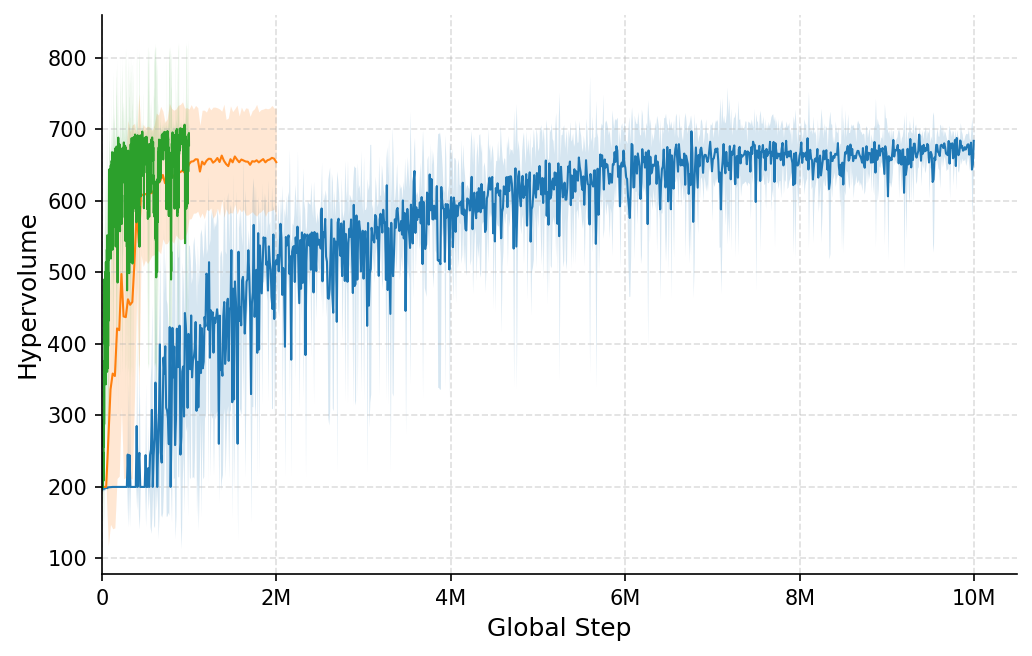}\hfill
        \includegraphics[width=0.24\linewidth]{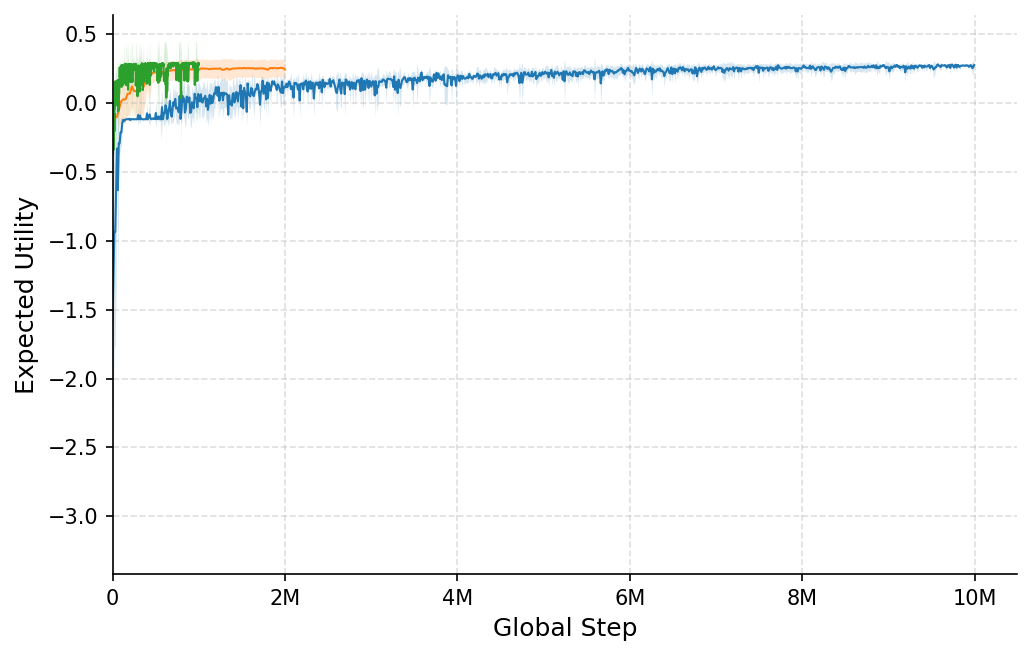}\hfill
        \includegraphics[width=0.24\linewidth]{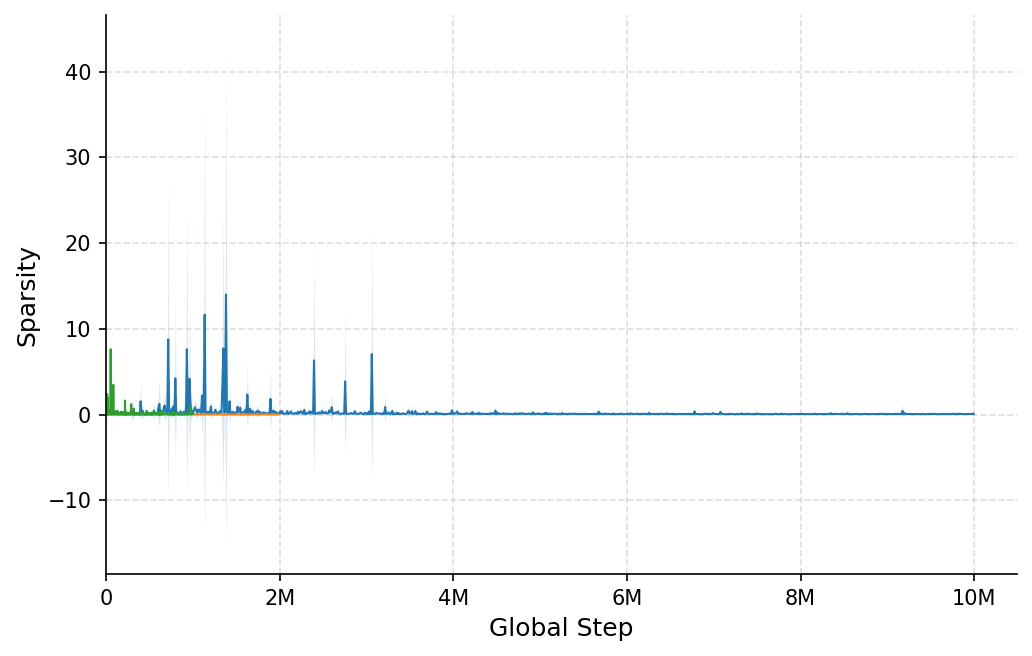}\hfill
        \includegraphics[width=0.24\linewidth]{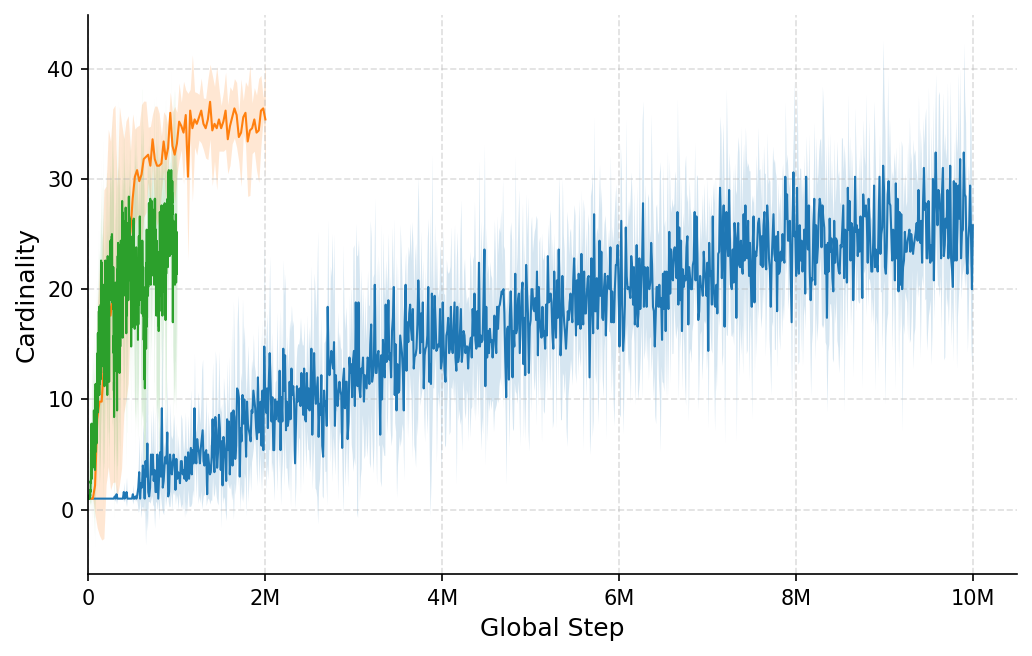}
        \caption{Minecart}
        \label{fig:train_mine_all}
    \end{subfigure}

    \smallskip
    \begin{subfigure}[t]{\textwidth}
        \centering
        \includegraphics[width=0.24\linewidth]{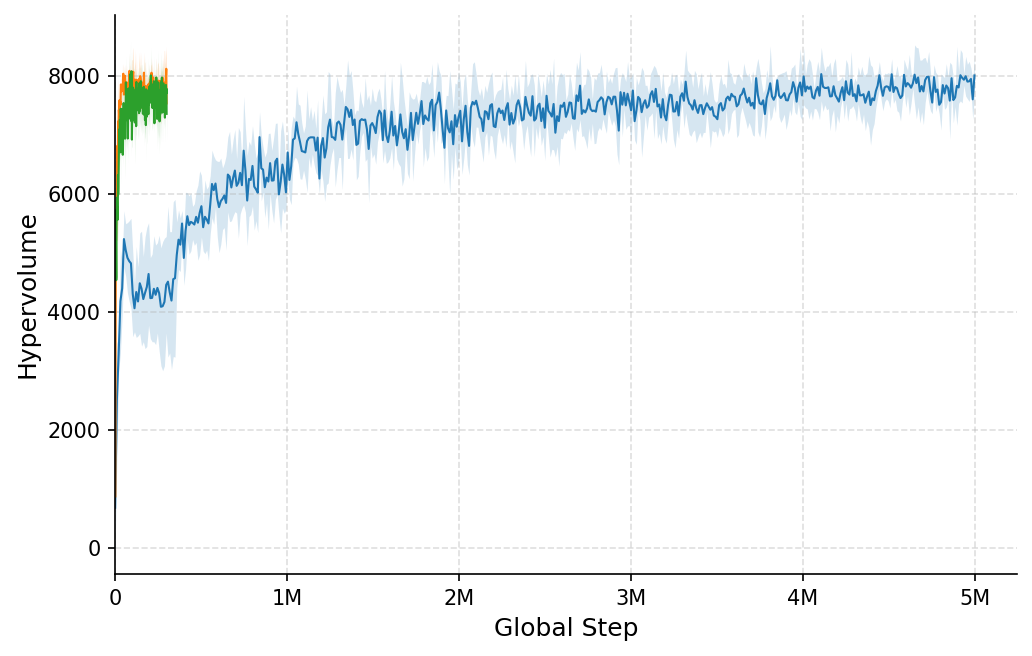}\hfill
        \includegraphics[width=0.24\linewidth]{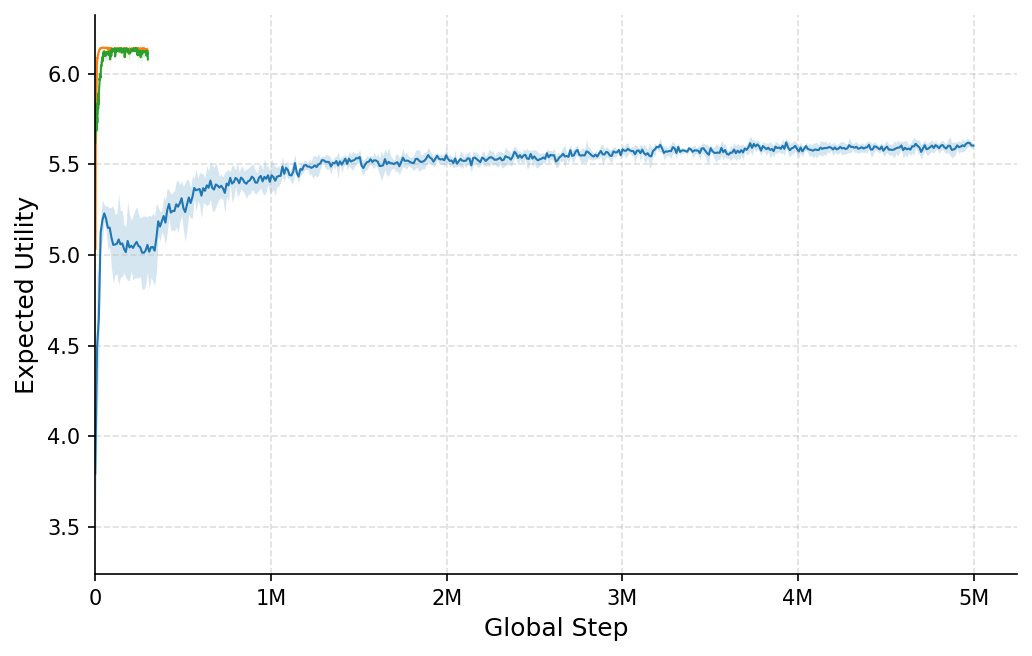}\hfill
        \includegraphics[width=0.24\linewidth]{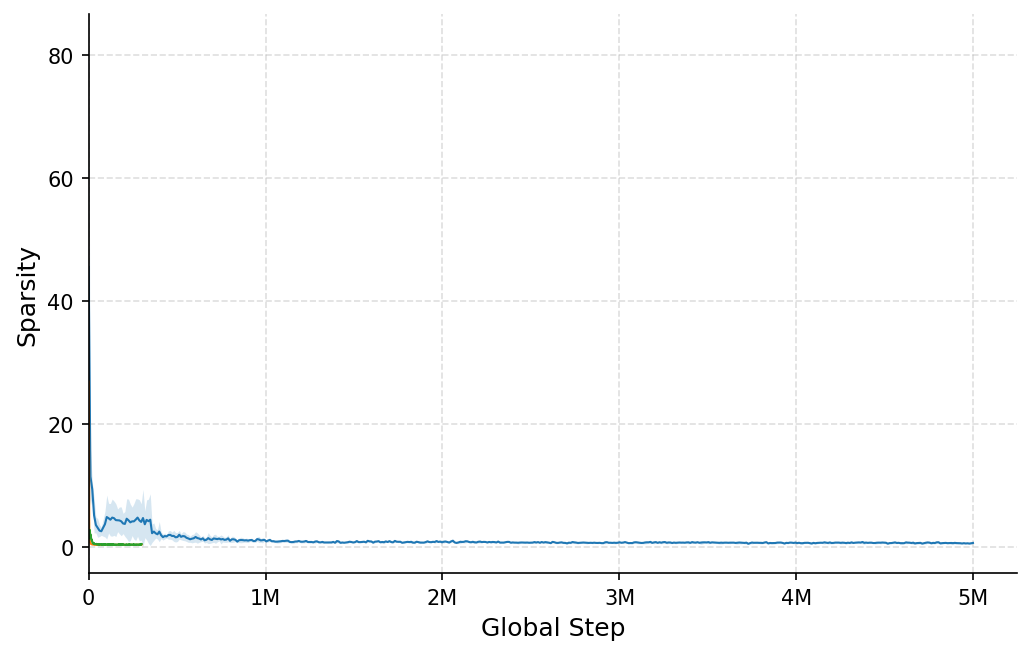}\hfill
        \includegraphics[width=0.24\linewidth]{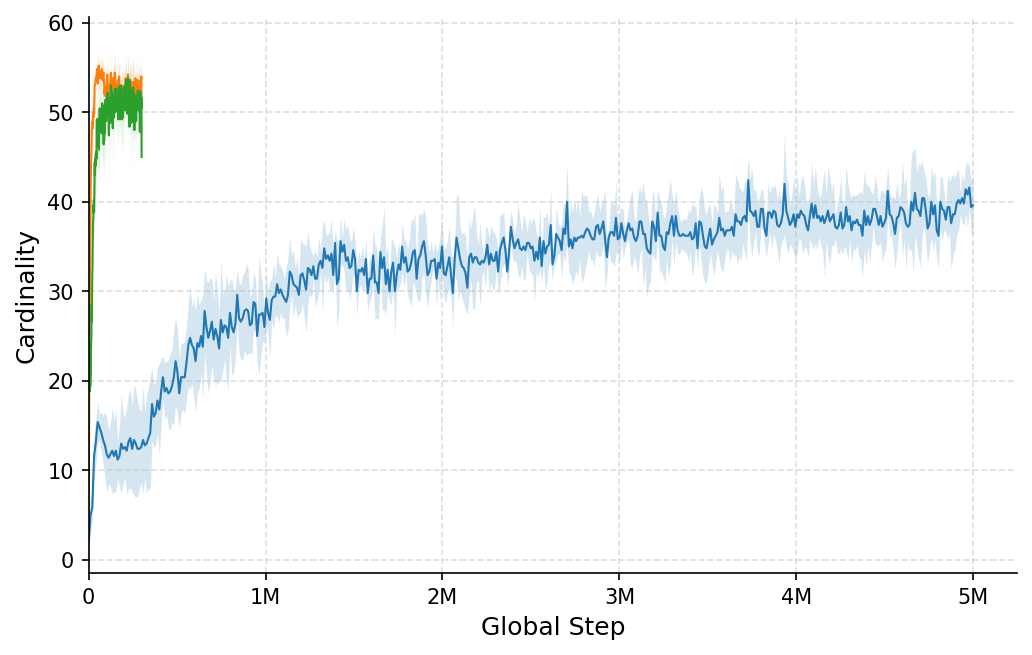}
        \caption{FTN}
        \label{fig:train_ftn_all}
    \end{subfigure}

    \caption{Training performance of the MORL algorithms on (a) DST, (b) Minecart and (c) FTN.}
    \label{fig:train_all}
\end{figure*}

\autoref{fig:train_dst_all}, \autoref{fig:train_mine_all} and \autoref{fig:train_ftn_all} show training performance on DST, Minecart and FTN, respectively. Training-time evaluation uses fewer preferences than the final evaluation to reduce computational cost (see \autoref{tab:hyper_d3po}, \autoref{tab:hyper_gpi} and \autoref{tab:hyper_envelope}). The values therefore need not match the final results, which use 1,000 evaluation preferences. The curves show how performance develops over training and provide context for the selected training budgets.

\section{Environment Details}
\label{app:env_details}

\begin{figure*}[t]
    \centering
    \begin{subfigure}[c]{0.31\linewidth}
        \centering
        \includegraphics[width=0.75\linewidth]{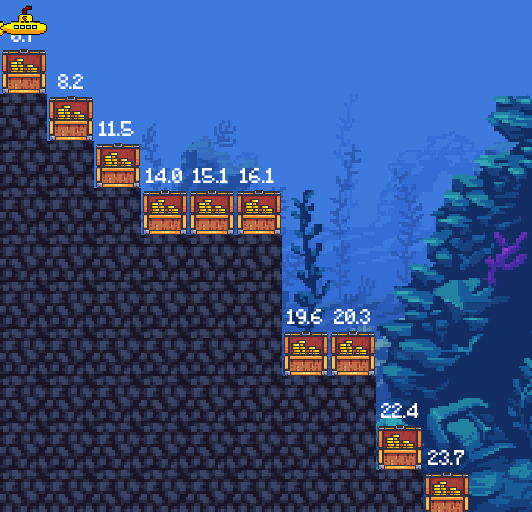}
        \caption{DST}
        \label{fig:env_dst}
    \end{subfigure}
    \begin{subfigure}[c]{0.31\linewidth}
        \centering
        \includegraphics[width=0.75\linewidth]{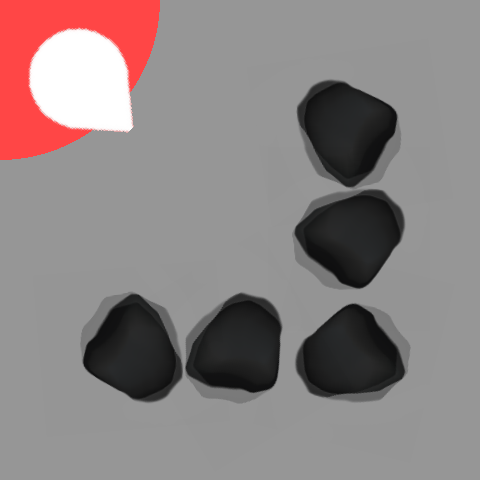}
        \caption{Minecart}
        \label{fig:env_mine}
    \end{subfigure}
    \begin{subfigure}[c]{0.31\linewidth}
        \centering
        \includegraphics[width=0.75\linewidth]{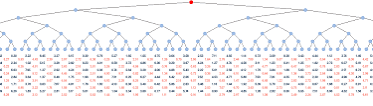}
        \caption{FTN}
        \label{fig:env_ftn}
    \end{subfigure}
    \caption{Chosen MORL Environments}
    \label{fig:env_all}
\end{figure*}

\autoref{fig:env_all} illustrates the three MORL environments used in our experiments.

Table~\ref{tab:env_comparison} summarises the properties on which the three environments differ.

\textbf{Minecart reference front.} The heuristic reference of 20 solutions is provided by MO-Gymnasium. It is built from scripted trips that collect ore and return to base, with discounted returns computed at the discount factor of our experiments ($\gamma=0.98$). We use it because it allows the reference preference-to-solution mapping, regret and scaled metrics to be computed on Minecart as on DST and FTN. It is not guaranteed optimal, so learned policies can exceed it.

\begin{table*}[t]
\centering
\small
\begin{tabular}{lccc}
\toprule
\textbf{Property} & \textbf{DST} & \textbf{Minecart} & \textbf{FTN} \\
\midrule
State space & Discrete & Continuous & Discrete \\
Observation dimension & 2 & 7 & 2 \\
Number of actions & 4 & 6 & 2 \\
Dynamics and rewards & Deterministic & Stochastic & Deterministic \\
Reward structure & Sparse and dense & Sparse and dense & Terminal \\
Number of objectives & 2 & 3 & 6 \\
Episode step limit & 100 & 1000 & 6 \\
Reference front & Exact & Heuristic & Exact \\
Reference front size & 10 & 20 & 64 \\
\bottomrule
\end{tabular}
\caption{Properties on which the three environments differ.}
\label{tab:env_comparison}
\end{table*}

\section{Reproduction and Hyperparameter Details}
\label{app:reproduction}

Experiments were implemented using PyTorch~\cite{paszke2019pytorch} and adapted versions of MO-Gymnasium, MORL-Baselines~\cite{felten_toolkit_2023} and the original D$^3$PO implementation~\cite{ambadkar_preference_2026}. The repositories were forked to ensure consistency across implementations and facilitate hyperparameter tuning, checkpointing, standardised evaluation and minor environment fixes. All experiments were run on NVIDIA L40S GPUs. This section details the implementation adjustments, hyperparameter selection and reproducibility considerations for each method.

\subsection{Baseline Configurations}

Envelope and GPI-LS were taken from \textit{MORL-Baselines}, where previous runs and hyperparameters are logged through \textit{Weights and Biases}~\cite{wandb}. The available configurations cover only a subset of the \textit{MO-Gymnasium} environments considered here. Neither algorithm was evaluated on DST in the available MORL-Baselines configurations, while for Minecart the authors note that hyperparameters were not systematically fine-tuned. Where reported configurations were unavailable or performance was unsatisfactory, we started from the closest available configuration and tuned it, as described in \autoref{sect_hyper_tuning}. 

Reproducing the baselines introduced further challenges. Several papers and repositories report hyperparameters without detailing whether systematic tuning was performed~\cite{ambadkar_preference_2026,basaklar_pd-morl_2023,ropke_divide_2025}. Common values are also reused across environments with substantially different structures. Some implementations contain consequential hard-coded parameters not exposed through the experimental configuration, such as the noise scale in the diversity loss of D$^3$PO. On DST, D$^3$PO only obtained satisfactory performance after disabling reward normalisation.

\subsubsection{GPI-LS on FTN}

With six objectives, the number of corner weights grows quickly, making the original MORL-Baselines implementation prohibitively slow on FTN~\cite{liu_c-morl_2025}. We made two implementation adjustments. First, rather than re-evaluating policy returns for every candidate corner weight, we evaluate them once per weight-selection step. This preserves priorities when evaluation is deterministic and was therefore used on FTN, not Minecart. Second, we avoid appending exact duplicates to the visited-weight list, which is used for existence checks and otherwise grows as the support is re-added at each iteration. These changes are intended to preserve the weight-selection procedure while reducing computation.

\subsection{Experimental Consistency}
\label{supp_exp_consist}

Reconciling the training and evaluation protocols of the original implementations required several adjustments, as outlined in the main paper. We provide further details below.

\subsubsection{Training Budgets}

D$^3$PO is an on-policy PPO-based method and was faster to train in wall-clock time than the off-policy methods in our experiments. We therefore did not enforce identical interaction budgets, but tuned each method to obtain reasonably strong standard MORL performance and selected budgets at which performance plateaued. The final budgets are reported alongside the hyperparameters in \autoref{sect_hyper_tuning}. Training curves for hypervolume, expected utility, sparsity and cardinality are shown in \autoref{app:training}, and all methods plateau by the end of training.

\subsubsection{Current Policy versus Accumulated Pareto Archive}

D$^3$PO's original evaluation uses a continually accumulated Pareto archive of solutions encountered throughout training. This can overstate performance: the archive retains solutions from earlier policies that the final policy may no longer reproduce, and on stochastic environments it can retain favourable returns. For example, on Minecart D$^3$PO's archive HV was $818 \pm 10$ in our earlier runs, compared with $678 \pm 14$ under current-policy evaluation. We therefore evaluate the current policy, since an agent can only enact its current policy for a given preference.

\subsubsection{Metric Implementations and Reference Points}

HV is sensitive to the reference point, yet these points are not always explicitly reported and differ across implementations~\cite{ropke_divide_2025,yang_preference_2025}. We fixed a common reference point within each environment, following prior work where possible. We also used the MORL-Baselines implementations of standard MORL metrics, since the original D$^3$PO metric implementations and preprocessing choices produced different values under otherwise comparable evaluation settings.

\subsubsection{Discounted Returns}

MORL-Baselines and D$^3$PO use discounted returns. PreCo's paper defines values with a discount factor ($\gamma=0.99$ on FTN), but its released evaluation code accumulates undiscounted rewards. The choice between discounted and undiscounted evaluation is also an issue in single-objective RL~\cite{patterson_empirical_2024}. In MORL, it affects both the Pareto front and the preference-to-solution mapping. On DST, for example, discounting makes Treasure~8 optimal for a narrow interval of preferences and moves the point at which Treasure~10 becomes optimal from $w_0\approx0.61$ to $w_0\approx0.70$ (\autoref{fig:dst_intervals}). Even methods that recover their respective optimal fronts can therefore have different HV values solely due to differences in discounting.

The original configurations also used different discount factors, including $\gamma=0.995$ for D$^3$PO training and $0.99$ for evaluation. For our final experiments, we used discounted returns and common discount factors across methods within each environment ($0.99$ for DST and FTN, $0.98$ for Minecart), including in the construction of reference fronts and mappings.

\subsubsection{Evaluation Preferences}

The output of the MORL-Baselines \texttt{equally\_spaced\_weights} routine differed across our code bases due to the installed \texttt{pymoo} version. Older versions produced different, seed-dependent preference sets. We pinned \texttt{pymoo} to version 0.6.2 and verified that all methods were evaluated using the identical preference set. The preference generator can repeat endpoints, so the $1{,}000$ DST evaluation preferences contain $997$ distinct values.

\subsection{Additional Details on Metric Interpretation}

\subsubsection{Return Normalisation}

CS and LS are computed using objective-wise min--max normalised returns, with bounds fixed across all methods and seeds within each environment. For DST and FTN, these bounds are obtained from the exact Pareto front. Since Minecart's reference front is heuristic and learned policies may exceed its objective-wise bounds, we pool the reference front with the evaluated returns across all methods and seeds.

The resulting lower and upper bounds for Minecart are $(0,0,-1.3398)$ and $(1.0455,1.0449,-0.2492)$, respectively. Using common bounds ensures that differences in CS and LS do not arise from method-specific normalisation.

\subsubsection{Edge Cases}

CS is set to zero when a normalised return vector has zero norm. For LS, a preference whose nearest neighbour has identical weights is skipped, and the average is taken over the remaining preferences. This affects 5 of the 1,000 evaluation preferences on DST and none on Minecart or FTN.

\subsection{Minecart Simplex Projection}

For the Minecart simplex plots, returns across seeds were projected onto a uniform simplex grid ($N=50$), so that the response, otherwise scattered over $1{,}000$ irregular preferences, can be drawn as a regular image. At each grid point, we averaged the returns of all evaluated preferences within a distance of $1/N$ in each weight coordinate. Where no evaluated preferences satisfied this condition, the returns of the nearest evaluated preference were used. The projection affects only how the plots are drawn: all reported metrics are computed on the evaluated preferences directly.

\subsection{Excluded PreCo Experiments}
\label{sect_excluded_preco}

The greatest reproduction difficulty arose with PreCo~\cite{yang_preference_2025}, which was particularly relevant because it explicitly targets preference controllability. Despite extensive hyperparameter optimisation and implementation adjustments, we could not obtain performance on DST, Minecart and FTN comparable to the other methods, and therefore excluded PreCo from the final comparison. Excluding PreCo does not limit the evaluation: its cosine similarity measure is part of our framework, and we discuss its reported results in the main paper. The framework is still tested on three algorithms that take distinct approaches to preference conditioning (value-function conditioning, generalised policy improvement and decomposed optimisation).

To understand why PreCo struggled, we examined its similarity function against the structure of our environments. DST and Minecart contain discrete behavioural regimes, sparse objective rewards and negative time or fuel penalties. PreCo's similarity function is maximal only when the return vector is proportional to the preference~\cite{yang_preference_2025}. For positive preference weights this is possible only when all returns share a sign, which is not the case in DST (positive treasure, negative time) or Minecart (positive ore, negative fuel). We experimented with shifting returns, which improved performance (on DST, single-seed HV rose from $34.3$ to a peak of $614.3$, against an optimum of $854.9$), but it plateaued well below the other methods despite further tuning, including entropy regularisation. On Minecart and FTN, performance likewise plateaued despite tuning. We hypothesise that the sign of the returns and the structure of the preference--return relationship contributed to the difficulties, although our experiments do not establish causality.

PreCo provides on-policy (A3C/PPO) and off-policy (DDPG/TD3) formulations. The main text of their paper does not state which was used for each experiment, but its hyperparameter tables indicate PPO for FTN and MO-Reacher and TD3 for MO-Hopper and MO-Ant. We used the on-policy formulation, as for the discrete-action benchmarks.

\subsection{Hyperparameter Tuning}\label{sect_hyper_tuning}

\begin{figure*}[t]
    \centering
    \begin{subfigure}[t]{0.24\textwidth}
        \centering
        \includegraphics[width=\linewidth]{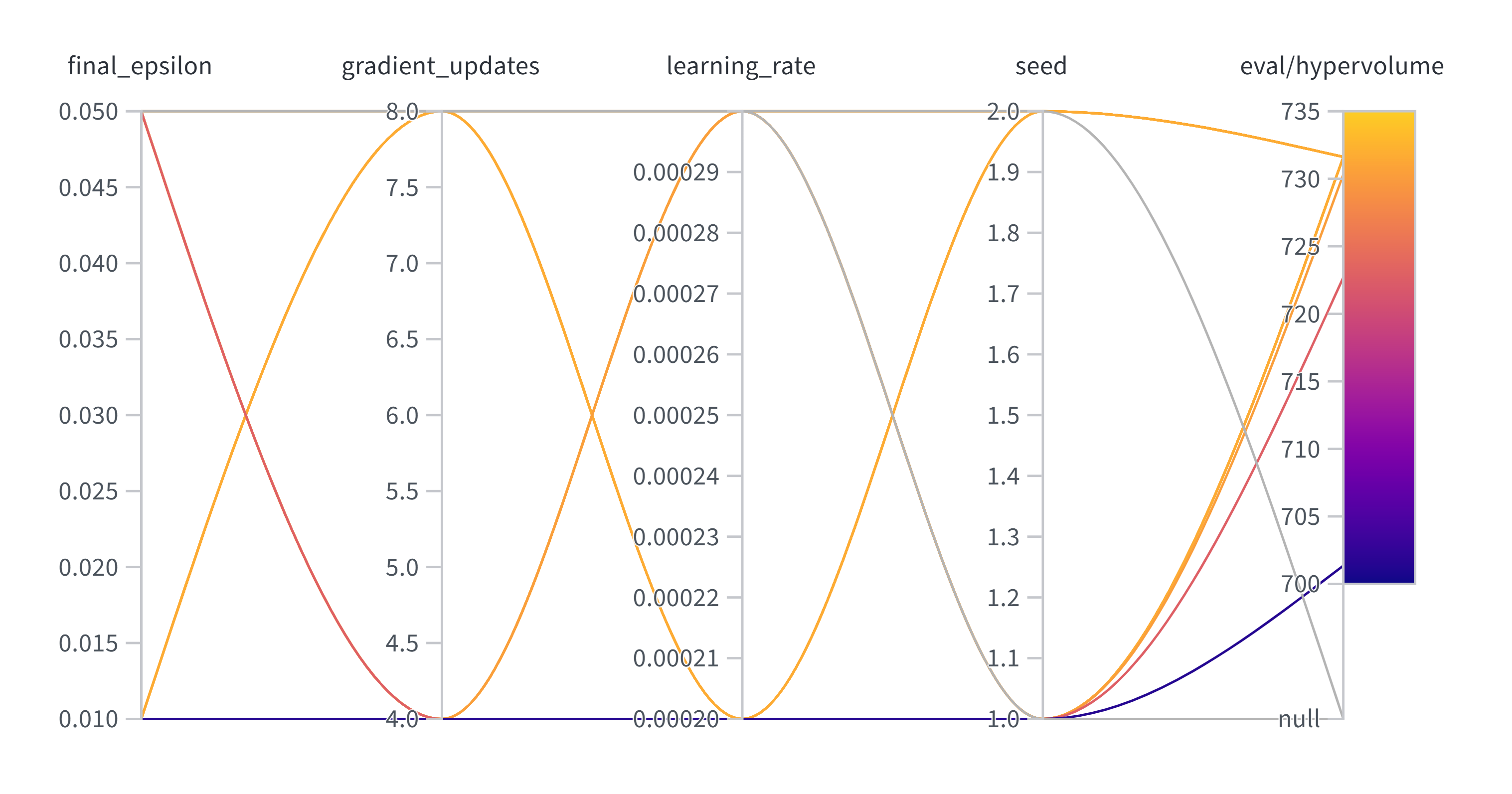}
        \caption{GPI-LS, DST: final $\epsilon$, gradient updates, learning rate}
    \end{subfigure}\hspace{0.0133\textwidth}%
    \begin{subfigure}[t]{0.24\textwidth}
        \centering
        \includegraphics[width=\linewidth]{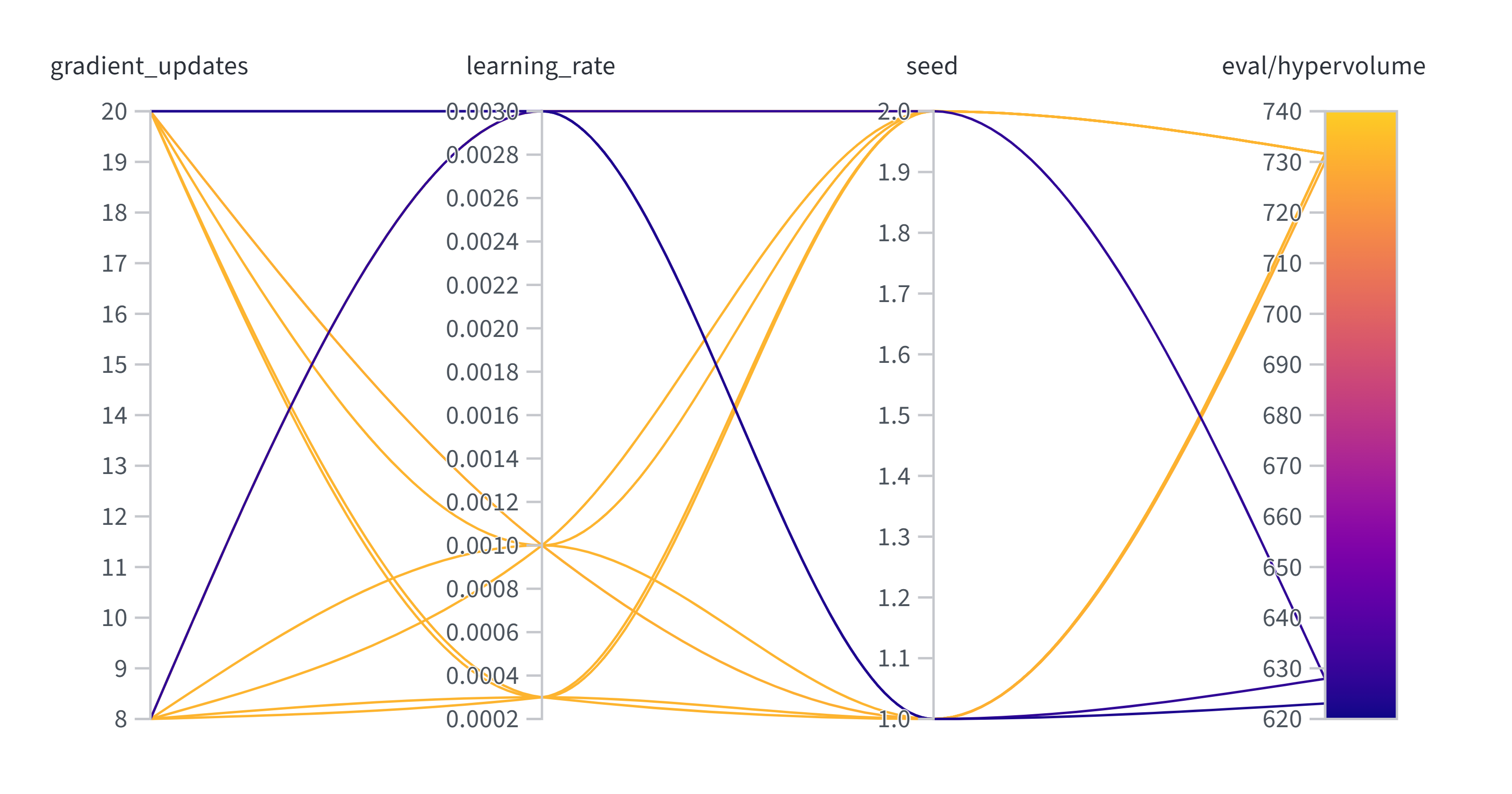}
        \caption{GPI-LS, DST: gradient updates, learning rate}
    \end{subfigure}\hspace{0.0133\textwidth}%
    \begin{subfigure}[t]{0.24\textwidth}
        \centering
        \includegraphics[width=\linewidth]{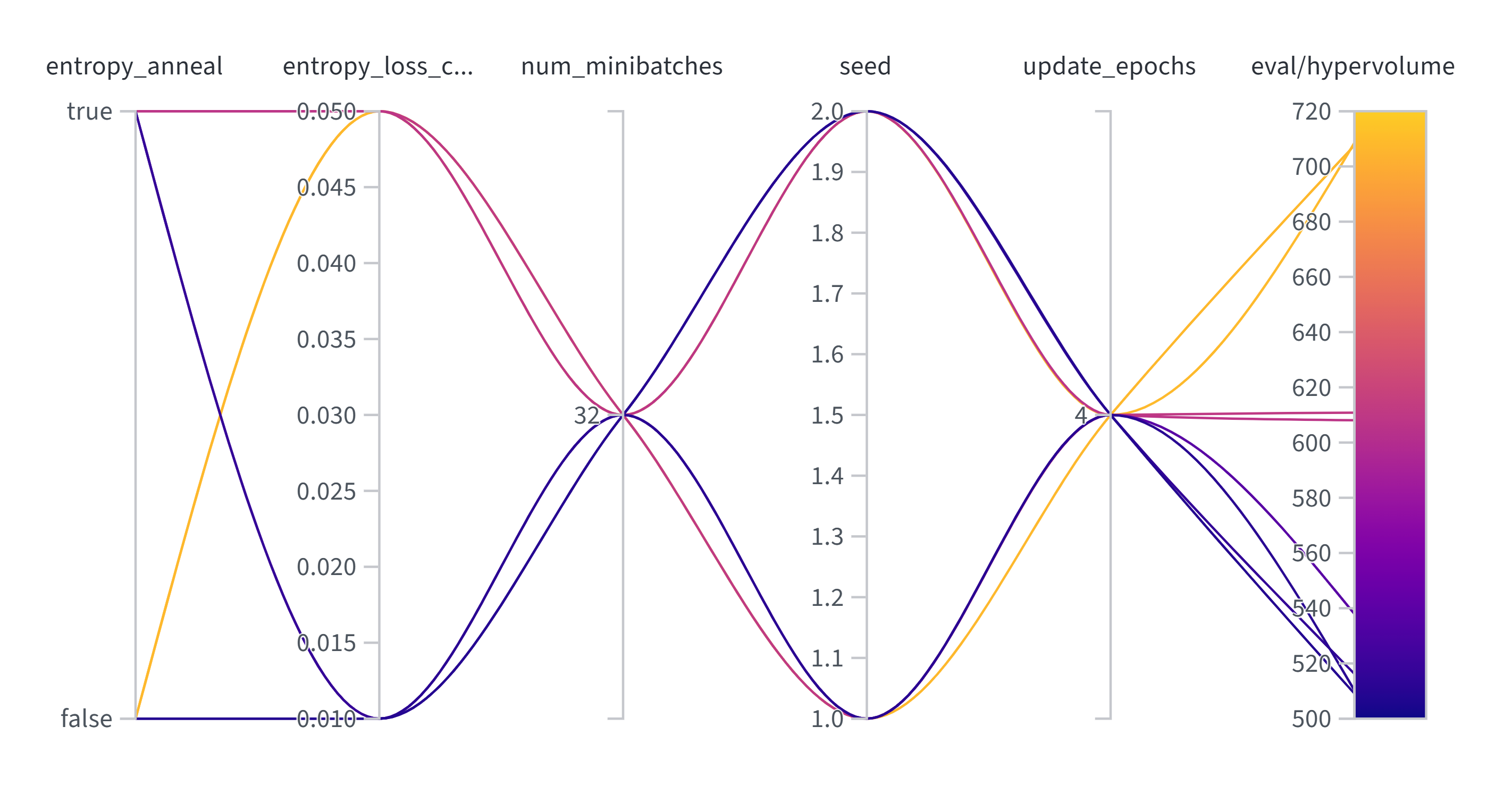}
        \caption{D$^3$PO, Minecart: entropy annealing, entropy coefficient}
    \end{subfigure}\hspace{0.0133\textwidth}%
    \begin{subfigure}[t]{0.24\textwidth}
        \centering
        \includegraphics[width=\linewidth]{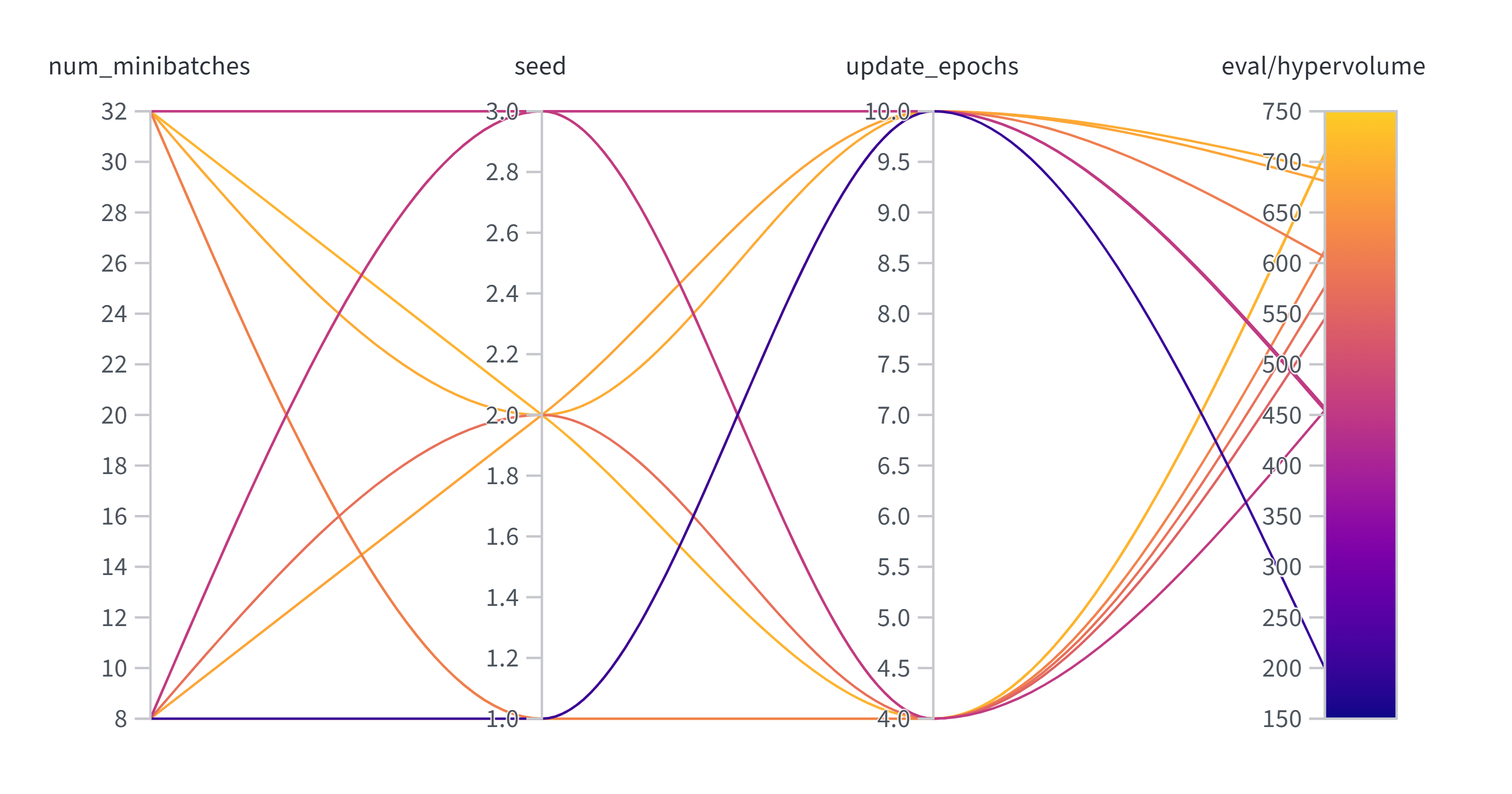}
        \caption{D$^3$PO, Minecart: minibatches, update epochs}
    \end{subfigure}

    \medskip
    \begin{subfigure}[t]{0.24\textwidth}
        \centering
        \includegraphics[width=\linewidth]{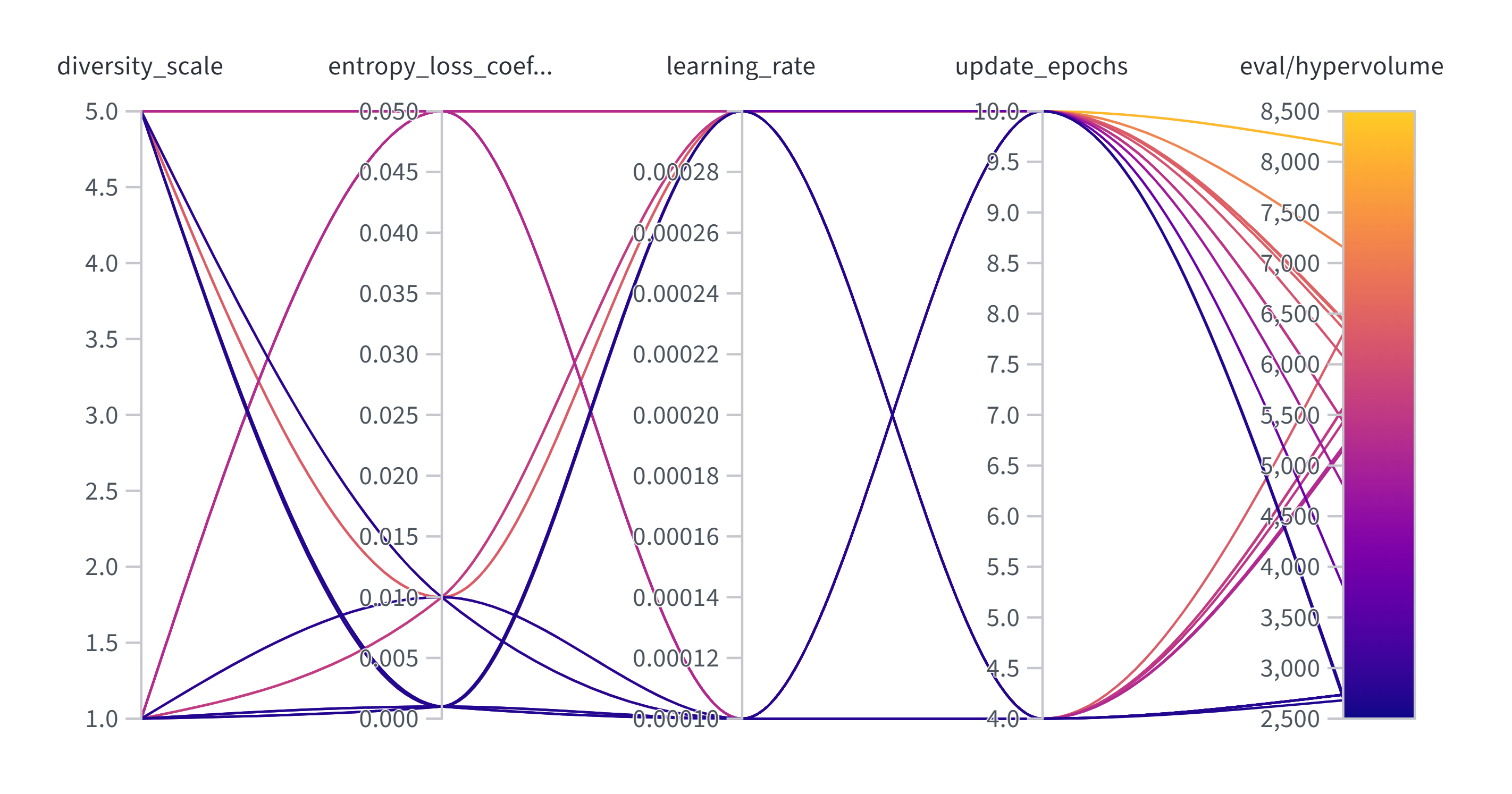}
        \caption{D$^3$PO, FTN: diversity scale, entropy coefficient, learning rate, update epochs}
    \end{subfigure}\hspace{0.0133\textwidth}%
    \begin{subfigure}[t]{0.24\textwidth}
        \centering
        \includegraphics[width=\linewidth]{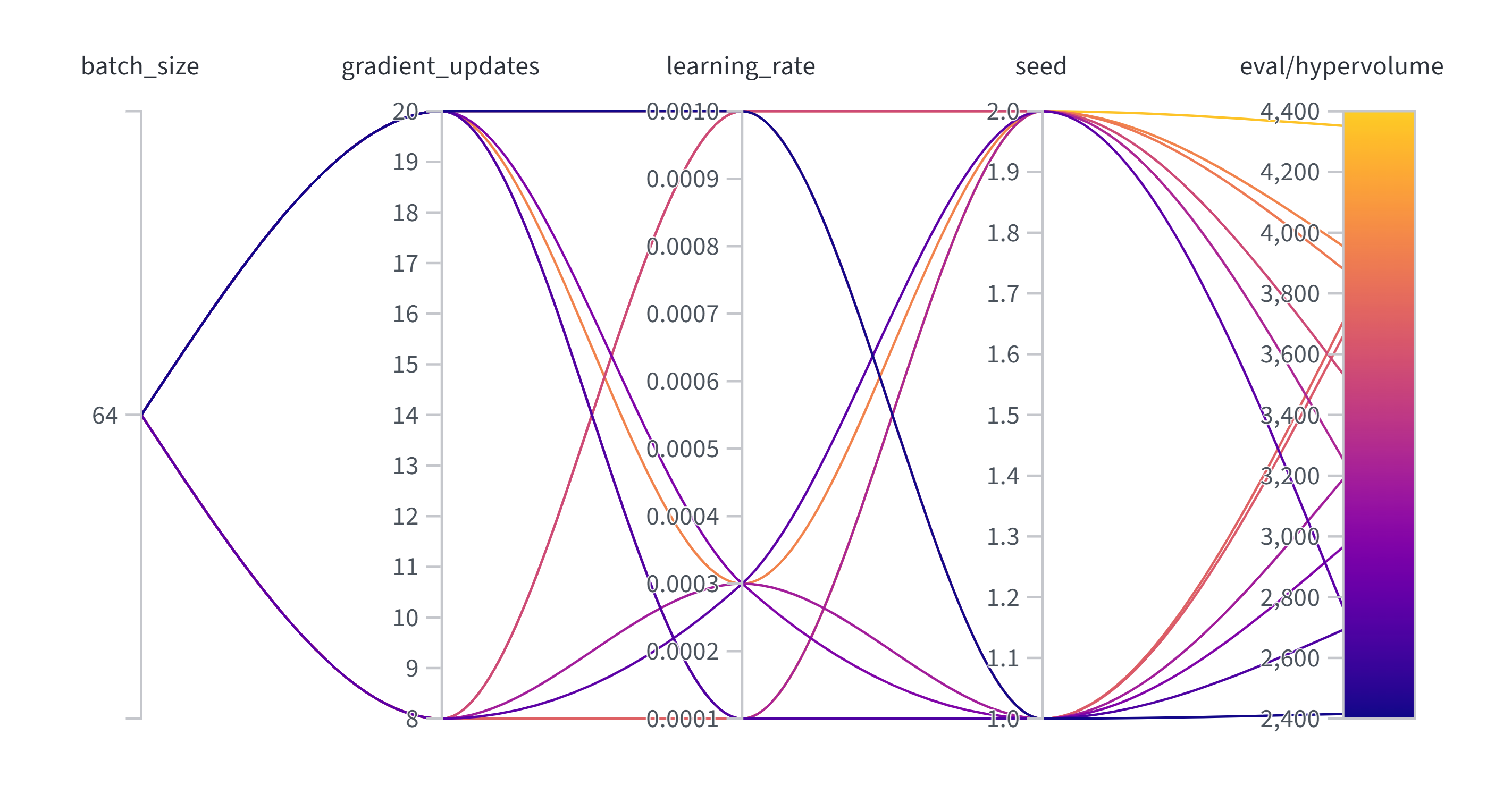}
        \caption{GPI-LS, FTN: gradient updates, learning rate}
    \end{subfigure}\hspace{0.0133\textwidth}%
    \begin{subfigure}[t]{0.24\textwidth}
        \centering
        \includegraphics[width=\linewidth]{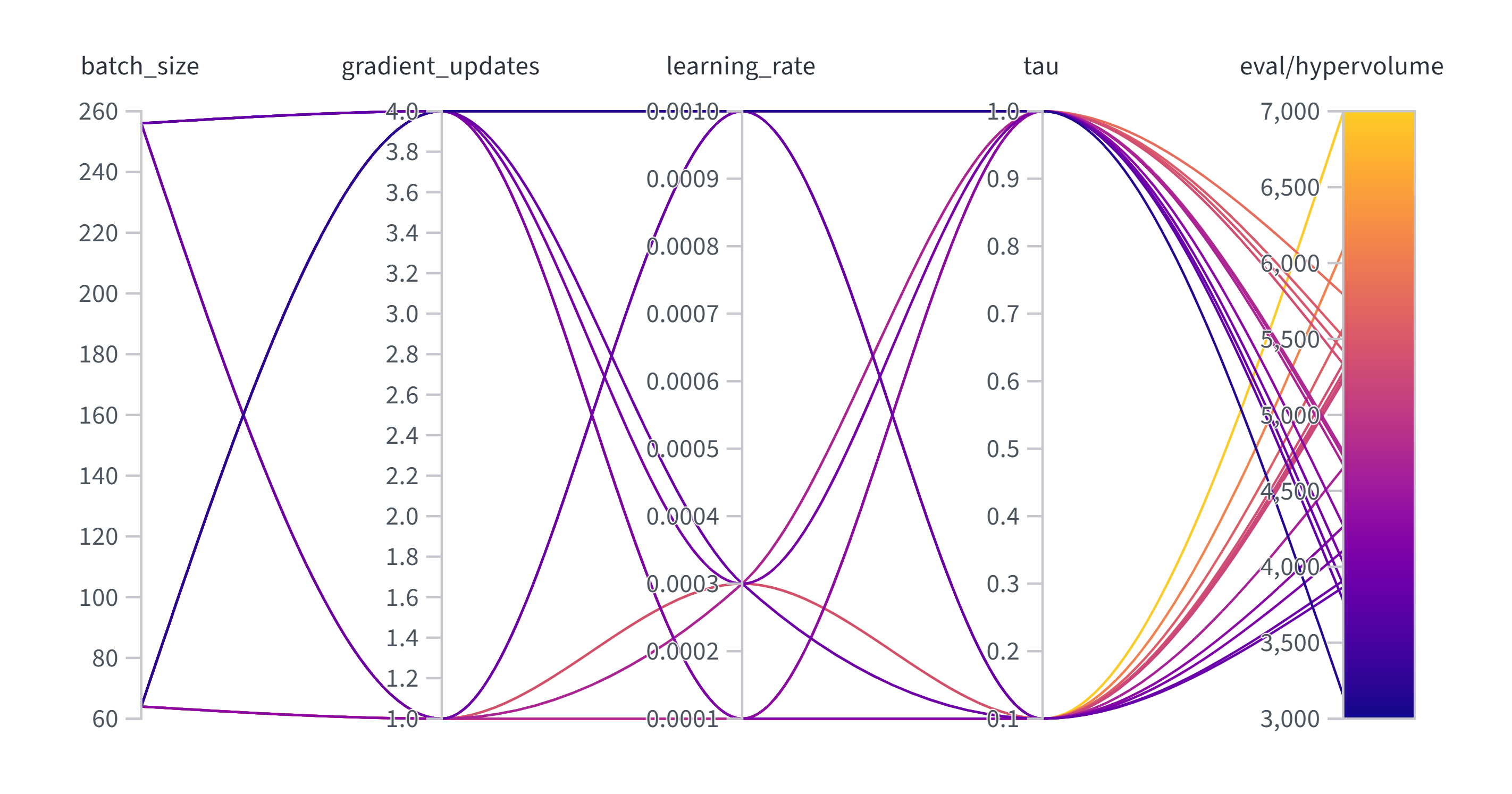}
        \caption{Envelope, FTN: batch size, gradient updates, learning rate, $\tau$}
    \end{subfigure}

    \caption{Hyperparameter sweeps, shown as parallel-coordinate plots. Each line is one run, coloured by its final evaluation HV, and each panel lists the hyperparameters varied. An exhaustive search is computationally prohibitive, so sweeps were run in stages over different subsets of hyperparameters, with the others held fixed. Sweeps used one to three seeds per configuration and guided the final manual refinement.}
    \label{fig:sweeps}
\end{figure*}

\autoref{fig:sweeps} shows the hyperparameter sweeps for each method and environment where a sweep was run. The final configurations are given in \autoref{tab:hyper_d3po}, \autoref{tab:hyper_gpi} and \autoref{tab:hyper_envelope}.

Hyperparameters and training budgets were tuned for HV, not for the responsiveness metrics. HV is the standard criterion in MORL, so tuning for it brings each method to the solution-set quality it is expected to reach, which is the baseline our comparison starts from. Tuning for HV also keeps the configurations independent of the responsiveness measures, since no method is tuned towards them, and any differences in responsiveness we report cannot be an artefact of tuning. For each method and environment, we started from the closest reported configuration (the MORL-Baselines configuration for the most similar environment, or the original D$^3$PO configuration). Since an exhaustive search over all hyperparameters is computationally prohibitive, we then ran the staged sweeps in \autoref{fig:sweeps}, each over a subset of hyperparameters with the others held fixed, which determined the final settings. A small amount of manual refinement of the most influential parameters then gave minimal further gains in HV.

\begin{table*}[t]
    \centering
    \small
    \begin{tabular}{lrrr}
        \toprule
        \textbf{Hyperparameter} & \textbf{DST} & \textbf{Minecart} & \textbf{FTN} \\
        \midrule
        $\gamma$                        & 0.99      & 0.98         & 0.99 \\
        Learning rate                   & 0.0003    & 0.0001       & 0.0003 \\
        Total timesteps                 & 500,000   & 10,000,000   & 5,000,000 \\
        Num environments                & 4         & 4            & 4 \\
        Num rollout steps               & 128       & 128          & 128 \\
        Num minibatches                 & 32        & 32           & 32 \\
        Update epochs                   & 10        & 4            & 10 \\
        GAE $\lambda$                   & 0.95      & 0.95         & 0.95 \\
        Surrogate clip $\epsilon$       & 0.2       & 0.2          & 0.2 \\
        Entropy coefficient             & 0.0       & 0.05         & 0.05 \\
        Value function loss coeff.      & 0.5       & 0.5          & 0.5 \\
        Policy gradient loss coeff.     & 1.0       & 1.0          & 1.0 \\
        Max grad norm                   & 0.5       & 0.5          & 0.5 \\
        Diversity scale                 & 1.0       & 1.0          & 5.0 \\
        Anneal LR                       & False     & False        & False \\
        Normalise advantages            & True      & False        & True \\
        Normalise rewards               & False     & False        & False \\
        Normalise observations & True & True & True \\
        Clip value function loss        & False     & False        & False \\
        Convex scalarisation            & True      & True         & True \\
        Eval weights (training curves)  & 100       & 100          & 200 \\
        Eval episodes (training curves) & 5         & 5            & 1 \\
        Eval update freq       & 20   & 20   & 20   \\
        Reference point                 & $[0,-50]$ & $[-1,-1,-200]$ & $[0,0,0,0,0,0]$ \\
        \bottomrule
    \end{tabular}
    \caption{D$^3$PO hyperparameters across environments.}
    \label{tab:hyper_d3po}
\end{table*}

\begin{table*}[t]
    \centering
    \small
    \begin{tabular}{lrrr}
        \toprule
        \textbf{Hyperparameter} & \textbf{DST} & \textbf{Minecart} & \textbf{FTN} \\
        \midrule
        $\gamma$                        & 0.99        & 0.98                 & 0.99 \\
        Learning rate                   & 0.0003      & 0.0003               & 0.0001 \\
        Batch size                      & 128         & 128                  & 256 \\
        Buffer size                     & 1,000,000   & 2,000,000            & 300,000 \\
        Network architecture            & [256, 256]  & [256, 256, 256, 256] & [256, 256, 256, 256] \\
        Total timesteps                 & 500,000     & 2,000,000            & 300,000 \\
        Learning starts                 & 1,000       & 5,000                & 1,000 \\
        Target net update freq          & 100         & 100                  & 100 \\
        Gradient updates                & 8           & 8                    & 4 \\
        Initial $\epsilon$              & 1.0         & 1.0                  & 1.0 \\
        $\epsilon$ decay steps          & 300,000     & 600,000              & 50,000 \\
        PER                             & False       & False                & False \\
        PER $\alpha$                    & 0.6         & 0.6                  & 0.6 \\
        Min priority                    & 0.01        & 0.01                 & 0.01 \\
        $\tau$                          & 1.0         & 1.0                  & 0.01 \\
        Num nets                        & 2           & 2                    & 2 \\
        Layer norm                      & True        & True                 & True \\
        Drop rate                       & 0.01        & 0.01                 & 0.01 \\
        Real ratio                      & 0.5         & 0.8                  & 0.5 \\
        Weight selection                & GPI-LS      & GPI-LS               & GPI-LS \\
        Timesteps per iter              & 10,000      & 25,000               & 2,000 \\
        Eval freq                       & 1,000       & 1,000                & 5,000 \\
        Eval MO freq                    & 10,000      & 10,000               & 2,000 \\
        Eval weights (eval)             & 50          & 50                   & 50 \\
        Eval weights (front)            & 100         & 50                   & 200 \\
        Eval episodes (front)           & 5           & 5                    & 1 \\
        Reference point                 & $[0,-50]$   & $[-1,-1,-200]$      & $[0,0,0,0,0,0]$ \\
        \bottomrule
    \end{tabular}
    \caption{GPI-LS hyperparameters across environments.}
    \label{tab:hyper_gpi}
\end{table*}

\begin{table*}[t]
    \centering
    \small
    \begin{tabular}{lrrr}
        \toprule
        \textbf{Hyperparameter} & \textbf{DST} & \textbf{Minecart} & \textbf{FTN} \\
        \midrule
        $\gamma$                        & 0.99        & 0.98                 & 0.99 \\
        Learning rate                   & 0.0003      & 0.0002               & 0.001 \\
        Batch size                      & 256         & 32                   & 32 \\
        Buffer size                     & 50,000      & 1,500,000            & 4,000 \\
        Network architecture            & [256, 256]  & [256, 256, 256, 256] & [128, 256, 512, 256] \\
        Total timesteps                 & 500,000     & 1,000,000            & 300,000 \\
        Learning starts                 & 1,000       & 1,000                & 32 \\
        Target net update freq          & 1,000       & 1,000                & 100 \\
        Gradient updates                & 2           & 5                    & 1 \\
        Gradient clipping               & 1.0         & 1.0                  & 1.0 \\
        Initial $\epsilon$              & 0.5         & 0.8                  & 0.5 \\
        Final $\epsilon$                & 0.01        & 0.5                  & 0.01 \\
        $\epsilon$ decay steps          & 300,000     & 15,000               & 300,000 \\
        Initial homotopy $\lambda$      & 0.2         & 0.9                  & 0.0 \\
        Final homotopy $\lambda$        & 0.2         & 0.85                 & 1.0 \\
        Homotopy decay steps            & 500,000     & 10,000               & 300,000 \\
        PER                             & True        & True                 & True \\
        PER $\alpha$                    & 0.6         & 0.6                  & 0.6 \\
        $\tau$                          & 1.0         & 0.1                  & 1.0 \\
        Num sample weights              & 4           & 4                    & 32 \\
        Eval weights (eval)             & 50          & 50                   & 50 \\
        Eval weights (front)            & 50          & 50                   & 200 \\
        Eval episodes (front)           & 5           & 5                    & 5 \\
        Eval freq                       & 1,000       & 1,000                & 1,000 \\
        Reference point                 & $[0,-50]$   & $[-1,-1,-200]$      & $[0,0,0,0,0,0]$ \\
        \bottomrule
    \end{tabular}
    \caption{Envelope hyperparameters across environments.}
    \label{tab:hyper_envelope}
\end{table*}

\end{document}